\documentclass{article}
\PassOptionsToPackage{table}{xcolor}
\usepackage{iclr2027_conference,times}
\usepackage[T1]{fontenc}
\usepackage[utf8]{inputenc}
\usepackage{graphicx,float,booktabs,tabularx,amsmath,amssymb}
\usepackage{xcolor}
\usepackage{microtype,needspace}
\usepackage{hyperref}
\usepackage{url}
\usepackage{booktabs}
\usepackage{tabularx}
\usepackage{array}
\usepackage{natbib}
\usepackage{graphicx} 
\usepackage{wrapfig}
\definecolor{linkblue}{RGB}{0,113,188}
\usepackage[table]{xcolor}

\definecolor{SIGHTHeader}{RGB}{231,222,240}
\definecolor{SIGHTGroup}{RGB}{244,239,248}
\definecolor{SIGHTBestRow}{RGB}{232,242,250}
\hypersetup{
  colorlinks=false,
  pdfborder={0 0 0.5},
  pdflinkmargin=1.2pt,
  citebordercolor={0 1 0},
  linkbordercolor={1 1 1},
  urlbordercolor={1 1 1},
  filebordercolor={1 1 1}
}
\definecolor{HeaderLavender}{HTML}{E9E0F2}
\definecolor{GroupLavender}{HTML}{F1EBF7}
\definecolor{BestPurple}{HTML}{51247A}
\definecolor{SecondPurple}{HTML}{9B74BA}
\definecolor{ThirdBlue}{HTML}{65A2CA}
\newcommand{\cmark}{\textcolor{green!45!black}{\ensuremath{\checkmark}}}
\newcommand{\xmark}{\textcolor{red!65!black}{\ensuremath{\times}}}

\title{SIGHT-Bench: Diagnosing Reference-Frame Consistency and Global Spatial Reasoning in Multimodal Models}

\author{%
  \makebox[\dimexpr\textwidth-2\tabcolsep\relax][c]{%
    \begin{tabular}[t]{@{}c@{}}
    \textbf{Xinhao Xu$^{1*}$, Juntong Feng$^{2*}$, Hongyu Zhao$^{1*}$,
            Qingan Liu$^{2*}$}\\
    \textbf{Xuefeng Pang$^{4}$, Daxin Li$^{1}$, Shuai Zhang$^{1}$, Yu Bao$^{1}$,
            Kai Liu$^{1}$}\\
    \textbf{Maoguo Gong$^{1}$, Huchuan Lu$^{2}$, Shuai Hao$^{1\dagger}$, Haiwen Diao$^{3}$}\\[2pt]
    \normalfont\small $^{1}$Inner Mongolia Normal University, $^{2}$Dalian University of Technology\\
    \normalfont\small $^{3}$Nanyang Technological University, $^{4}$China Tower Corporation Limited
    \end{tabular}}}

\makeatletter
\renewcommand{\@maketitle}{%
  \par\vspace*{-9pt}\noindent\begin{minipage}{\textwidth}
  {\LARGE\scshape \@title\par}
  \vspace{7pt}
  {\centering\normalsize\bfseries \@author\par}
  \vspace{5pt}
  {\centering\normalsize\normalfont
    \href{https://github.com/ICCOLab/SIGHT-Bench}{\raisebox{-0.15ex}{\includegraphics[height=1em]{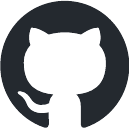}}\,\textcolor{linkblue}{Code}}%
    \hspace{2em}%
    \href{https://huggingface.co/datasets/ICCO-Lab/SIGHT-Bench}{%
      \raisebox{-0.15ex}{\includegraphics[height=1em]{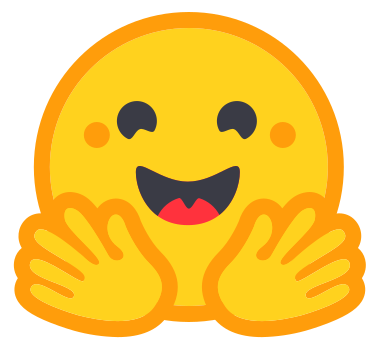}}\,\textcolor{linkblue}{Data}}\par}
  \end{minipage}\par\vspace{4pt}}
\makeatother

\AddToHook{env/figure/begin}{\setlength{\abovecaptionskip}{2pt}}
\newcommand{\bodyleadin}[1]{\leavevmode\textbf{#1}\space\ignorespaces}
\begin{document}

\raggedbottom
\maketitle

\lhead{SIGHT-Bench}
\begingroup\renewcommand{\thefootnote}{}\footnotetext{\(\!{}^{*}\)Equal contribution. \({}^{\dagger}\)Correspondence to \href{mailto:hs@imnu.edu.cn}{\texttt{hs@imnu.edu.cn}}.}\endgroup
\begin{abstract}

Elevated outdoor observations bring geometry, motion, and connectivity into a common scene, offering a distinctive setting for probing spatial intelligence. We introduce \textbf{SIGHT-Bench}, built from cameras whose centers remain fixed as viewing directions change. This design anchors different views to a shared observation origin: image appearances and coordinates change, while static scene relations remain unchanged. Models must reconcile these observations without the additional variation of camera translation. SIGHT-Bench comprises 2,688 images from 400 cameras and 1,000 independently verified four-choice questions across five dimensions and 12 subtasks. Evaluation of 37 multimodal large language models alongside five human participants reveals sharp capability asymmetries. A leading model achieves 98.5\% accuracy on World-Frame Motion but only 20.9\% on Relative Position, exposing weak positional judgments alongside near-perfect motion reasoning. Inference-time enhancements yield similarly selective progress: World-Frame Motion accounts for 78.6\% of GPT-5.5's net thinking gain, while SpatialClaw-based inference without external perception modules improves motion accuracy but reduces viewpoint and topological accuracy on both evaluated backbones. By bringing complementary spatial demands into a shared observation setting, SIGHT-Bench reveals where strong capabilities coexist with persistent weaknesses and where additional reasoning improves only some spatial abilities.

\end{abstract}

\section{Introduction}
\label{sec:intro}

Elevated outdoor views place roads, buildings, and moving objects within a broad spatial context. Understanding these scenes requires relating visible entities to the geometry and organization of their surroundings~\citep{spatialvlm,spatialrgpt}. A vehicle moving rightward in an image may be traveling westward in the world, while roads that appear to intersect may have no direct physical connection at the crossing. Such judgments require interpreting viewpoint-dependent evidence through appropriate spatial references and integrating partial observations into scene-level relations~\citep{klatzky1998allocentric,vsi}. Elevated scenes bring these demands together, offering a distinctive setting for examining the breadth of spatial reasoning.

Recent benchmarks have expanded evaluation across real-world images, videos, multiple views, and aerial observations~\citep{wasi2026spatialab,faisal2026frontierspatial,mmsi,vsi,zhang2026_spatialuav}, with increasingly fine-grained capability taxonomies~\citep{3dsrbench,easi}. Building on these advances, we investigate how performance differs between related spatial operations under a common observation regime. Recognizing a scene layout, resolving a directional relation, and determining physical connectivity place different demands on visual evidence. Comparing these operations can reveal weaknesses that broad capability categories obscure. Examining the same questions across inference configurations further establishes whether improvements reflect widespread corrections or selective gains accompanied by new errors.

We introduce \textbf{SIGHT-Bench}, built from stationary elevated cameras with changing viewing directions. Within each site, the fixed camera center provides a shared observation origin: camera rotation changes where scene elements appear in images while preserving their static physical relationships. Models must associate elements across views and interpret their relations beyond any single image, without the added variation of camera translation. The elevated perspective exposes extended layouts and road networks for geometric, configuration, viewpoint, and topological judgments. Temporally paired observations with supplied camera headings additionally support geographic motion reasoning. This acquisition design brings complementary spatial operations into a shared setting while retaining real-world occlusion, appearance variation, and object motion.

\begin{figure}[t]
\centering
\includegraphics[
    width=\linewidth,
    height=0.30\textheight,
    keepaspectratio
]{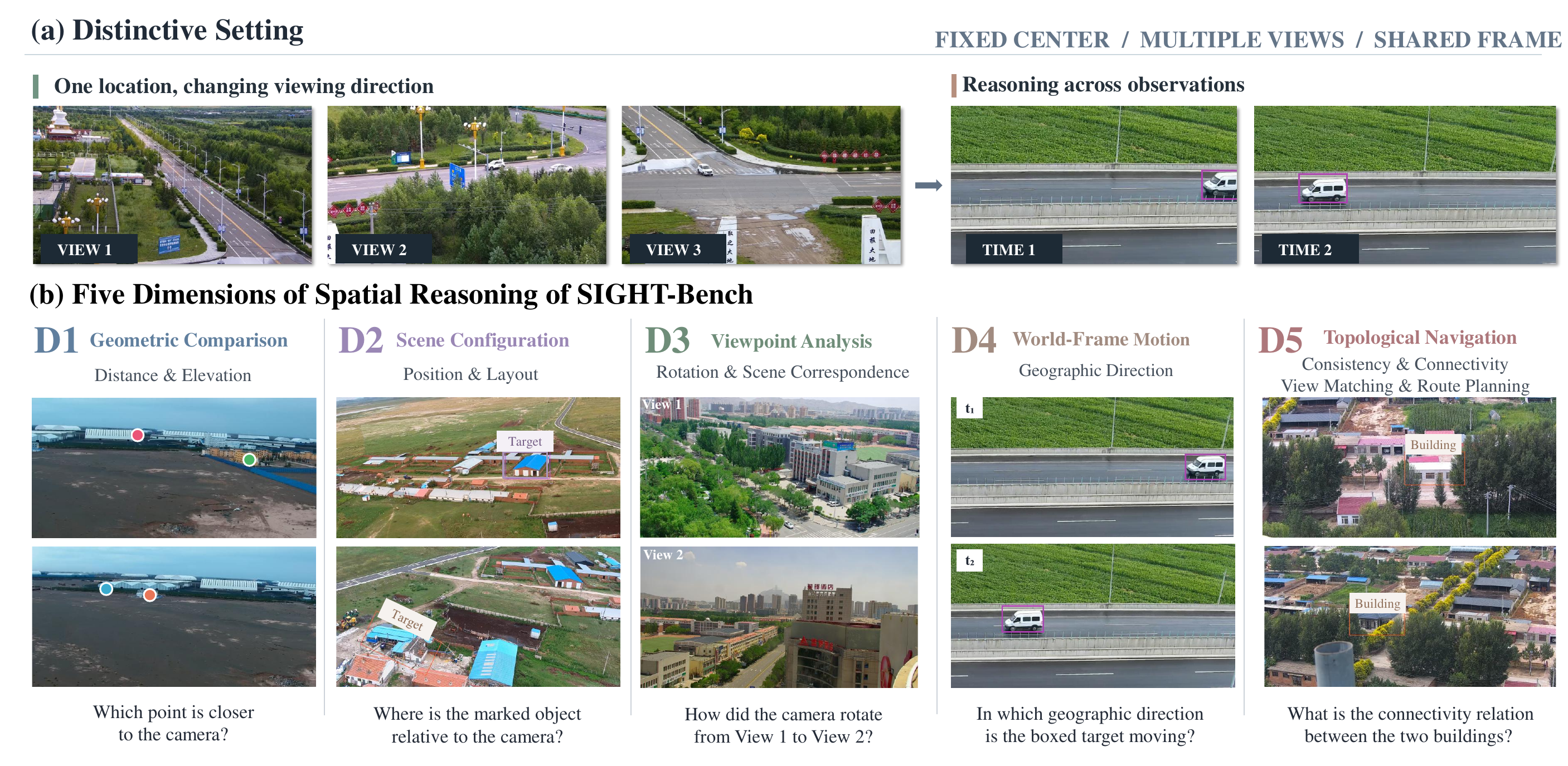}

\caption{SIGHT-Bench: five dimensions of outdoor
spatial reasoning. Stationary elevated cameras support
complementary judgments about geometry, scene configuration,
viewpoint, world-frame motion, and topology through
single-view, multi-view, and temporally paired images.}
\label{fig:overview}

\end{figure}

\textbf{SIGHT-Bench} comprises 2,688 images from 400 cameras and 1,000 four-choice questions across five dimensions and 12 subtasks: Geometric Comparison, Scene Configuration, Viewpoint Analysis, World-Frame Motion, and Topological Navigation (\hyperref[fig:overview]{Figure~\ref*{fig:overview}}). Questions use single-view, multi-view, or temporally paired evidence and undergo independent review for visual support, answer correctness and uniqueness, wording, and distractor validity. Dimension-level profiles characterize broad strengths, subtask comparisons distinguish specific spatial judgments, and paired predictions separate corrected answers from regressions. Together, these analyses connect benchmark performance to the particular operations that models handle successfully or find difficult.

Our evaluation of 37 multimodal models alongside five independent human participants reveals substantial differences even between closely related spatial judgments. Strong layout performance can coexist with weak reference-dependent directional judgments, while assessing spatial consistency proves easier than determining direct connectivity in the configurations examined. Thinking and agentic inference also affect spatial operations unevenly: large motion gains accompany smaller improvements or declines elsewhere. Paired analysis makes these trade-offs explicit, showing that an improved dimension score can conceal subtask regressions and that an unchanged score can mask both corrections and newly introduced errors. SIGHT-Bench thus identifies where spatial capabilities diverge and which weaknesses remain unresolved by additional reasoning.

\providecommand{\cmark}{\ding{51}}
\providecommand{\xmark}{\ding{55}}

\section{Related Work}
\label{sec:related}

\subsection{Spatial Intelligence Benchmarks}
Spatial reasoning benchmarks cover object properties and relations~\citep{3dsrbench,spatialbench}, video and multi-image understanding~\citep{vsi,mmsi}, viewpoint-dependent judgments~\citep{viewspatial,allangles,spinbench}, and scene integration from partial views~\citep{mindcube,multiviewbench}. EASI organizes capabilities across benchmarks~\citep{easi}, SpatiaLab distinguishes fine-grained spatial tasks~\citep{wasi2026spatialab}, and FrontierSpatial aggregates datasets with heterogeneous acquisition protocols~\citep{faisal2026frontierspatial}. SIGHT-Bench complements these efforts by comparing spatial operations within a shared outdoor acquisition setting.

Outdoor benchmarks address top-down perception~\citep{hou2025_tdbench}, aerial spatial understanding~\citep{zhang2026_spatialsky,zhang2026_spatialuav}, air--ground alignment and navigation~\citep{li2026_airground}, and urban cross-view reasoning~\citep{xu2026_citycube}. SIGHT-Bench specifically uses changing viewing directions from stationary elevated cameras, making elevated viewpoints and fixed camera centers benchmark-wide constraints (\hyperref[tab:benchmark_comparison]{Table~\ref*{tab:benchmark_comparison}}). Its views share a camera location, unlike air--ground pairs, and its acquisition scope is narrower than general urban cross-view evaluation. Within this shared elevated-camera setting, scene correspondence and integration are evaluated alongside reference-dependent geometry, geographic motion, and local connectivity and routes.

\begin{table}[t]
\centering
\caption{\textbf{Comparison with related spatial-intelligence benchmarks.}}
\label{tab:benchmark_comparison}
\begingroup\scriptsize
\setlength{\tabcolsep}{3pt}
\renewcommand{\arraystretch}{1.05}
\begin{tabular*}{\linewidth}{@{\extracolsep{\fill}}lccccccc@{}}
\toprule
\textbf{Benchmark} &
\textbf{\shortstack{Elevated /\\Aerial Only}} &
\textbf{\shortstack{Multi-view\\Tasks}} &
\textbf{\shortstack{Viewpoint\\Tasks}} &
\textbf{\shortstack{Fixed\\Center}} &
\textbf{\shortstack{Frame\\Trans.}} &
\textbf{\shortstack{Global\\Integration}} &
\textbf{\shortstack{Navigation /\\Topology}} \\
\midrule

SpatiaLab~\citep{wasi2026spatialab}
& \xmark & -- & \cmark & \xmark & -- & -- & \cmark \\

VSI-Bench~\citep{vsi}
& \xmark & \cmark & \cmark & \xmark & \cmark & \cmark & \cmark \\

MMSI-Bench~\citep{mmsi}
& \xmark & \cmark & \cmark & \xmark & \cmark & \cmark & \cmark \\

All-Angles~\citep{allangles}
& \xmark & \cmark & \cmark & \xmark & \cmark & \cmark & \xmark \\

SpinBench~\citep{spinbench}
& \xmark & \cmark & \cmark & \xmark & \cmark & \xmark & \xmark \\

MindCube~\citep{mindcube}
& \xmark & \cmark & \cmark & \xmark & \cmark & \cmark & \xmark \\

MultiView-Bench~\citep{multiviewbench}
& \xmark & \cmark & \cmark & \xmark & \cmark & \cmark & \xmark \\

\midrule

TDBench~\citep{hou2025_tdbench}
& \cmark & \cmark & \xmark & \xmark & \xmark & \xmark & \xmark \\

SpatialSky-Bench~\citep{zhang2026_spatialsky}
& \cmark & \cmark & \xmark & \xmark & \xmark & \xmark & \xmark \\

SpatialUAV~\citep{zhang2026_spatialuav}
& \xmark & \cmark & \cmark & \xmark & \cmark & \xmark & \cmark \\

AirGroundBench~\citep{li2026_airground}
& \xmark & \cmark & \cmark & \xmark & \cmark & \cmark & \cmark \\

CityCube~\citep{xu2026_citycube}
& \xmark & \cmark & \cmark & \xmark & \cmark & \cmark & \cmark \\

\midrule

\textbf{SIGHT-Bench}
& \cmark & \cmark & \cmark & \cmark & \cmark & \cmark & \cmark \\

\bottomrule
\end{tabular*}

\par\smallskip
\begin{minipage}{\linewidth}\scriptsize
\cmark/\xmark: criterion met/not met; --: no explicit task protocol established. Elevated/Aerial Only and Fixed Center denote benchmark-wide acquisition constraints; other columns indicate explicit coverage of specific tasks. Multi-view includes temporal pairs. Viewpoint Tasks assess perspective changes, excluding in-plane rotations and altitude-only case studies. Frame Trans.: spatial reference-frame transformation; Global Integration: cross-view scene integration; Navigation/Topology: navigation, routes, or physical connectivity.
\end{minipage}
\endgroup
\end{table}

\subsection{Spatial Reasoning Enhancement in Multimodal Models}

Existing approaches develop spatial capabilities through data generation and specialized learning objectives. SpatialVLM generates synthetic spatial questions from real images~\citep{spatialvlm}, while SenseNova-SI examines capability transfer through diverse spatial training data~\citep{sensenovasi}. SpatialLadder progressively connects perception and reasoning~\citep{spatialladder}, and Spatial-SSRL uses verifiable spatial signals for self-supervised reinforcement learning~\citep{spatialssrl}.

Inference-time approaches support spatial reasoning through intermediate textual steps~\citep{vsi,mindcube,sensenovasi} and tool-assisted interaction. SpatialClaw guides successive Python actions with code-execution feedback~\citep{cho2026spatialclaw}, while pySpatial incorporates 3D reconstruction and novel-view rendering~\citep{luo2026pySpatial}. SIGHT-Bench examines the task-dependent effects of spatial specialization and inference-time enhancements through fine-grained evaluation, with paired predictions on the same set of four-choice benchmark questions distinguishing corrections from regressions across inference configurations.

\makeatletter
\providecommand{\captionof}[1]{\def\@captype{#1}\caption}
\makeatother

\setlength{\textfloatsep}{7pt}

\section{SIGHT-Bench: A Five-Dimensional Diagnostic Design}
\label{sec:benchmark}

SIGHT-Bench evaluates how models integrate view-dependent observations into scene-level spatial structure. It contains 1,000 four-choice questions from 2,688 images taken by 400 elevated outdoor cameras. Installation heights and configurations vary, but each camera rotates about a fixed center, requiring models to reconcile views without camera translation. Single views, multiple orientations, and temporal pairs retain occlusion, appearance variation, and object motion. These observation formats support spatial judgments within individual views and across orientations or temporal observations. The benchmark includes 215 GC, 158 SC, 200 VA, 200 WF, and 227 TN questions, with 42--200 per subtask. This setting supports studying egocentric and allocentric relations~\citep{klatzky1998allocentric} and integrating partial observations~\citep{vsi,multiviewbench}.

\par

\noindent\begin{minipage}[t]{.505\linewidth}
\vspace{0pt}
\paragraph{Diagnostic dimensions.}
We organize questions into five dimensions according to their primary
spatial operation (\hyperref[fig:taxonomy]{Figure~\ref*{fig:taxonomy}}).
\textit{Geometric Comparison (GC)} evaluates relative camera-to-object
distance, physical elevation, and inter-object distance.
\textit{Scene Configuration (SC)} evaluates relative object positions and
multi-object layouts.
\textit{Viewpoint Analysis (VA)} evaluates camera rotation and cross-view
correspondence involving scene elements or whole scenes.
\textit{World-Frame Motion (WF)} evaluates geographic object-motion
direction using camera-provided heading information.
\textit{Topological Navigation (TN)} evaluates view selection, spatial
consistency, direct connectivity, and route planning.
Together, these dimensions comprise 12 subtasks designed to probe
different spatial operations within a shared outdoor acquisition setting.
\end{minipage}\hfill
\begin{minipage}[t]{.475\linewidth}
\vspace{-1bp}\centering
\setlength{\abovecaptionskip}{2pt}
\includegraphics[width=.80\linewidth,trim=18 15 18 26,clip]{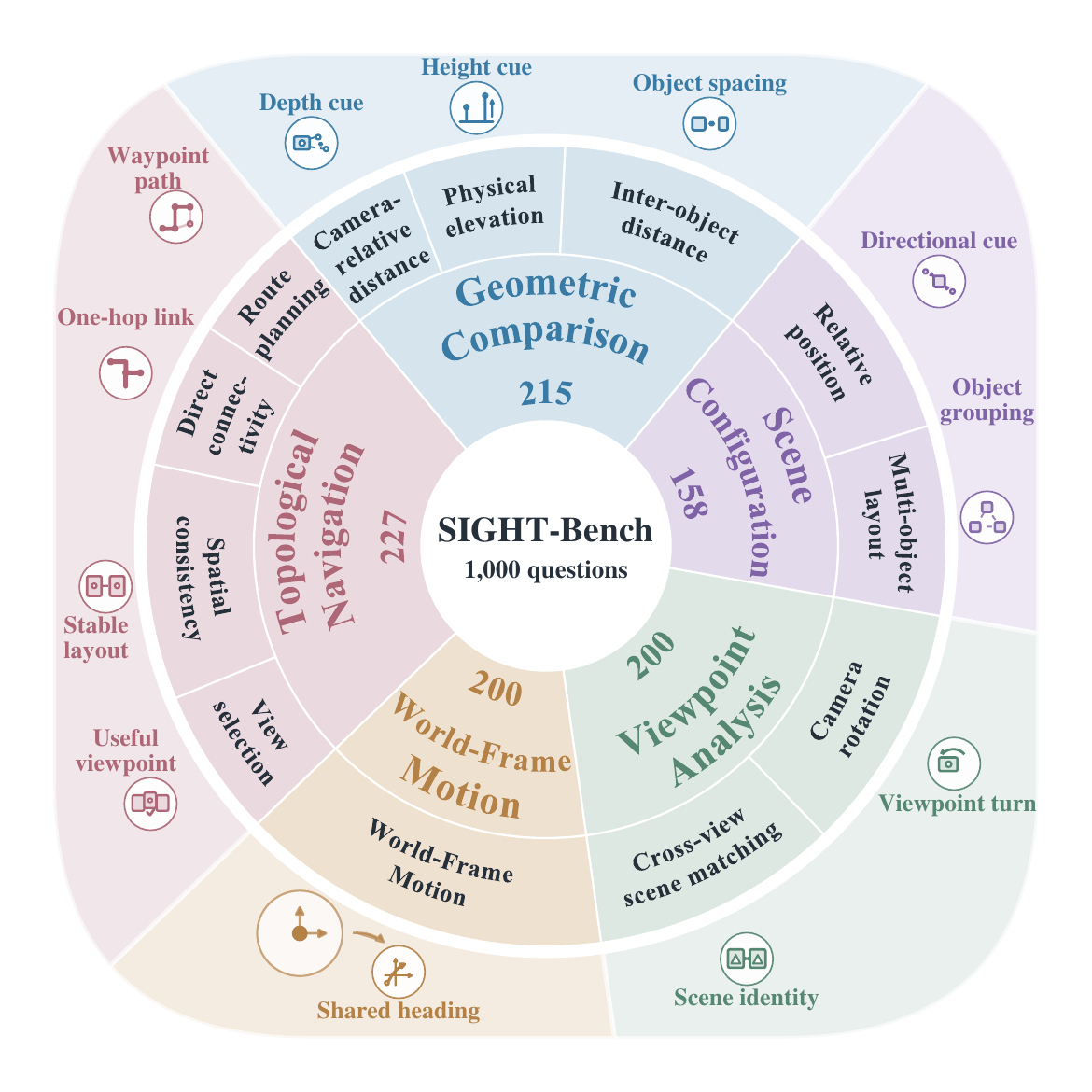}
\captionof{figure}{\textbf{Task taxonomy.}
Twelve subtasks span five dimensions. Counts show the number of questions in each dimension.}
\label{fig:taxonomy}
\end{minipage}\par

\setlength{\intextsep}{7pt}
\subsection{Benchmark Construction and Verification}
\label{sec:benchmark_construction}

\begin{figure}[!t]
\centering
\includegraphics[width=\linewidth,clip]{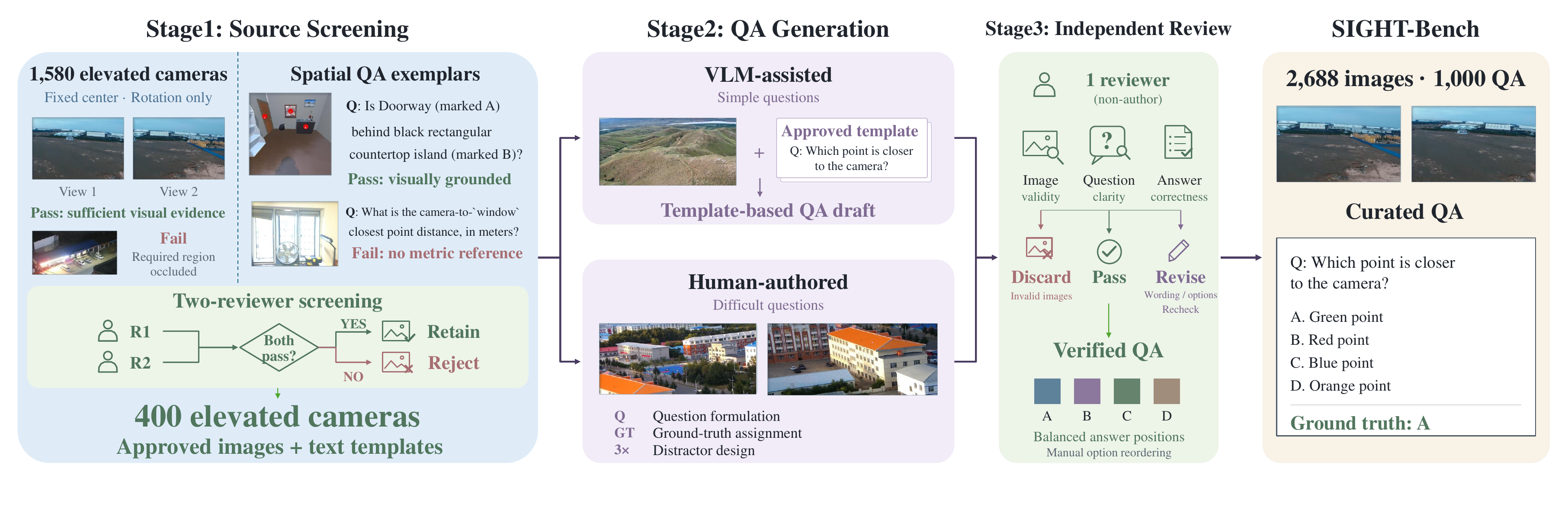}
\caption{\textbf{SIGHT-Bench construction pipeline.}
Initial source screening selects 400 of 1,580 elevated candidate cameras, providing a total of 2,688 real-world outdoor images. Question construction produces 1,500 candidate questions; independent review and systematic quality filtering retain 1,000 verified benchmark items with balanced correct-answer positions.}
\label{fig:benchmark_construction}
\end{figure}

\hyperref[fig:benchmark_construction]{Figure~\ref*{fig:benchmark_construction}} summarizes three main stages of our benchmark construction pipeline: initial source screening, spatial question construction and ground-truth answer annotation, followed by independent review and systematic quality filtering to obtain the final verified benchmark. Six individuals with research experience in computer vision and multimodal learning contributed to the overall benchmark construction and quality verification process across these three successive stages.

\bodyleadin{Stage 1: Source screening.}
We screen 1,580 candidate elevated cameras for observations suitable for
spatial question construction. Two reviewers assess source suitability,
target visibility, and the available spatial evidence, retaining
observations approved by both. This stage selects 400 cameras (25.3\%)
and 2,688 images for question construction across the five dimensions.

\bodyleadin{Stage 2: Question construction and answer annotation.}
We construct 1,500 candidate questions from the screened observations.
VLM assistance~\citep{bai2025qwen3vl} supports template-based question drafting, while human authors
write or revise questions involving multiple images or more complex
spatial reasoning. For each item, one author finalizes the question,
assigns the ground-truth answer from the visual evidence and task context,
and designs three plausible distractors. These options represent competing
directions, configurations, correspondences, or topological relations.
Reference and option images have explicit roles within the four-option evaluation format.

\bodyleadin{Ground-truth basis.}
GC labels encode relative depth, elevation, and inter-object distance.
SC and VA labels capture scene configurations, camera rotation, and
cross-view correspondence. WF combines temporally ordered frames with
heading metadata supplied by the camera to determine geographic motion
direction; all 200 WF questions explicitly provide this heading.
TN labels describe connectivity and routes inferred from the depicted
scene structure. \hyperref[app:examples]{Appendix~\ref*{app:examples}} presents annotated examples
for every subtask, including the reference images and answer options.

\bodyleadin{Stage 3: Verification and filtering.}
An independent annotator who did not construct the item reviews its
task alignment, visual evidence, wording, answer correctness and
uniqueness, and distractor plausibility. Items are excluded for blurred
imagery or otherwise insufficient visual evidence, unresolved answer
ambiguity, unintended textual cues that suggest the answer, or mismatch
with the intended subtask. Wording and option issues are revised during
review. Filtering and verification remove 500 of the 1,500 candidates,
yielding 1,000 final items (66.7\% retention). Manual option reordering balances correct-answer positions
(A: 247; B: 261; C: 256; D: 236).

\bodyleadin{Diagnostic reporting.}
We report dimension-level accuracy to characterize broad
spatial capability profiles across model families, and
subtask-level accuracy to identify performance differences
among individual spatial operations within each dimension.
We further compare paired model responses to the same
questions to distinguish corrections from newly introduced
errors across inference configurations.
Detailed experimental protocols and corresponding
quantitative results for the human reference and visual-input
removal control are presented in
Sections~\ref{sec:evaluation_setup} and~\ref{sec:overall_results},
respectively.

\section{Evaluation}
\label{sec:evaluation}

\subsection{Experimental Setup}
\label{sec:evaluation_setup}

\paragraph{Models and protocol.}
We evaluate 37 multimodal models spanning proprietary, general-purpose
open, and spatially specialized systems~\citep{bai2025qwen3vl,wang2025internvl35,sensenovasi}.
\hyperref[tab:main]{Table~\ref*{tab:main}} presents representative configurations.
\hyperref[app:model_inventory]{Appendix~\ref*{app:model_inventory}} reports the remaining results and documents the model families.
Direct model evaluations use VLMEvalKit~\citep{vlmevalkit} and each model's recommended inference configuration. API-based models are queried through official provider endpoints. For agentic inference, we use the framework-specific protocols for SpatialClaw and pySpatial described in \hyperref[app:agentic_subtasks]{Appendix~\ref*{app:agentic_subtasks}}. Each model receives
the question, four answer choices, and all associated images, including
image-based choices. We compute accuracy from extracted final answer options, counting invalid or
unparseable responses as incorrect unless a documented scoring exception applies.
For the archived Qwen3.8-27B run, recorded evaluator scores are used when no
explicit answer declaration can be recovered
(\hyperref[app:accuracy_uncertainty]{Appendix~\ref*{app:accuracy_uncertainty}}). GPT-5.5's
thinking and no-reasoning predictions are paired on the same questions.
We report item-level 95\% Wilson confidence intervals and count provenance
in \hyperref[app:accuracy_uncertainty]{Appendix~\ref*{app:accuracy_uncertainty}} (\hyperref[tab:ci_overall_main]{Tables~\ref*{tab:ci_overall_main}}
and~\ref{tab:ci_overall_additional}).

\bodyleadin{Baselines.}
We include uniform random guessing (25\%), a text-only
Qwen3-VL-8B~\citep{bai2025qwen3vl} control, and a human
reference~\citep{vsi,mmsi}. The text-only control receives the question and
four option texts, retaining only the original labels for image choices.
No images are provided~\citep{vqa_v2}. Five undergraduate students from
different academic majors independently answered all 1,000 questions
with the same observations and choices, without a time limit. None
participated in benchmark construction. We average human accuracies
within each dimension and weight them by category size. For the text-only
control, we compute accuracy as the fraction of the 1,000 predictions
that match the correct option
(\hyperref[app:baseline_aggregation]{Appendix~\ref*{app:baseline_aggregation}}).

\begin{table}[t]
\centering
\caption{\textbf{Main results across the five diagnostic dimensions.} Accuracy (\%). Representative configurations are shown; additional models are reported in \hyperref[tab:additional_models]{Table~\ref*{tab:additional_models}} (Appendix~\ref{app:model_inventory}). Group-wise best scores are bold (ties included; human and controls excluded). Scoring exceptions and item-level 95\% Wilson confidence intervals are documented in Appendix~\ref{app:accuracy_uncertainty}.}
\label{tab:main}
\begingroup
\footnotesize
\setlength{\tabcolsep}{4.0pt}
\renewcommand{\arraystretch}{1.16}
\begin{tabularx}{\linewidth}{Xcccccc}
\toprule
\rowcolor{SIGHTHeader}
\textbf{Model / configuration} & \textbf{GC} & \textbf{SC} & \textbf{VA} & \textbf{WF} & \textbf{TN} & \textbf{Overall} \\
\midrule
\rowcolor{SIGHTHeader}
\multicolumn{7}{l}{\bfseries Human and controls} \\
Human
& 98.1 & 81.8 & 91.5 & 95.0 & 82.7 & 90.1 \\
Random
& 25.0 & 25.0 & 25.0 & 25.0 & 25.0 & 25.0 \\
Text-only (Qwen3-VL-8B)~{\scriptsize\citep{bai2025qwen3vl}}
& 20.9 & 39.2 & 31.5 & 20.5 & 36.6 & 29.4 \\
\midrule
\rowcolor{SIGHTHeader}
\multicolumn{7}{l}{\bfseries Proprietary MLLMs} \\
Claude Opus 5.5 (thinking)~{\scriptsize\citep{anthropic2026opus55}}
& \textbf{83.3} & \textbf{57.0} & 81.5 & \textbf{98.5} & 74.9 & \textbf{79.9} \\
GPT-6.1-Sol (thinking)~{\scriptsize\citep{openai2026gpt61sol}}
& 76.7 & 51.3 & \textbf{87.0} & \textbf{98.5} & \textbf{77.5} & 79.3 \\
GPT-5.5 (thinking)~{\scriptsize\citep{openai2026gpt55}}
& 63.3 & 45.6 & 77.0 & 96.5 & 71.8 & 71.8 \\
Gemini-3.1-Pro~{\scriptsize\citep{google2026gemini31pro}}
& 64.7 & 42.4 & 78.0 & \textbf{98.5} & 67.0 & 71.1 \\
Qwen3.8-Max~{\scriptsize\citep{qwen2026qwen38}}
& 55.8 & 45.6 & 78.5 & 85.5 & 69.6 & 67.8 \\
\midrule
\rowcolor{SIGHTHeader}
\multicolumn{7}{l}{\bfseries Large Open-Weight Models} \\
Kimi-K3~{\scriptsize\citep{kimi2026k3}}
& 56.7 & 41.8 & \textbf{78.0} & \textbf{97.5} & \textbf{67.4} & \textbf{69.2} \\
GLM-5.3-Flash~{\scriptsize\citep{zai2026glm53flash}}
& \textbf{60.0} & \textbf{44.3} & 73.5 & 73.0 & 62.1 & 63.3 \\
MiMo-V2.6-Flash~{\scriptsize\citep{xiaomi2026mimo26}}
& 51.2 & 40.5 & 70.0 & 64.0 & 60.8 & 58.0 \\
Qwen3.8-Flash-Next~{\scriptsize\citep{qwen2026flashnext}}
& 48.4 & 42.4 & 75.5 & 45.5 & 63.0 & 55.6 \\
Qwen3-VL-235B-A22B~{\scriptsize\citep{bai2025qwen3vl}}
& 56.7 & 41.1 & 69.0 & 24.0 & 65.2 & 52.1 \\
\midrule
\rowcolor{SIGHTHeader}
\multicolumn{7}{l}{\bfseries Medium Open-Weight Models} \\
Gemma-4-31B-it~{\scriptsize\citep{gemma2026gemma4}}
& \textbf{51.2} & 42.4 & 55.0 & \textbf{58.0} & \textbf{67.0} & \textbf{55.5} \\
Qwen3.8-27B~{\scriptsize\citep{qwen2026qwen38}}
& 44.2 & \textbf{46.8} & 70.5 & 34.5 & 60.4 & 51.6 \\
Qwen3.5-35B-A3B~{\scriptsize\citep{qwen2026qwen35}}
& 48.4 & 43.0 & \textbf{74.5} & 24.5 & 60.4 & 50.7 \\
\midrule
\rowcolor{SIGHTHeader}
\multicolumn{7}{l}{\bfseries Small Open-Weight Models} \\
Qwen3.5-9B~{\scriptsize\citep{qwen2026qwen35}}
& \textbf{44.7} & 42.4 & \textbf{73.0} & 22.5 & \textbf{56.4} & \textbf{48.2} \\
InternVL3.5-8B~{\scriptsize\citep{wang2025internvl35}}
& 39.5 & 43.7 & 64.5 & 26.0 & 54.6 & 45.9 \\
MiMo-VL-7B-SFT~{\scriptsize\citep{xiaomi2025mimovl}}
& 42.3 & 41.1 & 57.5 & 25.0 & 51.1 & 43.7 \\
InternVL3-8B~{\scriptsize\citep{zhu2025internvl3}}
& 35.8 & 42.4 & 58.0 & 20.5 & 50.2 & 41.5 \\
Qwen3-VL-8B~{\scriptsize\citep{bai2025qwen3vl}}
& 34.4 & \textbf{51.9} & 53.5 & 22.5 & 44.1 & 40.8 \\
NEO-9B-SFT~{\scriptsize\citep{diao2025neo}}
& 36.3 & 48.7 & 28.5 & 23.0 & 47.6 & 36.6 \\
NEO-OV-9B~{\scriptsize\citep{diao2026neoov}}
& 30.7 & 44.9 & 23.5 & \textbf{32.0} & 41.4 & 34.2 \\
\midrule
\rowcolor{SIGHTHeader}
\multicolumn{7}{l}{\bfseries Spatially enhanced models} \\
SenseNova-SI (Qwen3-VL-8B)~{\scriptsize\citep{sensenovasi}}
& \textbf{48.4} & 49.4 & \textbf{75.5} & 30.0 & \textbf{57.3} & \textbf{52.3} \\
VST-7B-SFT~{\scriptsize\citep{yang2025vst}}
& 46.5 & 43.0 & 66.5 & \textbf{53.5} & 44.1 & 50.8 \\
SenseNova-SI (InternVL3-8B)~{\scriptsize\citep{sensenovasi}}
& 47.0 & \textbf{51.3} & 73.5 & 19.0 & 48.9 & 47.8 \\
Spatial-SSRL-7B~{\scriptsize\citep{spatialssrl}}
& 42.8 & 48.1 & 57.5 & 21.5 & 44.9 & 42.8 \\
\bottomrule
\end{tabularx}
\endgroup
\end{table}

\subsection{Main Results}
\label{sec:overall_results}
\bodyleadin{Proprietary models generally outperform open-weight models.} As shown in \hyperref[tab:main]{Table~\ref*{tab:main}}, Claude Opus 5.5 \citep{anthropic2026opus55} achieves the highest overall accuracy of 79.9\% among all evaluated models, followed closely by GPT-6.1-Sol \citep{openai2026gpt61sol}. Among general-purpose open-weight models,
Kimi-K3~\citep{kimi2026k3} exhibits the strongest overall performance at 69.2\%, while SenseNova-SI~\citep{sensenovasi} achieves the best result among spatially enhanced models. Nevertheless, even the most advanced models remain considerably weaker than humans across several spatial dimensions. 

\bodyleadin{Spatial specialization yields selective improvements.}
Both SenseNova-SI checkpoints outperform their backbones in overall accuracy,
raising the score from 40.8\% to 52.3\% for Qwen3-VL-8B~\citep{bai2025qwen3vl}
and from 41.5\% to 47.8\% for InternVL3-8B~\citep{zhu2025internvl3}.
Both improve on GC and VA, with the largest gains in VA (22.0 and 15.5
percentage points, respectively). On SC, however, accuracy falls from
51.9\% to 49.4\% for the Qwen-based checkpoint but rises from 42.4\% to
51.3\% for the InternVL-based checkpoint. The pattern reverses on WF and TN,
where the Qwen-based checkpoint improves and the InternVL-based checkpoint declines.

\bodyleadin{Visual evidence contributes differently across spatial dimensions. } Removing all images reduces Qwen3-VL-8B accuracy from 40.8\% to 29.4\% overall, a drop of 11.4 percentage points. Accuracy decreases across all five dimensions. The largest drop occurs in VA (53.5\% to 31.5\%) and the smallest in WF (22.5\% to 20.5\%). Both WF scores fall below the 25\% chance level.

\begin{figure}[t]
\centering
\includegraphics[width=\linewidth]{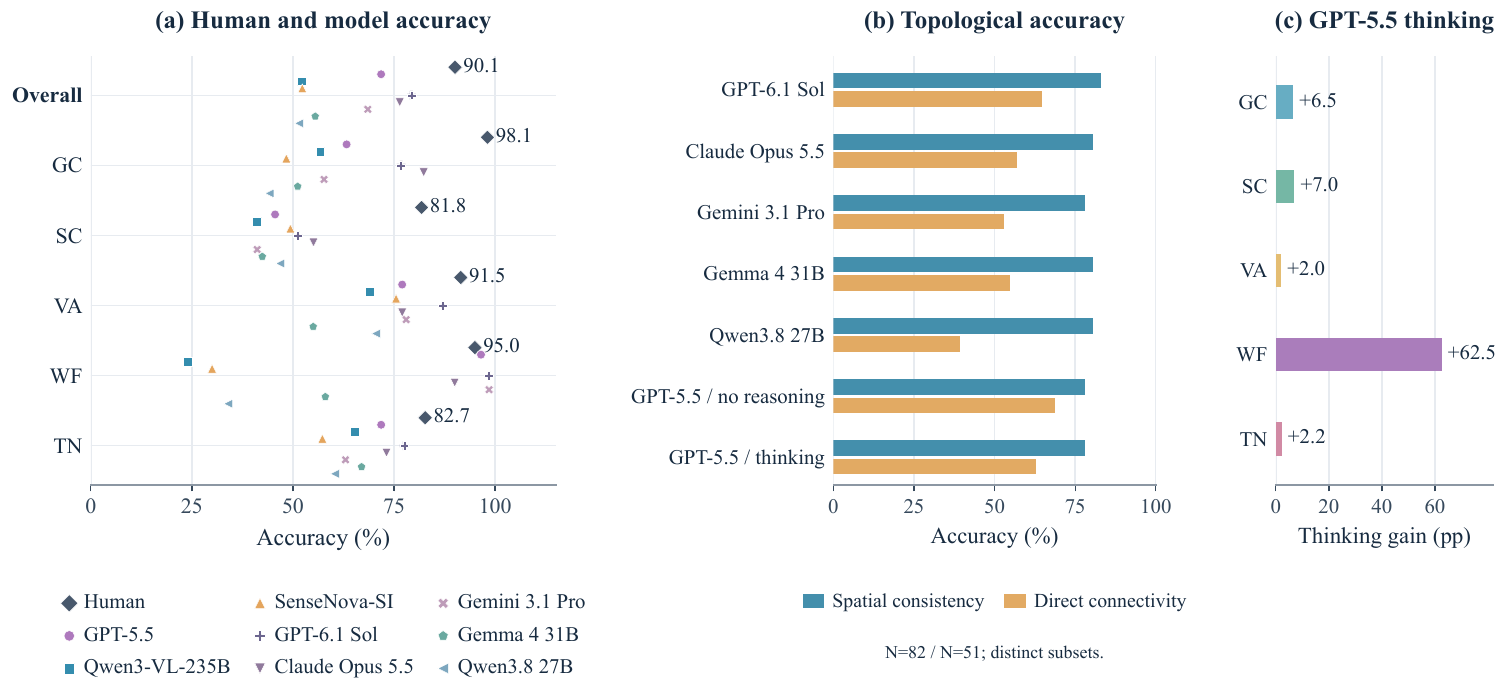}
\caption{\textbf{Spatial performance and thinking gains.}
(a) Human and model accuracy. (b) Spatial Consistency ($N=82$) and
Direct Connectivity ($N=51$). (c) GPT-5.5 thinking gains (pp).}
\label{fig:intervention_summary}
\end{figure}

\subsection{Human--Model Gaps in Spatial Reasoning}
\label{sec:human_model_gap}
\bodyleadin{Human--model gaps vary considerably across spatial dimensions.}As shown in \hyperref[fig:intervention_summary]{Figure~\ref*{fig:intervention_summary}a}, human participants achieve an overall accuracy of 90.1\%, outperforming all evaluated models on SIGHT-Bench. However, this advantage is not uniform across the five spatial dimensions. Several leading models slightly surpass human performance on WF, while substantial gaps remain in GC and particularly SC. Notably, even the highest model accuracy on SC remains
24.8 percentage points below the human reference.
These contrasting results reveal distinct spatial capability
profiles, with strong motion reasoning coexisting with weaker
geometric and scene configuration judgments. The best model scores in VA and TN fall within six
percentage points of the human reference, whereas the
corresponding gaps in GC and SC are substantially larger
(\hyperref[tab:main]{Table~\ref*{tab:main}}).

\bodyleadin{Similar overall performance does not imply similar spatial capabilities.}
Despite differing by only 0.6 percentage points in overall
accuracy, Claude Opus 5.5 and GPT-6.1-Sol exhibit complementary
strengths. The former performs better in GC and SC, whereas
the latter achieves stronger results in VA and TN. Their
capability profiles demonstrate that aggregate accuracy
alone provides an incomplete characterization of spatial
intelligence.
\hyperref[fig:intervention_summary]{Figure~\ref*{fig:intervention_summary}b}
further reveals differences between spatial consistency
and direct connectivity within TN, as examined in
Section~\ref{sec:local_to_global}.

\begin{table}[t]
\centering
\caption{\textbf{Direct and agentic inference on SIGHT-Bench.}
Accuracy (\%). NoTool denotes direct inference. For backbones evaluated in multiple settings, bold marks the best score in each column.}
\label{tab:agentic_results}
\begingroup
\footnotesize
\setlength{\tabcolsep}{4.0pt}
\renewcommand{\arraystretch}{1.16}
\begin{tabularx}{\linewidth}{Xlcccccc}
\toprule
\rowcolor{SIGHTHeader}
\textbf{Model} & \textbf{Setting} & \textbf{GC} & \textbf{SC}
& \textbf{VA} & \textbf{WF} & \textbf{TN} & \textbf{Overall} \\
\midrule
 & NoTool & 44.2 & \textbf{46.8} & \textbf{70.5} & 34.5 & \textbf{60.4} & 51.6 \\
Qwen3.8-27B~{\scriptsize\citep{qwen2026qwen38}} & pySpatial & 39.1 & 39.9 & 51.0 & 75.5 & 55.1 & 52.5 \\
 & SpatialClaw & \textbf{50.7} & 42.4 & 70.0 & \textbf{86.5} & 55.9 & \textbf{61.6} \\
\midrule
 & NoTool & \textbf{48.4} & 43.0 & \textbf{74.5} & 24.5 & \textbf{60.4} & 50.7 \\
Qwen3.5-35B-A3B~{\scriptsize\citep{qwen2026qwen35}} & pySpatial & 39.1 & 41.1 & 53.0 & 30.5 & 49.8 & 42.9 \\
 & SpatialClaw & 46.0 & \textbf{44.3} & 61.0 & \textbf{69.5} & 54.6 & \textbf{55.4} \\
\bottomrule
\end{tabularx}
\endgroup
\end{table}

\subsection{Effects of Thinking on Spatial Reasoning}
\label{sec:scaling_thinking}

\bodyleadin{Thinking predominantly benefits world-frame motion reasoning.}
\hyperref[fig:intervention_summary]{Figure~\ref*{fig:intervention_summary}c}
compares GPT-5.5's performance with and without thinking across
the five spatial dimensions using paired predictions on the same
questions. Enabling thinking improves overall accuracy from
55.9\% to 71.8\%, with WF accounting for 78.6\% of the net
additional correct answers. In contrast, the remaining dimensions
exhibit considerably smaller improvements. The camera heading supplied in WF may help separate image-relative direction estimation from conversion to a geographic direction. We next examine whether gains from agentic inference are
similarly concentrated in world-frame motion reasoning.

\subsection{Effects of Agentic Spatial Reasoning}
\label{sec:agentic_spatial_reasoning}

\bodyleadin{SpatialClaw primarily improves world-frame motion reasoning.}
As shown in
\hyperref[tab:agentic_results]{Table~\ref*{tab:agentic_results}},
SpatialClaw~\citep{cho2026spatialclaw}, with external perception
modules disabled, improves overall accuracy on both evaluated
backbones compared with direct inference. The gains in WF
more than account for the overall improvements, with
Qwen3.8-27B improving from 34.5\% to 86.5\% on WF.
Meanwhile, performance in VA and TN declines on both
backbones, while changes in GC and SC depend on the
underlying model. Further subtask-level analysis reveals
different changes in Direct Connectivity across backbones,
alongside a consistent decline in Route Planning
(\hyperref[app:agentic_subtasks]{Appendix~\ref*{app:agentic_subtasks}}).

\bodyleadin{Perception-enabled agentic inference exhibits backbone-dependent effects.}
We further evaluate the full perception-enabled pySpatial
pipeline across six backbones. As shown in
\hyperref[tab:agentic_results]{Table~\ref*{tab:agentic_results}},
WF is the only dimension that improves over direct inference
on both Qwen backbones. For Qwen3.8-27B, the substantial
improvement in WF offsets performance declines in the other
dimensions, resulting in a modest overall gain. In contrast,
the smaller motion gain on Qwen3.5-35B-A3B is accompanied
by a decline in overall accuracy from 50.7\% to 42.9\%.
Together with the thinking comparison, these results reveal
a common concentration of inference-time gains in world-frame
motion reasoning, with distinct performance changes across
the remaining spatial dimensions.

\section{Diagnostic Analysis}
\label{sec:diagnostic}

We further examine the differences in spatial capabilities observed in \hyperref[sec:evaluation]{Section~\ref*{sec:evaluation}}. Following diagnostic spatial
evaluation~\citep{vsi} and compositional and behavioral
analysis~\citep{clevr,gqa,checklist}, we compare subtask-level
performance, analyze paired answer changes, and examine
representative reasoning examples. Detailed results for each of the 12 subtasks appear in
\hyperref[app:l2_results]{Appendix~\ref*{app:l2_results}}
(\hyperref[tab:l2_gc_sc]{Tables~\ref*{tab:l2_gc_sc}}
and~\ref{tab:l2_va_wf_tn}).

\begin{figure}[t]
\centering
\includegraphics[width=\linewidth]{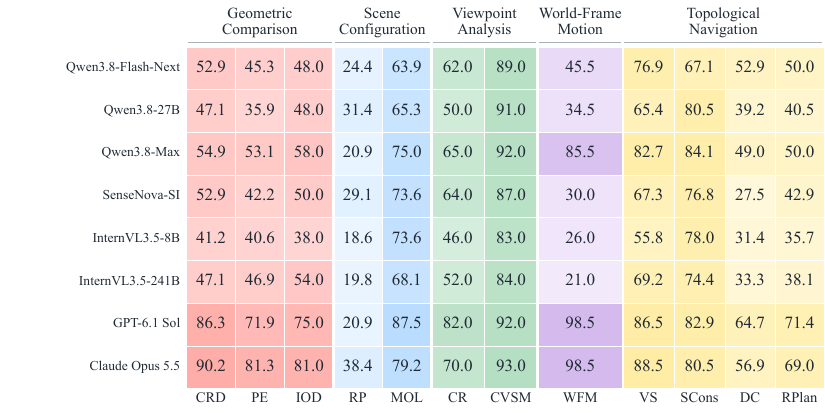}
\caption{\textbf{Subtask accuracy across five spatial dimensions (\%).}
All 12 subtasks are shown for eight models. SenseNova-SI uses Qwen3-VL-8B as its backbone.
Colors indicate dimensions. For subtask abbreviations, see \hyperref[tab:l2_gc_sc]{Tables~\ref*{tab:l2_gc_sc}} and~\ref{tab:l2_va_wf_tn}.
View Selection denotes Adjacent View Matching.}
\label{fig:diagnostic_summary}
\end{figure}

\subsection{Reference-Dependent Geometric Reasoning}
\label{sec:geometry_diagnostic}

\bodyleadin{Geometric reasoning performance varies across spatial references.}
As shown in
\hyperref[fig:diagnostic_summary]{Figure~\ref*{fig:diagnostic_summary}},
both Claude Opus 5.5 and GPT-6.1-Sol achieve their highest
geometric accuracy on Camera-Relative Distance.
GPT-6.1-Sol achieves 86.3\% on this subtask but 71.9\%
on Physical Elevation. Notably, all eight representative
models score higher on Camera-Relative Distance than
on Physical Elevation. The former compares distances
to the camera, whereas the latter requires estimating
relative heights along the world vertical. In contrast,
Qwen3.8-Max and InternVL3.5-241B achieve their strongest
geometric results on Inter-Object Distance, which uses
another scene object as the spatial reference. These
differences reveal distinct capability profiles across
the three geometric relations.

\bodyleadin{Spatial specialization and thinking favor different geometric relations.}
Compared with its backbone, the Qwen-based SenseNova-SI
checkpoint improves across all three geometric subtasks,
with the largest gain in Camera-Relative Distance,
where accuracy increases from 35.3\% to 52.9\%.
In contrast, enabling thinking in GPT-5.5 improves
Inter-Object Distance accuracy from 58.0\% to 73.0\%,
while yielding limited gains in Physical Elevation
and reducing Camera-Relative Distance accuracy.
The two comparisons reveal different patterns of
improvement: spatial specialization benefits all three
geometric relations in the evaluated checkpoint, while
the effects of thinking vary with the spatial reference
specified in each geometric reasoning task.

\begin{figure}[t]
\centering
\includegraphics[width=\linewidth]{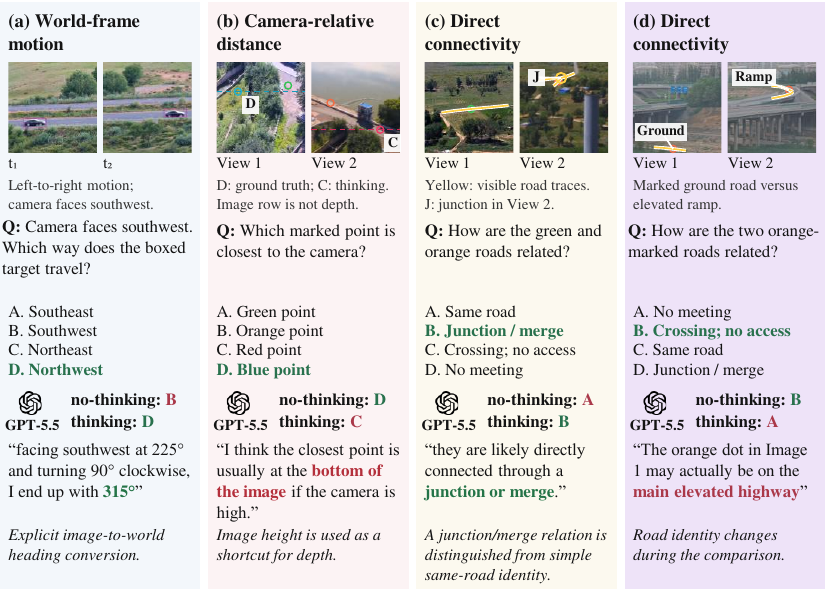}
\caption{\textbf{GPT-5.5 answer changes with thinking.} (a, c) Corrections in world-frame motion and connectivity. (b, d) Regressions in camera-relative distance and connectivity. Excerpts from the thinking-enabled responses show the reasoning associated with each individual answer change.}
\label{fig:thinking_cases}
\end{figure}

\subsection{Spatial Evidence and Topological Reasoning}
\label{sec:local_to_global}
\label{sec:topological_gap}

TN encompasses four spatial operations: View Selection,
Spatial Consistency, Direct Connectivity, and Route
Planning. These operations cover both the assessment
of spatial evidence and the determination of physical
connections and feasible routes, which are important
for visually grounded navigation and video spatial
reasoning~\citep{anderson2018vln,vsi}.

\bodyleadin{Models perform better on spatial consistency than direct connectivity.}
As shown in
\hyperref[fig:intervention_summary]{Figure~\ref*{fig:intervention_summary}b},
all seven evaluated configurations achieve higher accuracy
on Spatial Consistency than on Direct Connectivity.
Claude Opus 5.5, for example, achieves 80.5\% on Spatial
Consistency but only 56.9\% on Direct Connectivity.
Direct Connectivity is also the lowest-scoring TN subtask
for both Claude Opus 5.5 and GPT-6.1-Sol in
\hyperref[fig:diagnostic_summary]{Figure~\ref*{fig:diagnostic_summary}}.
From an elevated viewpoint, roads can appear to intersect while lying at different heights, so visual overlap alone cannot establish physical access.

\bodyleadin{Route planning remains more challenging than view selection.}
\hyperref[fig:diagnostic_summary]{Figure~\ref*{fig:diagnostic_summary}}
reveals a consistent performance gap between View
Selection and Route Planning across the eight representative
models. For instance, Qwen3.8-Flash-Next achieves 76.9\%
on View Selection but only 50.0\% on Route Planning.
Across these distinct question subsets, models exhibit
higher accuracy in selecting and comparing spatial
evidence than in judging physical connections and
feasible routes.

\subsection{Directional Reasoning and Layout Understanding}
\label{sec:configuration_diagnostic}

\bodyleadin{Directional reasoning substantially lags behind layout understanding.}
As shown in
\hyperref[fig:diagnostic_summary]{Figure~\ref*{fig:diagnostic_summary}},
all eight representative models achieve higher accuracy
on Multi-Object Layout than on Relative Position.
GPT-6.1-Sol, for example, scores 87.5\% on Multi-Object Layout and 20.9\% on Relative Position, where it must judge direction relative to a specified reference.

\bodyleadin{Thinking predominantly benefits layout understanding.}
Enabling thinking in GPT-5.5 improves Multi-Object Layout
accuracy from 55.6\% to 75.0\%, while Relative Position
exhibits a slight decline. The layout gain remains significant after Holm correction across all 12 subtasks (adjusted $p=0.0283$;
\hyperref[app:paired_statistics]{Appendix~\ref*{app:paired_statistics}}).
Better layout judgments account for the overall SC gain. A representative directional error involving a front--rear reversal appears in \hyperref[app:failure_cases]{Appendix~\ref*{app:failure_cases}}.

\subsection{Paired Analysis of Thinking-Induced Changes}
\label{sec:thinking_diagnostic}

\bodyleadin{Thinking induces both corrections and regressions in topological reasoning.}
\hyperref[tab:thinking_transitions]{Table~\ref*{tab:thinking_transitions}}
compares GPT-5.5 predictions on the same questions across
the four TN subtasks, distinguishing corrections from
newly introduced errors. Spatial Consistency illustrates
how these changes can cancel out: three wrong answers
become correct and three correct answers become wrong,
leaving accuracy at 78.0\%. The unchanged accuracy
therefore conceals changes in the correctness of individual
predictions.

Route Planning is the only TN subtask with a positive
net change, recording 14 corrections and four regressions,
whereas View Selection and Direct Connectivity exhibit
net declines. Across all TN subtasks, thinking produces
20 corrections and 15 regressions, yielding five additional
correct answers. The observed improvement in Route Planning
does not reach statistical significance after Holm correction
across the 12 subtasks (adjusted $p=0.278$;
\hyperref[app:paired_statistics]{Appendix~\ref*{app:paired_statistics}}).
The paired counts show how corrections and new errors were distributed across topological operations.

\begin{table}[t]
\centering
\setlength{\abovecaptionskip}{0pt}
\caption{\textbf{Paired GPT-5.5 changes differ across topological
judgments.} Accuracy is no-reasoning $\rightarrow$ thinking.
Net change equals corrections minus regressions.}
\label{tab:thinking_transitions}
\begingroup
\small
\setlength{\tabcolsep}{3pt}
\renewcommand{\arraystretch}{1.08}
\begin{tabular*}{\linewidth}{@{\extracolsep{\fill}}lccrrr@{}}
\toprule
\textbf{Subset} & \textbf{N} & \textbf{Accuracy} (\%) & \textbf{Corrections} & \textbf{Regressions} & \textbf{Net} \\
\midrule
View Selection & 52 & 84.6\,\(\rightarrow\)\,80.8 & 2 & 4 & \textminus{}2 \\
Spatial Consistency & 82 & 78.0\,\(\rightarrow\)\,78.0 & 3 & 3 & 0 \\
Direct Connectivity & 51 & 68.6\,\(\rightarrow\)\,62.7 & 1 & 4 & \textminus{}3 \\
Route Planning & 42 & 35.7\,\(\rightarrow\)\,59.5 & 14 & 4 & +10 \\
\bottomrule
\end{tabular*}
\endgroup
\end{table}

\subsection{Qualitative Analysis of Thinking}
\label{sec:failure_patterns}
\label{sec:qualitative_thinking}

\bodyleadin{Corrections and regressions reveal different spatial reasoning patterns.}
\hyperref[fig:thinking_cases]{Figure~\ref*{fig:thinking_cases}}
illustrates representative answer changes in GPT-5.5
after enabling thinking. In
\hyperref[fig:thinking_cases]{Figure~\ref*{fig:thinking_cases}a},
the model correctly transforms image-relative motion
into a geographic direction using the provided camera
heading. Similarly, panel (c) shows a correction from
a same-road judgment to a junction or merge. In contrast,
the regression in panel (b) involves treating vertical
image position as a proxy for physical depth, leading
to an incorrect distance judgment. Panel (d) illustrates
an incorrect cross-view association between a ground-level
road and an elevated highway, resulting in an erroneous
connectivity judgment. The cases illustrate how reference-frame transformations, geometric assumptions, and cross-view associations figure in the paired results in
\hyperref[app:paired_statistics]{Appendix~\ref*{app:paired_statistics}}.

\section{Conclusion}
\label{sec:conclusion}

SIGHT-Bench evaluates complementary spatial judgments in a shared elevated-camera setting. Strong motion reasoning can coexist with weak geometric, positional, or topological judgments, and inference-time enhancements can improve some capabilities while introducing regressions elsewhere. Evaluating the breadth and consistency of these abilities can help identify persistent bottlenecks and assess whether future advances deliver broader spatial competence.

\bibliographystyle{iclr2027_conference}
\bibliography{references}

\appendix
\DeclareRobustCommand{\balanceAppendixLines}{%
  \rightskip=0pt\relax}
\section{Appendix}

\subsection{Task Examples}
\label{app:examples}

\begin{figure}[!htbp]
\centering
\includegraphics[width=\linewidth]{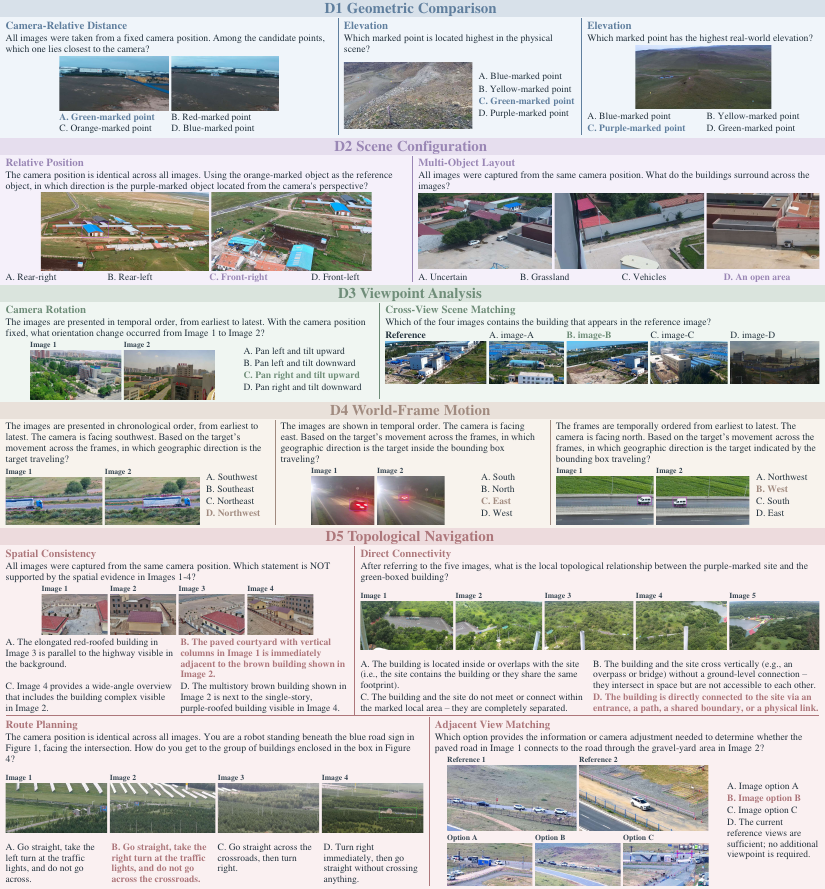}
\caption{\balanceAppendixLines\textbf{Representative task examples across the five dimensions.}
Rows correspond to Geometric Comparison (GC), Scene Configuration (SC),
Viewpoint Analysis (VA), World-Frame Motion (WF), and Topological
Navigation (TN). Examples show the questions, observations, and
answer-option formats used in the benchmark.}
\label{fig:task_examples}
\end{figure}

\hyperref[fig:task_examples]{Figure~\ref*{fig:task_examples}} presents representative questions across
the five dimensions and their constituent subtasks. The examples
show how single views, multiple orientations, and temporal pairs
support different spatial judgments within the shared camera setting.

\subsection{Additional Qualitative Failure Cases}
\label{app:failure_cases}

\begin{figure}[!htbp]
\centering
\includegraphics[width=\linewidth]{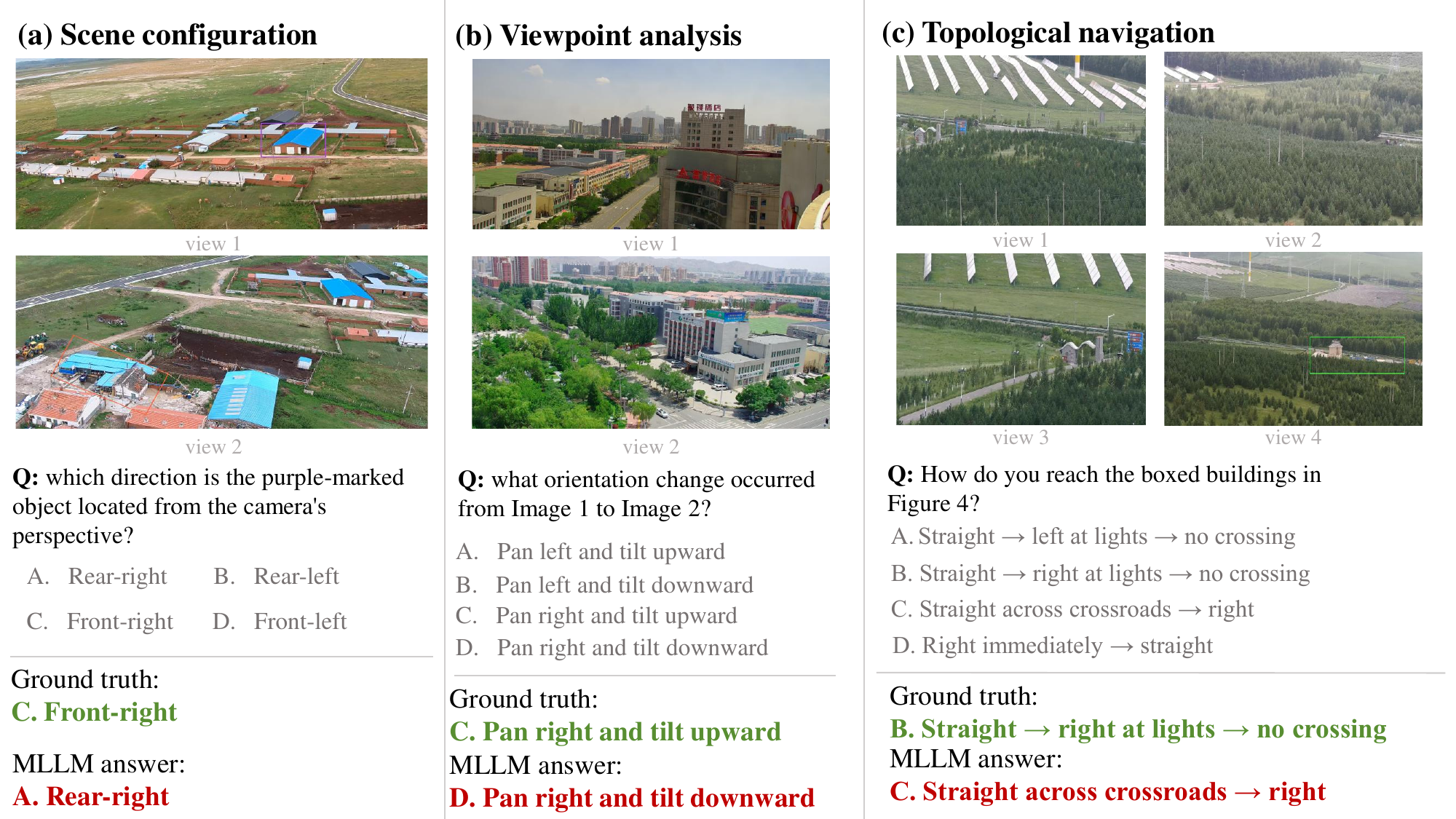}
\caption{\textbf{Representative errors in configuration, viewpoint, and
navigation judgments.} (a) The SC prediction preserves the rightward
component but reverses front and rear. (b) The VA prediction preserves
the horizontal pan direction but reverses the vertical tilt.
(c) The TN prediction crosses the intersection before turning right,
instead of turning right at the traffic lights without crossing.
Green denotes the ground-truth answer and red the incorrect prediction.}
\label{fig:failure_cases}
\end{figure}

\hyperref[fig:failure_cases]{Figure~\ref*{fig:failure_cases}} illustrates partial relation preservation and a route-transition error.

\bodyleadin{Partial relation preservation.}
In the SC example, the ground truth is front-right and the predicted answer is rear-right. The model retains the lateral relation but reverses the depth component. In VA, both answers indicate a rightward pan, while the prediction changes an upward tilt to a downward tilt. Partially correct spatial judgments can therefore yield incorrect combined answers.

\bodyleadin{Route-transition violation.}
The correct TN route proceeds straight, turns right at the traffic lights, and avoids crossing the intersection. The predicted route instead proceeds straight across the crossroads before turning right. This transition determines whether the predicted route respects the connections between the different roads shown in the depicted scene.

\subsection{Matched-Backbone Capability Profiles}
\label{app:additional}

\begin{figure}[!htbp]
\centering
\includegraphics[width=\linewidth]{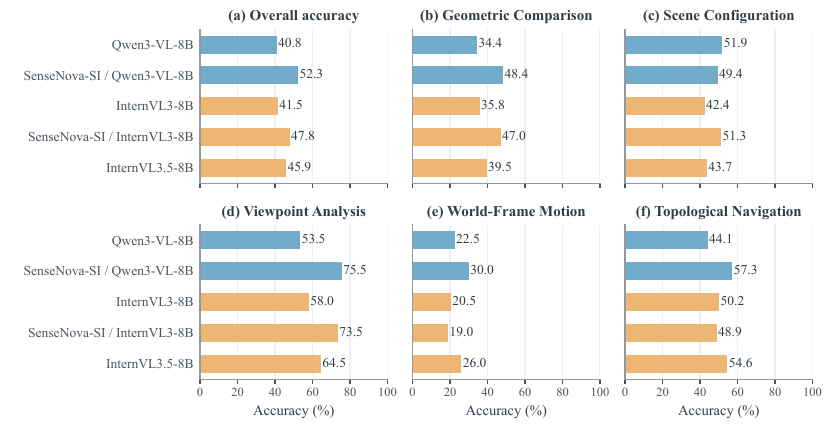}
\caption{\balanceAppendixLines\textbf{Capability profiles of the evaluated 8B checkpoints.}
Overall and dimension-level accuracies for Qwen3-VL-8B, InternVL3-8B,
InternVL3.5-8B, and the two corresponding SenseNova-SI checkpoints.
The matched bases distinguish specialization gains from differences
between general-purpose model families.}
\label{fig:eight_profiles}
\end{figure}

\hyperref[fig:eight_profiles]{Figure~\ref*{fig:eight_profiles}} compares SenseNova-SI with its Qwen3-VL-8B and InternVL3-8B bases. InternVL3.5-8B is shown as a separate general-purpose checkpoint. Both backbones improve on GC and VA, while changes in SC, WF, and TN differ between the two backbones.

\subsection{Subtask Distribution}
\label{app:subtask_distribution}

\hyperref[tab:subtask_distribution]{Table~\ref*{tab:subtask_distribution}} reports all 12 subtask sizes.
Subtask membership follows the dataset's recorded second-level labels;
item IDs link this membership to each model's prediction record.
The four TN subsets sum to 227 questions, matching the dimension
total used in the main results.

\begin{table}[!htbp]
\centering
\caption{\textbf{Question counts by dimension and subtask.}}
\label{tab:subtask_distribution}
\begingroup\small
\setlength{\tabcolsep}{6pt}
\begin{tabular*}{\linewidth}{@{\extracolsep{\fill}}llr@{}}
\toprule
Dimension & Subtask & $N$ \\
\midrule
GC & Camera-Relative Distance & 51 \\
GC & Physical Elevation & 64 \\
GC & Inter-Object Distance & 100 \\
SC & Relative Position & 86 \\
SC & Multi-Object Layout & 72 \\
VA & Camera Rotation & 100 \\
VA & Cross-View Scene Matching & 100 \\
WF & World-Frame Motion & 200 \\
TN & View Selection & 52 \\
TN & Spatial Consistency & 82 \\
TN & Direct Connectivity & 51 \\
TN & Route Planning & 42 \\
\midrule
Total & & 1,000 \\
\bottomrule
\end{tabular*}
\endgroup
\end{table}

\subsection{Evaluated Model Families and Sources}
\label{app:model_inventory}

The following documentation identifies the model families evaluated in \hyperref[tab:main]{Tables~\ref*{tab:main}} and~\ref{tab:additional_models}.

\bodyleadin{Proprietary models.}
We evaluate GPT-5.5 and GPT-6.1-Sol~\citep{openai2026gpt55,openai2026gpt61sol};
Claude Opus 4.8, Opus 5.5, and Fable
5.1~\citep{anthropic2026opus48,anthropic2026opus55,anthropic2026fable51};
Gemini 3.1 Pro and Gemini 3.8
Flash~\citep{google2026gemini31pro,google2026gemini38flash}; and
Qwen3.8-Max~\citep{qwen2026qwen38}.

\bodyleadin{General-purpose open models.}
The evaluated families include Qwen3-VL~\citep{bai2025qwen3vl},
Qwen3.5~\citep{qwen2026qwen35},
Qwen3.8~\citep{qwen2026qwen38,qwen2026flashnext},
InternVL3 and InternVL3.5~\citep{zhu2025internvl3,wang2025internvl35},
Gemma 4~\citep{gemma2026gemma4},
Kimi-K3 and Kimi-VL~\citep{kimi2026k3,kimi2025vl},
GLM-5.3-Flash and GLM-4.6V~\citep{zai2026glm53flash,zai2025glm46v},
MiMo-V2.6 and MiMo-VL~\citep{xiaomi2026mimo26,xiaomi2025mimovl},
DeepSeek-V4.1-Flash~\citep{deepseek2026v41flash},
Step3-VL-10B~\citep{huang2026step3vl}, and
NEO and NEO-OV~\citep{diao2025neo,diao2026neoov}.

\bodyleadin{Spatially specialized models.}
Our evaluation of spatially specialized models covers the Qwen3-VL-8B- and InternVL3-8B-based SenseNova-SI checkpoints~\citep{sensenovasi}, VST-7B-SFT~\citep{yang2025vst}, and Spatial-SSRL-7B~\citep{spatialssrl}.

\begin{table}[!htbp]
\centering
\caption{\balanceAppendixLines\textbf{Additional model results across the five diagnostic dimensions.} Accuracy (\%). These configurations complement \hyperref[tab:main]{Table~\ref*{tab:main}}; Overall is the rightmost column. For DeepSeek-V4.1-Flash, high-effort denotes native direct inference with reasoning effort set to \texttt{high}. Group-wise best scores are bold (ties included). Scoring exceptions and item-level 95\% Wilson confidence intervals are documented in Appendix~\ref{app:accuracy_uncertainty}.}
\label{tab:additional_models}
\begingroup
\footnotesize
\setlength{\tabcolsep}{4.0pt}
\renewcommand{\arraystretch}{1.13}
\begin{tabularx}{\linewidth}{Xcccccc}
\toprule
\rowcolor{SIGHTHeader}
\textbf{Model / configuration} & \textbf{GC} & \textbf{SC} & \textbf{VA} & \textbf{WF} & \textbf{TN} & \textbf{Overall} \\
\midrule
\rowcolor{SIGHTHeader}
\multicolumn{7}{l}{\bfseries Proprietary MLLMs} \\
Gemini-3.8-Flash~{\scriptsize\citep{google2026gemini38flash}}
& 69.3 & 46.8 & \textbf{80.5} & \textbf{98.5} & \textbf{72.2} & \textbf{74.5} \\
Claude-Fable-5.1~{\scriptsize\citep{anthropic2026fable51}}
& \textbf{69.8} & \textbf{50.0} & 77.5 & 97.5 & \textbf{72.2} & 74.3 \\
GPT-5.5 (no reasoning)~{\scriptsize\citep{openai2026gpt55}}
& 56.7 & 38.6 & 75.0 & 34.0 & 69.6 & 55.9 \\
Claude-Opus-4.8~{\scriptsize\citep{anthropic2026opus48}}
& 48.8 & 38.6 & 62.5 & 46.5 & 65.6 & 53.3 \\
\midrule
\rowcolor{SIGHTHeader}
\multicolumn{7}{l}{\bfseries Large Open-Weight Models} \\
DeepSeek-V4.1-Flash (high-effort)~{\scriptsize\citep{deepseek2026v41flash}}
& \textbf{59.5} & \textbf{44.9} & \textbf{73.0} & \textbf{97.5} & \textbf{69.2} & \textbf{69.7} \\
DeepSeek-V4.1-Flash~{\scriptsize\citep{deepseek2026v41flash}}
& 41.4 & \textbf{44.9} & 57.5 & 74.0 & 55.1 & 54.8 \\
MiMo-V2.6-Pro~{\scriptsize\citep{xiaomi2026mimo26}}
& 49.3 & 42.4 & 56.0 & 74.5 & 49.3 & 54.6 \\
InternVL3.5-241B-A28B~{\scriptsize\citep{wang2025internvl35}}
& 50.2 & 41.8 & 68.0 & 21.0 & 57.3 & 48.2 \\
\midrule
\rowcolor{SIGHTHeader}
\multicolumn{7}{l}{\bfseries Medium Open-Weight Models} \\
Qwen3-VL-30B-A3B~{\scriptsize\citep{bai2025qwen3vl}}
& \textbf{49.8} & \textbf{44.3} & 65.0 & \textbf{23.0} & \textbf{59.0} & \textbf{48.7} \\
InternVL3.5-30B-A3B~{\scriptsize\citep{wang2025internvl35}}
& 41.4 & 37.3 & \textbf{67.0} & 18.5 & 53.7 & 44.1 \\
\midrule
\rowcolor{SIGHTHeader}
\multicolumn{7}{l}{\bfseries Small Open-Weight Models} \\
Gemma-4-12B-it~{\scriptsize\citep{gemma2026gemma4}}
& 39.5 & 43.0 & 57.0 & 38.5 & \textbf{54.6} & \textbf{46.8} \\
Kimi-VL-A3B-Instruct~{\scriptsize\citep{kimi2025vl}}
& 38.1 & 41.1 & 52.5 & 31.0 & 48.9 & 42.5 \\
GLM-4.6V-Flash~{\scriptsize\citep{zai2025glm46v}}
& \textbf{43.7} & 41.8 & 54.5 & 21.5 & 49.8 & 42.5 \\
Step3-VL-10B~{\scriptsize\citep{huang2026step3vl}}
& 40.5 & 41.8 & 38.0 & \textbf{41.5} & 40.1 & 40.3 \\
Gemma-4-E4B~{\scriptsize\citep{gemma2026gemma4}}
& 34.9 & \textbf{51.9} & 36.0 & 26.5 & 35.7 & 36.3 \\
\bottomrule
\end{tabularx}
\endgroup
\end{table}

\subsection{Human Protocol and Baseline Aggregation}
\label{app:baseline_aggregation}

Five undergraduate students from different academic majors provided informed consent and completed the benchmark independently, without a time limit. They received the same question observations and answer choices used for model evaluation. None participated in benchmark construction. Within each dimension, human accuracy is the mean of the five participant scores.

We aggregate the human dimension summaries as follows:
\begin{equation}
 A_{\mathrm{overall}} = \frac{1}{1000}
 \left(215 A_{\mathrm{GC}} + 158 A_{\mathrm{SC}} +
 200 A_{\mathrm{VA}} + 200 A_{\mathrm{WF}} + 227 A_{\mathrm{TN}}\right).
\end{equation}
{\balanceAppendixLines The weighted human accuracy is 90.1\%. The text-only setting removes both observation images and image-based answer choices. All 1,000 responses contained a single option letter (A--D), and 294 were correct (29.4\%).\par}

\subsection{Complete Fine-Grained Results}
\label{app:l2_results}
Tables~\ref{tab:l2_gc_sc} and~\ref{tab:l2_va_wf_tn} report the results for all 12 subtasks.

\begin{table}[!htbp]
\centering
\caption{\balanceAppendixLines\textbf{Fine-grained results across GC and SC subtasks.} Accuracy (\%). Group-wise best scores are bold (ties included).}
\label{tab:l2_gc_sc}
\begingroup
\footnotesize
\setlength{\tabcolsep}{4.0pt}
\renewcommand{\arraystretch}{1.24}
\begin{tabularx}{\linewidth}{Xccccc}
\toprule
\rowcolor{SIGHTHeader}
\textbf{Model / configuration} & \textbf{CRD} & \textbf{PE} & \textbf{IOD} & \textbf{RP} & \textbf{MOL} \\
\midrule
\rowcolor{SIGHTHeader}
\multicolumn{6}{l}{\bfseries Proprietary MLLMs} \\
Claude Opus 5.5 & \textbf{90.2} & \textbf{81.3} & \textbf{81.0} & \textbf{38.4} & 79.2 \\
GPT-6.1-Sol & 86.3 & 71.9 & 75.0 & 20.9 & \textbf{87.5} \\
Gemini-3.8-Flash & 70.6 & 68.8 & 69.0 & 25.6 & 72.2 \\
Claude-Fable-5.1 & 78.4 & 70.3 & 65.0 & 25.6 & 79.2 \\
GPT-5.5 (thinking) & 49.0 & 59.4 & 73.0 & 20.9 & 75.0 \\
Gemini-3.1-Pro & 54.9 & 57.8 & 74.0 & 20.9 & 68.1 \\
Qwen3.8-Max & 54.9 & 53.1 & 58.0 & 20.9 & 75.0 \\
GPT-5.5 (no reasoning) & 54.9 & 56.3 & 58.0 & 24.4 & 55.6 \\
Claude-Opus-4.8 & 47.1 & 45.3 & 52.0 & 18.6 & 62.5 \\
\midrule
\rowcolor{SIGHTHeader}
\multicolumn{6}{l}{\bfseries Large Open-Weight Models} \\
Kimi-K3 & 45.1 & 48.4 & \textbf{68.0} & 20.9 & 66.7 \\
GLM-5.3-Flash & \textbf{60.8} & 56.3 & 62.0 & 23.3 & 69.4 \\
MiMo-V2.6-Flash & 49.0 & \textbf{57.8} & 48.0 & 15.1 & 70.8 \\
DeepSeek-V4.1-Flash & 45.1 & 40.6 & 40.0 & 22.1 & \textbf{72.2} \\
MiMo-V2.6-Pro & 51.0 & 53.1 & 46.0 & 19.8 & 69.4 \\
Qwen3-VL-235B-A22B & \textbf{60.8} & \textbf{57.8} & 54.0 & 20.9 & 65.3 \\
Qwen3.8-Flash-Next & 52.9 & 45.3 & 48.0 & \textbf{24.4} & 63.9 \\
InternVL3.5-241B-A28B & 47.1 & 46.9 & 54.0 & 19.8 & 68.1 \\
\midrule
\rowcolor{SIGHTHeader}
\multicolumn{6}{l}{\bfseries Medium Open-Weight Models} \\
Gemma-4-31B-it & \textbf{49.0} & \textbf{53.1} & 51.0 & 20.9 & \textbf{68.1} \\
Qwen3.5-35B-A3B & 45.1 & 48.4 & 50.0 & 24.4 & 65.3 \\
Qwen3.8-27B & 47.1 & 35.9 & 48.0 & \textbf{31.4} & 65.3 \\
Qwen3-VL-30B-A3B & \textbf{49.0} & 43.8 & \textbf{54.0} & 25.6 & 66.7 \\
InternVL3.5-30B-A3B & 47.1 & 37.5 & 41.0 & 16.3 & 62.5 \\
\midrule
\rowcolor{SIGHTHeader}
\multicolumn{6}{l}{\bfseries Small Open-Weight Models} \\
Qwen3-VL-8B & 35.3 & 29.7 & 37.0 & \textbf{34.9} & 72.2 \\
Qwen3.5-9B & 39.2 & 37.5 & \textbf{52.0} & 25.6 & 62.5 \\
Gemma-4-12B-it & 25.5 & 39.1 & 47.0 & 24.4 & 65.3 \\
InternVL3.5-8B & 41.2 & 40.6 & 38.0 & 18.6 & \textbf{73.6} \\
MiMo-VL-7B-SFT & 29.4 & 43.8 & 48.0 & 26.7 & 58.3 \\
Kimi-VL-A3B-Instruct & 29.4 & 35.9 & 44.0 & 26.7 & 58.3 \\
GLM-4.6V-Flash & \textbf{47.1} & 43.8 & 42.0 & 23.3 & 63.9 \\
InternVL3-8B & 33.3 & 29.7 & 41.0 & 24.4 & 63.9 \\
Step3-VL-10B & 33.3 & \textbf{45.3} & 41.0 & 20.9 & 66.7 \\
NEO-9B-SFT & 33.3 & 35.9 & 38.0 & 27.9 & \textbf{73.6} \\
Gemma-4-E4B & 29.4 & 37.5 & 36.0 & \textbf{34.9} & 72.2 \\
NEO-OV-9B & 29.4 & 43.8 & 23.0 & 25.6 & 68.1 \\
\midrule
\rowcolor{SIGHTHeader}
\multicolumn{6}{l}{\bfseries Spatially enhanced models} \\
SenseNova-SI (Qwen3-VL-8B) & 52.9 & 42.2 & \textbf{50.0} & 29.1 & \textbf{73.6} \\
VST-7B-SFT & \textbf{60.8} & 45.3 & 40.0 & 23.3 & 66.7 \\
SenseNova-SI (InternVL3-8B) & 43.1 & \textbf{56.3} & 43.0 & \textbf{38.4} & 66.7 \\
Spatial-SSRL-7B & 45.1 & 34.4 & 47.0 & 31.4 & 68.1 \\
\bottomrule
\end{tabularx}
\par\smallskip
\begin{minipage}{\linewidth}\footnotesize\balanceAppendixLines
CRD: Camera-Relative Distance; PE: Physical Elevation;\newline IOD: Inter-Object Distance; RP: Relative Position; MOL: Multi-Object Layout.
\end{minipage}
\endgroup
\end{table}

\begin{table}[!htbp]
\centering
\caption{\balanceAppendixLines\textbf{Fine-grained results across VA, WF, and TN subtasks.} Accuracy (\%). Group-wise best scores are bold (ties included).}
\label{tab:l2_va_wf_tn}
\begingroup
\footnotesize
\setlength{\tabcolsep}{4.0pt}
\renewcommand{\arraystretch}{1.24}
\begin{tabularx}{\linewidth}{Xccccccc}
\toprule
\rowcolor{SIGHTHeader}
\textbf{Model / configuration} & \textbf{CR} & \textbf{CVSM} & \textbf{WFM} & \textbf{VS} & \textbf{SCons} & \textbf{DC} & \textbf{RPlan} \\
\midrule
\rowcolor{SIGHTHeader}
\multicolumn{8}{l}{\bfseries Proprietary MLLMs} \\
Claude Opus 5.5 & 70.0 & 93.0 & \textbf{98.5} & \textbf{88.5} & 80.5 & 56.9 & 69.0 \\
GPT-6.1-Sol & \textbf{82.0} & 92.0 & \textbf{98.5} & 86.5 & 82.9 & 64.7 & \textbf{71.4} \\
Gemini-3.8-Flash & 68.0 & 93.0 & \textbf{98.5} & 80.8 & 82.9 & 54.9 & 61.9 \\
Claude-Fable-5.1 & 65.0 & 90.0 & 97.5 & 84.6 & 79.3 & 54.9 & 64.3 \\
GPT-5.5 (thinking) & 64.0 & 90.0 & 96.5 & 80.8 & 78.0 & 62.7 & 59.5 \\
Gemini-3.1-Pro & 62.0 & \textbf{94.0} & \textbf{98.5} & 75.0 & 78.0 & 52.9 & 52.4 \\
Qwen3.8-Max & 65.0 & 92.0 & 85.5 & 82.7 & \textbf{84.1} & 49.0 & 50.0 \\
GPT-5.5 (no reasoning) & 61.0 & 89.0 & 34.0 & 84.6 & 78.0 & \textbf{68.6} & 35.7 \\
Claude-Opus-4.8 & 42.0 & 83.0 & 46.5 & 71.2 & 78.0 & 58.8 & 42.9 \\
\midrule
\rowcolor{SIGHTHeader}
\multicolumn{8}{l}{\bfseries Large Open-Weight Models} \\
Kimi-K3 & \textbf{65.0} & \textbf{91.0} & \textbf{97.5} & \textbf{82.7} & 79.3 & \textbf{56.9} & 38.1 \\
GLM-5.3-Flash & 56.0 & \textbf{91.0} & 73.0 & 75.0 & 74.4 & 47.1 & 40.5 \\
MiMo-V2.6-Flash & 56.0 & 84.0 & 64.0 & 69.2 & \textbf{80.5} & 39.2 & 38.1 \\
DeepSeek-V4.1-Flash & 39.0 & 76.0 & 74.0 & 57.7 & 73.2 & 41.2 & 33.3 \\
MiMo-V2.6-Pro & 52.0 & 60.0 & 74.5 & 36.5 & 67.1 & 52.9 & 26.2 \\
Qwen3-VL-235B-A22B & 53.0 & 85.0 & 24.0 & \textbf{82.7} & 76.8 & 51.0 & 38.1 \\
Qwen3.8-Flash-Next & 62.0 & 89.0 & 45.5 & 76.9 & 67.1 & 52.9 & \textbf{50.0} \\
InternVL3.5-241B-A28B & 52.0 & 84.0 & 21.0 & 69.2 & 74.4 & 33.3 & 38.1 \\
\midrule
\rowcolor{SIGHTHeader}
\multicolumn{8}{l}{\bfseries Medium Open-Weight Models} \\
Gemma-4-31B-it & 44.0 & 66.0 & \textbf{58.0} & \textbf{75.0} & \textbf{80.5} & \textbf{54.9} & \textbf{45.2} \\
Qwen3.5-35B-A3B & \textbf{59.0} & 90.0 & 24.5 & 71.2 & 76.8 & 37.3 & 42.9 \\
Qwen3.8-27B & 50.0 & \textbf{91.0} & 34.5 & 65.4 & \textbf{80.5} & 39.2 & 40.5 \\
Qwen3-VL-30B-A3B & 48.0 & 82.0 & 23.0 & 73.1 & 74.4 & 41.2 & 33.3 \\
InternVL3.5-30B-A3B & 50.0 & 84.0 & 18.5 & 59.6 & 70.7 & 29.4 & 42.9 \\
\midrule
\rowcolor{SIGHTHeader}
\multicolumn{8}{l}{\bfseries Small Open-Weight Models} \\
Qwen3-VL-8B & 40.0 & 67.0 & 22.5 & 21.2 & 72.0 & 23.5 & \textbf{42.9} \\
Qwen3.5-9B & \textbf{55.0} & \textbf{91.0} & 22.5 & \textbf{61.5} & \textbf{78.0} & 29.4 & 40.5 \\
Gemma-4-12B-it & 32.0 & 82.0 & 38.5 & \textbf{61.5} & 68.3 & \textbf{43.1} & 33.3 \\
InternVL3.5-8B & 46.0 & 83.0 & 26.0 & 55.8 & \textbf{78.0} & 31.4 & 35.7 \\
MiMo-VL-7B-SFT & 31.0 & 84.0 & 25.0 & 59.6 & 72.0 & 25.5 & 31.0 \\
Kimi-VL-A3B-Instruct & 26.0 & 79.0 & 31.0 & 55.8 & 65.9 & 25.5 & 35.7 \\
GLM-4.6V-Flash & 29.0 & 80.0 & 21.5 & 57.7 & 64.6 & 33.3 & 31.0 \\
InternVL3-8B & 44.0 & 72.0 & 20.5 & 46.2 & 70.7 & 33.3 & 35.7 \\
Step3-VL-10B & 38.0 & 38.0 & \textbf{41.5} & 17.3 & 70.7 & 25.5 & 26.2 \\
NEO-9B-SFT & 35.0 & 22.0 & 23.0 & 34.6 & 73.2 & 27.5 & 38.1 \\
Gemma-4-E4B & 33.0 & 39.0 & 26.5 & 46.2 & 29.3 & 37.3 & 33.3 \\
NEO-OV-9B & 28.0 & 19.0 & 32.0 & 23.1 & 56.1 & 37.3 & 40.5 \\
\midrule
\rowcolor{SIGHTHeader}
\multicolumn{8}{l}{\bfseries Spatially enhanced models} \\
SenseNova-SI (Qwen3-VL-8B) & \textbf{64.0} & \textbf{87.0} & 30.0 & \textbf{67.3} & \textbf{76.8} & 27.5 & \textbf{42.9} \\
VST-7B-SFT & 58.0 & 75.0 & \textbf{53.5} & 5.8 & 73.2 & \textbf{47.1} & 31.0 \\
SenseNova-SI (InternVL3-8B) & 63.0 & 84.0 & 19.0 & 65.4 & 64.6 & 17.6 & 35.7 \\
Spatial-SSRL-7B & 48.0 & 67.0 & 21.5 & 13.5 & \textbf{76.8} & 35.3 & 33.3 \\
\bottomrule
\end{tabularx}
\par\smallskip
\begin{minipage}{\linewidth}\footnotesize\balanceAppendixLines
CR: Camera Rotation; CVSM: Cross-View Scene Matching; WFM: World-Frame Motion; VS: View Selection; SCons: Spatial Consistency; DC: Direct Connectivity; RPlan: Route Planning. View Selection is called Adjacent View Matching in the original example assets.
\end{minipage}
\endgroup
\end{table}

\subsection{Paired Statistical Analysis}
\label{app:paired_statistics}

We align the two GPT-5.5 prediction sets by question ID and verify
that their questions, dimension labels, and ground-truth answers
match. For each subset, let $c$ denote corrections and $r$ regressions.
The net change in correct answers is $c-r$. We use the two-sided
exact McNemar test~\citep{mcnemar1947,fagerland2013mcnemar}, conditioning
on the $c+r$ discordant pairs:
\begin{equation}
 p = \min\!\left(1,\;
 2\sum_{k=0}^{\min(c,r)} \binom{c+r}{k}\,2^{-(c+r)}\right).
\end{equation}
Holm adjustment~\citep{holm1979} is applied across the 12 subtask
tests as one family. Dimension-level tests form a separate family
of five comparisons. \hyperref[tab:paired_subtask_tests]{Tables~\ref*{tab:paired_subtask_tests}}
and~\ref{tab:paired_dimension_tests} report the resulting values.

After adjustment across the 12 subtasks, WF and Multi-Object Layout
have $p<0.05$. The route-planning comparison has an unadjusted
$p=0.0309$ and an adjusted $p=0.2780$. Its observed ten-answer gain
is reported as a task-specific change in the evaluated configurations.

\begin{table}[!htbp]
\centering
\caption{\textbf{Paired GPT-5.5 results for all 12 subtasks.} Two-sided exact McNemar $p$-values and Holm-adjusted $p$-values. Adjustments use the comparison family specified in the text.}
\label{tab:paired_subtask_tests}
\begingroup\scriptsize
\setlength{\tabcolsep}{3pt}
\renewcommand{\arraystretch}{1.1}
\begin{tabular*}{\linewidth}{@{\extracolsep{\fill}}lrrrrrr@{}}
\toprule
Subset & $N$ & Corr. & Regr. & Net & Exact $p$ & Holm $p$ \\
\midrule
Camera-Relative Distance & 51 & 7 & 10 & $-3$ & 0.6291 & 1.0000 \\
Physical Elevation & 64 & 8 & 6 & $+2$ & 0.7905 & 1.0000 \\
Inter-Object Distance & 100 & 25 & 10 & $+15$ & 0.0167 & 0.1667 \\
Relative Position & 86 & 9 & 12 & $-3$ & 0.6636 & 1.0000 \\
Multi-Object Layout & 72 & 17 & 3 & $+14$ & 0.0026 & 0.0283 \\
Camera Rotation & 100 & 11 & 8 & $+3$ & 0.6476 & 1.0000 \\
Cross-View Scene Matching & 100 & 2 & 1 & $+1$ & 1.0000 & 1.0000 \\
World-Frame Motion & 200 & 127 & 2 & $+125$ & $2.46\times10^{-35}$ & $2.96\times10^{-34}$ \\
View Selection & 52 & 2 & 4 & $-2$ & 0.6875 & 1.0000 \\
Spatial Consistency & 82 & 3 & 3 & $0$ & 1.0000 & 1.0000 \\
Direct Connectivity & 51 & 1 & 4 & $-3$ & 0.3750 & 1.0000 \\
Route Planning & 42 & 14 & 4 & $+10$ & 0.0309 & 0.2780 \\
\bottomrule
\end{tabular*}
\endgroup
\end{table}

\begin{table}[!htbp]
\centering
\caption{\textbf{Paired GPT-5.5 results across the five dimensions.} Two-sided exact McNemar $p$-values and Holm-adjusted $p$-values. Adjustments use the comparison family specified in the text.}
\label{tab:paired_dimension_tests}
\begingroup\scriptsize
\setlength{\tabcolsep}{3pt}
\renewcommand{\arraystretch}{1.1}
\begin{tabular*}{\linewidth}{@{\extracolsep{\fill}}lrrrrrr@{}}
\toprule
Subset & $N$ & Corr. & Regr. & Net & Exact $p$ & Holm $p$ \\
\midrule
GC & 215 & 40 & 26 & $+14$ & 0.1089 & 0.4354 \\
SC & 158 & 26 & 15 & $+11$ & 0.1173 & 0.4354 \\
VA & 200 & 13 & 9 & $+4$ & 0.5235 & 0.9991 \\
WF & 200 & 127 & 2 & $+125$ & $2.46\times10^{-35}$ & $1.23\times10^{-34}$ \\
TN & 227 & 20 & 15 & $+5$ & 0.4996 & 0.9991 \\
\bottomrule
\end{tabular*}
\endgroup
\end{table}

\subsection{Agentic Inference by Subtask}
\label{app:agentic_subtasks}
\paragraph{pySpatial-based inference.}
{\balanceAppendixLines We evaluate pySpatial using its official configuration, with all perception modules enabled. Six backbone configurations are evaluated on all 1,000 SIGHT-Bench questions, each using its respective inference-time configuration. We retain the official pySpatial pipeline rather than introducing modifications to its perception components. The resulting accuracies are reported in \hyperref[tab:agentic_results]{Tables~\ref*{tab:agentic_results}} and~\ref{tab:pyspatial_additional}.\par}

\bodyleadin{SpatialClaw-based inference.}
{\balanceAppendixLines The SpatialClaw runs with Qwen3.8-27B and Qwen3.5-35B-A3B used the same 1,000 benchmark questions with their
associated images and four answer choices. The SpatialClaw agent
iteratively executed code with external perception modules disabled.
Backbone thinking mode was disabled, with a temperature of 0.6,
up to 4,096 output tokens per model call, and a 30-step agent
budget. At termination, the protocol allowed up to two additional
actions to finalize an answer. Scoring used the option from an
executed \texttt{ReturnAnswer} action. Missing, ambiguous, and
unparseable answers counted as incorrect.\par}

\hyperref[tab:agentic_subtasks]{Table~\ref*{tab:agentic_subtasks}} reports the subtask accuracies for Section~\ref{sec:agentic_spatial_reasoning}. Direct Connectivity changes from 39.2\% to 37.3\% for Qwen3.8-27B and from 37.3\% to 45.1\% for Qwen3.5-35B-A3B. Route Planning accuracy declines to 38.1\% for each of the two evaluated backbones.

\begin{table}[!htbp]
\centering
\caption{\balanceAppendixLines\textbf{Direct and agentic inference by subtask.}
Accuracy (\%). $\Delta$ is Agent minus Direct in percentage points,
computed before rounding.}
\label{tab:agentic_subtasks}
\begingroup
\footnotesize
\setlength{\tabcolsep}{4pt}
\renewcommand{\arraystretch}{1.16}
\begin{tabularx}{\linewidth}{Xrrrrrrr}
\toprule
\rowcolor{SIGHTHeader}
 & & \multicolumn{3}{c}{\textbf{Qwen3.8-27B}}
 & \multicolumn{3}{c}{\textbf{Qwen3.5-35B-A3B}} \\
\cmidrule(lr){3-5}\cmidrule(lr){6-8}
\rowcolor{SIGHTHeader}
\textbf{Subtask} & $N$ & Direct & Agent & $\Delta$
 & Direct & Agent & $\Delta$ \\
\midrule
Camera-Relative Distance & 51 & 47.1 & 52.9 & +5.9 & 45.1 & 47.1 & +2.0 \\
Physical Elevation & 64 & 35.9 & 43.8 & +7.8 & 48.4 & 37.5 & -10.9 \\
Inter-Object Distance & 100 & 48.0 & 54.0 & +6.0 & 50.0 & 51.0 & +1.0 \\
Relative Position & 86 & 31.4 & 25.6 & -5.8 & 24.4 & 22.1 & -2.3 \\
Multi-Object Layout & 72 & 65.3 & 62.5 & -2.8 & 65.3 & 70.8 & +5.6 \\
Camera Rotation & 100 & 50.0 & 55.0 & +5.0 & 59.0 & 45.0 & -14.0 \\
Cross-View Scene Matching & 100 & 91.0 & 85.0 & -6.0 & 90.0 & 77.0 & -13.0 \\
World-Frame Motion & 200 & 34.5 & 86.5 & +52.0 & 24.5 & 69.5 & +45.0 \\
View Selection & 52 & 65.4 & 67.3 & +1.9 & 71.2 & 50.0 & -21.2 \\
Spatial Consistency & 82 & 80.5 & 69.5 & -11.0 & 76.8 & 72.0 & -4.9 \\
Direct Connectivity & 51 & 39.2 & 37.3 & -2.0 & 37.3 & 45.1 & +7.8 \\
Route Planning & 42 & 40.5 & 38.1 & -2.4 & 42.9 & 38.1 & -4.8 \\
\bottomrule
\end{tabularx}
\endgroup
\end{table}

\begin{table}[!ht]
\centering
\caption{\balanceAppendixLines\textbf{pySpatial results for four additional backbones.}
Accuracy (\%) with the full pySpatial~\citep{luo2026pySpatial} configuration.}
\label{tab:pyspatial_additional}
\begingroup
\footnotesize
\setlength{\tabcolsep}{4.0pt}
\renewcommand{\arraystretch}{1.16}
\begin{tabularx}{\linewidth}{Xcccccc}
\toprule
\rowcolor{SIGHTHeader}
\textbf{Model} & \textbf{GC} & \textbf{SC}
& \textbf{VA} & \textbf{WF} & \textbf{TN} & \textbf{Overall} \\
\midrule
Qwen3.5-397B-A17B~{\scriptsize\citep{qwen2026qwen35}} & 34.9 & 44.3 & 54.0 & 33.5 & 52.4 & 43.9 \\
Qwen3.8-Max~{\scriptsize\citep{qwen2026qwen38}} & 47.9 & 44.3 & 48.5 & 46.5 & 60.4 & 50.0 \\
DeepSeek-V4.1-Flash~{\scriptsize\citep{deepseek2026v41flash}} & 37.7 & 40.5 & 49.0 & 30.5 & 52.4 & 42.3 \\
Kimi-K3~{\scriptsize\citep{kimi2026k3}} & 38.1 & 41.8 & 53.0 & 45.5 & 54.2 & 46.8 \\
\bottomrule
\end{tabularx}
\endgroup
\end{table}

\subsection{Statistical Uncertainty of Model Accuracy}
\label{app:accuracy_uncertainty}

We report two-sided, pointwise 95\% Wilson score confidence intervals without continuity correction for the accuracies in \hyperref[tab:main]{Tables~\ref*{tab:main}} and~\ref{tab:additional_models}. The statistical unit is a question: Overall uses 1,000 items, with 215 GC, 158 SC, 200 VA, 200 WF, and 227 TN items. Point estimates retain the paper's results, displayed to one decimal place; intervals are computed from integer counts before rounding. These item-level intervals are not adjusted for dependence among questions sharing a camera source, and do not measure variation between repeated decoding runs.

\hyperref[tab:ci_overall_main]{Tables~\ref*{tab:ci_overall_main}} and~\ref{tab:ci_overall_additional} report Overall uncertainty; \hyperref[tab:ci_dimensions_main]{Tables~\ref*{tab:ci_dimensions_main}} and~\ref{tab:ci_dimensions_additional} report dimension-level intervals. \emph{Item} denotes verified question-level counts under the paper's scoring rule. \emph{Scored} denotes the original per-item evaluator scores for Gemma-4-31B-it and Gemma-4-12B-it. Qwen3.8-27B uses the paper's archived responses and explicit-answer scoring, including recorded-score fallback when no explicit option is recovered. \emph{Summary} denotes Qwen3.8-Flash-Next: its original two-decimal accuracies uniquely identify integer counts at the stated sample sizes, and the five dimension counts sum to the Overall count. These intervals are conditional on that count interpretation; the matching run identity is unverified. Released statistics retain full-precision counts, source hashes, and scoring provenance.

Human and Random intervals are marked N/A. Human results are participant-averaged summaries without individual records and cannot identify participant-level uncertainty. Random is an analytical expectation. Text-only intervals use verified item counts (294/1,000 overall, with 45/215 in GC, 62/158 in SC, 63/200 in VA, 41/200 in WF, and 83/227 in TN).

\begin{table}[!htbp]
\centering
\caption{\balanceAppendixLines\textbf{Overall accuracy and 95\% confidence intervals: main configurations.} Accuracy and confidence limits are percentages. Item: verified question-level counts; Scored: original evaluator scores; Summary: counts inferred from rounded summaries. N/A denotes unavailable or inapplicable intervals.}
\label{tab:ci_overall_main}
\begingroup
\small
\setlength{\tabcolsep}{4pt}
\renewcommand{\arraystretch}{1.09}
\begin{tabularx}{\linewidth}{Xccc}
\toprule
\rowcolor{SIGHTHeader}
\textbf{Model / Configuration} & \textbf{Accuracy} & \textbf{95\% CI} & \textbf{Source} \\
\midrule
Human & 90.1 & N/A & N/A \\
Random & 25.0 & N/A & N/A \\
Text-only (Qwen3-VL-8B) & 29.4 & [26.7, 32.3] & Item \\
Claude Opus 5.5 & 79.9 & [77.3, 82.3] & Item \\
GPT-6.1-Sol & 79.3 & [76.7, 81.7] & Item \\

GPT-5.5 (thinking) & 71.8 & [68.9, 74.5] & Item \\
Gemini-3.1-Pro & 71.1 & [68.2, 73.8] & Item \\
Qwen3.8-Max & 67.8 & [64.8, 70.6] & Item \\

Kimi-K3 & 69.2 & [66.3, 72.0] & Item \\
GLM-5.3-Flash & 63.3 & [60.3, 66.2] & Item \\
MiMo-V2.6-Flash & 58.0 & [54.9, 61.0] & Item \\
Qwen3.8-Flash-Next & 55.6 & [52.5, 58.7] & Summary \\
Qwen3-VL-235B-A22B & 52.1 & [49.0, 55.2] & Item \\
Gemma-4-31B-it & 55.5 & [52.4, 58.6] & Scored \\
Qwen3.8-27B & 51.6 & [48.5, 54.7] & Item \\
Qwen3.5-35B-A3B & 50.7 & [47.6, 53.8] & Item \\
Qwen3.5-9B & 48.2 & [45.1, 51.3] & Item \\
InternVL3.5-8B & 45.9 & [42.8, 49.0] & Item \\
MiMo-VL-7B-SFT & 43.7 & [40.7, 46.8] & Item \\
InternVL3-8B & 41.5 & [38.5, 44.6] & Item \\
Qwen3-VL-8B & 40.8 & [37.8, 43.9] & Item \\
NEO-9B-SFT & 36.6 & [33.7, 39.6] & Item \\
NEO-OV-9B & 34.2 & [31.3, 37.2] & Item \\
SenseNova-SI (Qwen3-VL-8B) & 52.3 & [49.2, 55.4] & Item \\
VST-7B-SFT & 50.8 & [47.7, 53.9] & Item \\
SenseNova-SI (InternVL3-8B) & 47.8 & [44.7, 50.9] & Item \\
Spatial-SSRL-7B & 42.8 & [39.8, 45.9] & Item \\
\bottomrule
\end{tabularx}
\endgroup
\end{table}

\begin{table}[!htbp]
\centering
\caption{\balanceAppendixLines\textbf{Overall accuracy and 95\% confidence intervals: additional configurations.} Accuracy and confidence limits are percentages. Item: verified question-level counts; Scored: original evaluator scores; Summary: counts inferred from rounded summaries. N/A denotes unavailable or inapplicable intervals.}
\label{tab:ci_overall_additional}
\begingroup
\small
\setlength{\tabcolsep}{4pt}
\renewcommand{\arraystretch}{1.09}
\begin{tabularx}{\linewidth}{Xccc}
\toprule
\rowcolor{SIGHTHeader}
\textbf{Model / Configuration} & \textbf{Accuracy} & \textbf{95\% CI} & \textbf{Source} \\
\midrule
Gemini-3.8-Flash & 74.5 & [71.7, 77.1] & Item \\
Claude-Fable-5.1 & 74.3 & [71.5, 76.9] & Item \\
GPT-5.5 (no reasoning) & 55.9 & [52.8, 58.9] & Item \\
Claude-Opus-4.8 & 53.3 & [50.2, 56.4] & Item \\
DeepSeek-V4.1-Flash & 54.8 & [51.7, 57.9] & Item \\
MiMo-V2.6-Pro & 54.6 & [51.5, 57.7] & Item \\
InternVL3.5-241B-A28B & 48.2 & [45.1, 51.3] & Item \\
Qwen3-VL-30B-A3B & 48.7 & [45.6, 51.8] & Item \\
InternVL3.5-30B-A3B & 44.1 & [41.1, 47.2] & Item \\
Gemma-4-12B-it & 46.8 & [43.7, 49.9] & Scored \\
Kimi-VL-A3B-Instruct & 42.5 & [39.5, 45.6] & Item \\
GLM-4.6V-Flash & 42.5 & [39.5, 45.6] & Item \\
Step3-VL-10B & 40.3 & [37.3, 43.4] & Item \\
Gemma-4-E4B & 36.3 & [33.4, 39.3] & Item \\
\bottomrule
\end{tabularx}
\endgroup
\end{table}

\begin{table}[!htbp]
\centering
\caption{\textbf{Dimension-level 95\% confidence intervals: main configurations.} Confidence limits are percentages. Sample sizes are GC: 215, SC: 158, VA: 200, WF: 200, and TN: 227. $\dagger$ marks summary-derived counts; $\ddagger$ marks original evaluator scores.}
\label{tab:ci_dimensions_main}
\begingroup
\footnotesize
\setlength{\tabcolsep}{4pt}
\renewcommand{\arraystretch}{1.09}
\begin{tabularx}{\linewidth}{Xccccc}
\toprule
\rowcolor{SIGHTHeader}
\textbf{Model / Configuration} & \textbf{GC} & \textbf{SC} & \textbf{VA} & \textbf{WF} & \textbf{TN} \\
\midrule
Human & N/A & N/A & N/A & N/A & N/A \\
Random & N/A & N/A & N/A & N/A & N/A \\
Text-only (Qwen3-VL-8B) & [16.0, 26.9] & [32.0, 47.0] & [25.5, 38.2] & [15.5, 26.6] & [30.6, 43.0] \\
Claude Opus 5.5 & [77.7, 87.7] & [49.2, 64.4] & [75.5, 86.3] & [95.7, 99.5] & [68.9, 80.1] \\
GPT-6.1-Sol & [70.7, 81.9] & [43.5, 58.9] & [81.6, 91.0] & [95.7, 99.5] & [71.7, 82.5] \\

GPT-5.5 (thinking) & [56.6, 69.4] & [38.0, 53.3] & [70.7, 82.3] & [93.0, 98.3] & [65.6, 77.3] \\
Gemini-3.1-Pro & [58.1, 70.7] & [35.0, 50.2] & [71.8, 83.2] & [95.7, 99.5] & [60.6, 72.8] \\
Qwen3.8-Max & [49.1, 62.3] & [38.0, 53.3] & [72.3, 83.6] & [80.0, 89.7] & [63.3, 75.2] \\

Kimi-K3 & [50.1, 63.2] & [34.4, 49.6] & [71.8, 83.2] & [94.3, 98.9] & [61.1, 73.2] \\
GLM-5.3-Flash & [53.3, 66.3] & [36.8, 52.1] & [67.0, 79.1] & [66.5, 78.7] & [55.7, 68.2] \\
MiMo-V2.6-Flash & [44.5, 57.8] & [33.2, 48.3] & [63.3, 75.9] & [57.1, 70.3] & [54.3, 66.9] \\
Qwen3.8-Flash-Next$^{\dagger}$ & [41.8, 55.0] & [35.0, 50.2] & [69.1, 80.9] & [38.7, 52.4] & [56.5, 69.0] \\
Qwen3-VL-235B-A22B & [50.1, 63.2] & [33.8, 48.9] & [62.3, 75.0] & [18.6, 30.4] & [58.8, 71.1] \\
Gemma-4-31B-it$^{\ddagger}$ & [44.5, 57.8] & [35.0, 50.2] & [48.1, 61.7] & [51.1, 64.6] & [60.6, 72.8] \\
Qwen3.8-27B & [37.7, 50.9] & [39.2, 54.6] & [63.8, 76.4] & [28.3, 41.3] & [53.9, 66.5] \\
Qwen3.5-35B-A3B & [41.8, 55.0] & [35.6, 50.8] & [68.0, 80.0] & [19.1, 30.9] & [53.9, 66.5] \\
Qwen3.5-9B & [38.2, 51.3] & [35.0, 50.2] & [66.5, 78.7] & [17.3, 28.8] & [49.9, 62.7] \\
InternVL3.5-8B & [33.2, 46.2] & [36.2, 51.5] & [57.7, 70.8] & [20.4, 32.5] & [48.1, 61.0] \\
MiMo-VL-7B-SFT & [35.9, 49.0] & [33.8, 48.9] & [50.6, 64.1] & [19.5, 31.4] & [44.6, 57.5] \\
InternVL3-8B & [29.7, 42.4] & [35.0, 50.2] & [51.1, 64.6] & [15.5, 26.6] & [43.8, 56.7] \\
Qwen3-VL-8B & [28.4, 41.0] & [44.2, 59.6] & [46.6, 60.3] & [17.3, 28.8] & [37.7, 50.6] \\
NEO-9B-SFT & [30.1, 42.9] & [41.1, 56.5] & [22.7, 35.1] & [17.7, 29.3] & [41.2, 54.1] \\
NEO-OV-9B & [24.9, 37.2] & [37.4, 52.7] & [18.2, 29.8] & [25.9, 38.8] & [35.2, 47.9] \\
SenseNova-SI (Qwen3-VL-8B) & [41.8, 55.0] & [41.7, 57.1] & [69.1, 80.9] & [24.1, 36.7] & [50.8, 63.5] \\
VST-7B-SFT & [40.0, 53.2] & [35.6, 50.8] & [59.7, 72.7] & [46.6, 60.3] & [37.7, 50.6] \\
SenseNova-SI (InternVL3-8B) & [40.4, 53.6] & [43.5, 58.9] & [67.0, 79.1] & [14.2, 25.0] & [42.5, 55.4] \\
Spatial-SSRL-7B & [36.4, 49.5] & [40.4, 55.8] & [50.6, 64.1] & [16.4, 27.7] & [38.6, 51.4] \\
\bottomrule
\end{tabularx}
\endgroup
\end{table}

\begin{table}[!htbp]
\centering
\caption{\textbf{Dimension-level 95\% confidence intervals: additional configurations.} Confidence limits are percentages. Sample sizes are GC: 215, SC: 158, VA: 200, WF: 200, and TN: 227. $\dagger$ marks summary-derived counts; $\ddagger$ marks original evaluator scores.}
\label{tab:ci_dimensions_additional}
\begingroup
\small
\setlength{\tabcolsep}{4pt}
\renewcommand{\arraystretch}{1.14}
\begin{tabularx}{\linewidth}{Xccccc}
\toprule
\rowcolor{SIGHTHeader}
\textbf{Model / Configuration} & \textbf{GC} & \textbf{SC} & \textbf{VA} & \textbf{WF} & \textbf{TN} \\
\midrule
Gemini-3.8-Flash & [62.8, 75.1] & [39.2, 54.6] & [74.5, 85.4] & [95.7, 99.5] & [66.1, 77.7] \\
Claude-Fable-5.1 & [63.3, 75.5] & [42.3, 57.7] & [71.2, 82.7] & [94.3, 98.9] & [66.1, 77.7] \\
GPT-5.5 (no reasoning) & [50.1, 63.2] & [31.4, 46.4] & [68.6, 80.5] & [27.8, 40.8] & [63.3, 75.2] \\
Claude-Opus-4.8 & [42.2, 55.5] & [31.4, 46.4] & [55.6, 68.9] & [39.7, 53.4] & [59.2, 71.5] \\
DeepSeek-V4.1-Flash & [35.0, 48.1] & [37.4, 52.7] & [50.6, 64.1] & [67.5, 79.6] & [48.6, 61.4] \\
MiMo-V2.6-Pro & [42.7, 55.9] & [35.0, 50.2] & [49.1, 62.7] & [68.0, 80.0] & [42.9, 55.8] \\
InternVL3.5-241B-A28B & [43.6, 56.9] & [34.4, 49.6] & [61.2, 74.1] & [15.9, 27.2] & [50.8, 63.5] \\
Qwen3-VL-30B-A3B & [43.1, 56.4] & [36.8, 52.1] & [58.2, 71.3] & [17.7, 29.3] & [52.5, 65.2] \\
InternVL3.5-30B-A3B & [35.0, 48.1] & [30.2, 45.1] & [60.2, 73.1] & [13.7, 24.5] & [47.2, 60.1] \\
Gemma-4-12B-it$^{\ddagger}$ & [33.2, 46.2] & [35.6, 50.8] & [50.1, 63.7] & [32.0, 45.4] & [48.1, 61.0] \\
Kimi-VL-A3B-Instruct & [31.9, 44.8] & [33.8, 48.9] & [45.6, 59.3] & [25.0, 37.7] & [42.5, 55.4] \\
GLM-4.6V-Flash & [37.3, 50.4] & [34.4, 49.6] & [47.6, 61.3] & [16.4, 27.7] & [43.3, 56.2] \\
Step3-VL-10B & [34.1, 47.1] & [34.4, 49.6] & [31.6, 44.9] & [34.9, 48.4] & [33.9, 46.6] \\
Gemma-4-E4B & [28.8, 41.5] & [44.2, 59.6] & [29.7, 42.9] & [20.9, 33.0] & [29.7, 42.1] \\
\bottomrule
\end{tabularx}
\endgroup
\end{table}

\subsection{Limitations}
\label{app:limitations}

\paragraph{Annotation and verification.}
Question construction and verification were conducted by researchers with
experience in computer vision and multimodal learning. Each candidate
question underwent independent verification by a reviewer who had not
constructed the item. The final questions were not independently labeled
by multiple annotators, and the records required to estimate inter-annotator
agreement are unavailable. The review process filtered ambiguous and
insufficiently grounded questions but cannot eliminate all annotation
errors or ambiguities in interpretation.

\bodyleadin{Evaluation scope.}
{\balanceAppendixLines SIGHT-Bench uses four-choice questions to enable consistent evaluation across heterogeneous spatial tasks. This format does not directly assess continuous geometric estimation and may permit answer-selection heuristics. The benchmark focuses on stationary elevated outdoor observations, and its results may not transfer directly to egocentric or dynamically moving-camera settings. Our SpatialClaw evaluation disables external perception modules, while the additional pySpatial experiments evaluate a full perception-enabled pipeline. These evaluations cover specific agent implementations and do not establish the performance of all perception-enabled spatial agents. The full perception-enabled SpatialClaw configuration remains unevaluated due to restricted access to its required SAM3 weights.\par}

\subsection{Expanded Task Examples}
\label{app:expanded_examples}

\hyperref[fig:qa_01]{Figures~\ref*{fig:qa_01}}--\ref{fig:qa_24} provide two questions for each of the 12 subtasks, including the answer choices and ground-truth answers. View Selection is labeled Adjacent View Matching in the source examples.

\begingroup
\setlength{\abovecaptionskip}{2pt}
\makeatletter
\setlength{\@fpsep}{8pt plus 1pt}
\makeatother
\begin{figure}[!htp]\centering
\includegraphics[trim=28bp 24bp 28bp 14bp,clip,height=0.273\textheight]{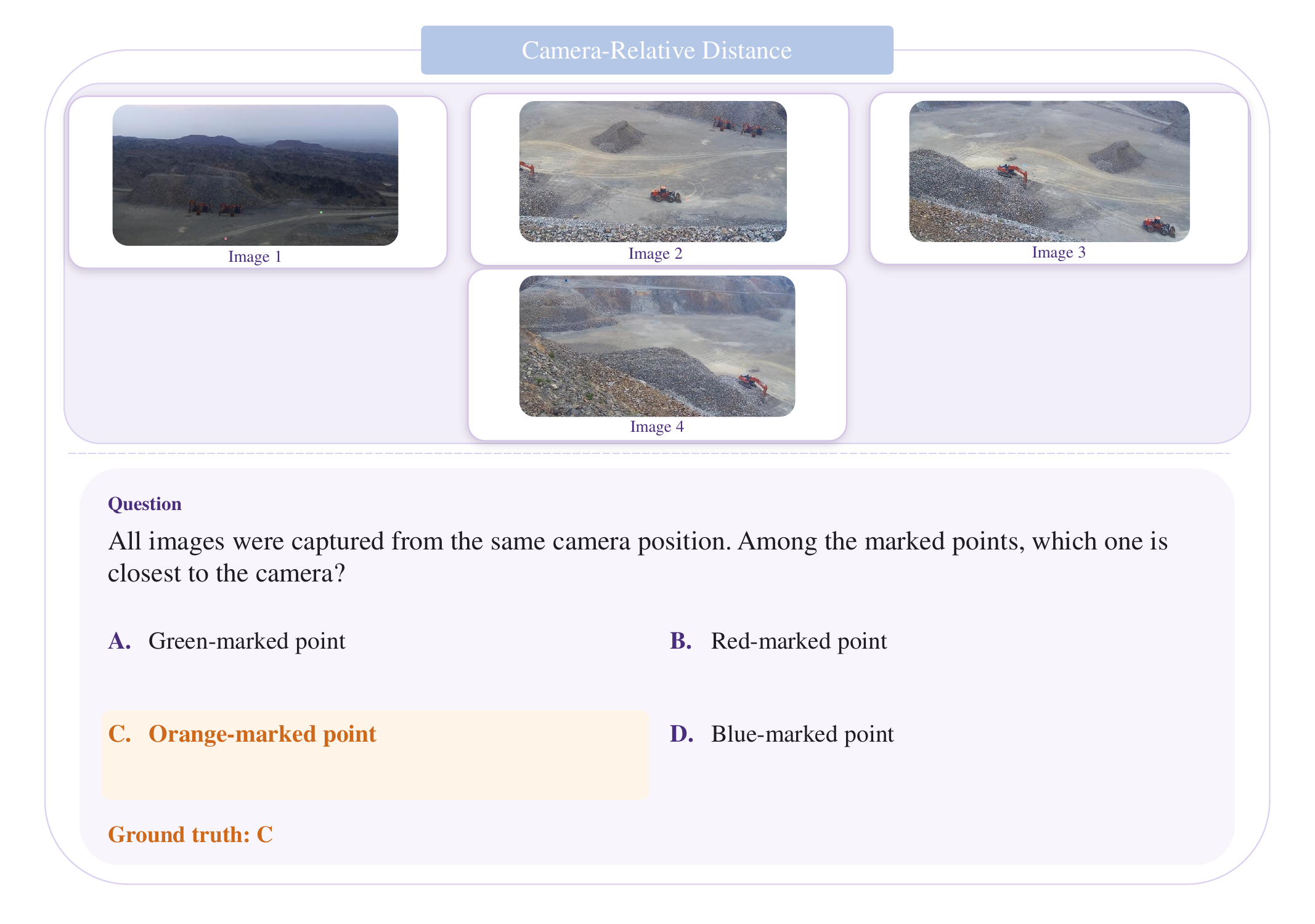}
\caption{\textbf{GC: Camera-relative distance.} Selected example QA 01.}
\label{fig:qa_01}
\end{figure}

\begin{figure}[!htp]\centering
\includegraphics[trim=28bp 24bp 28bp 14bp,clip,height=0.296\textheight]{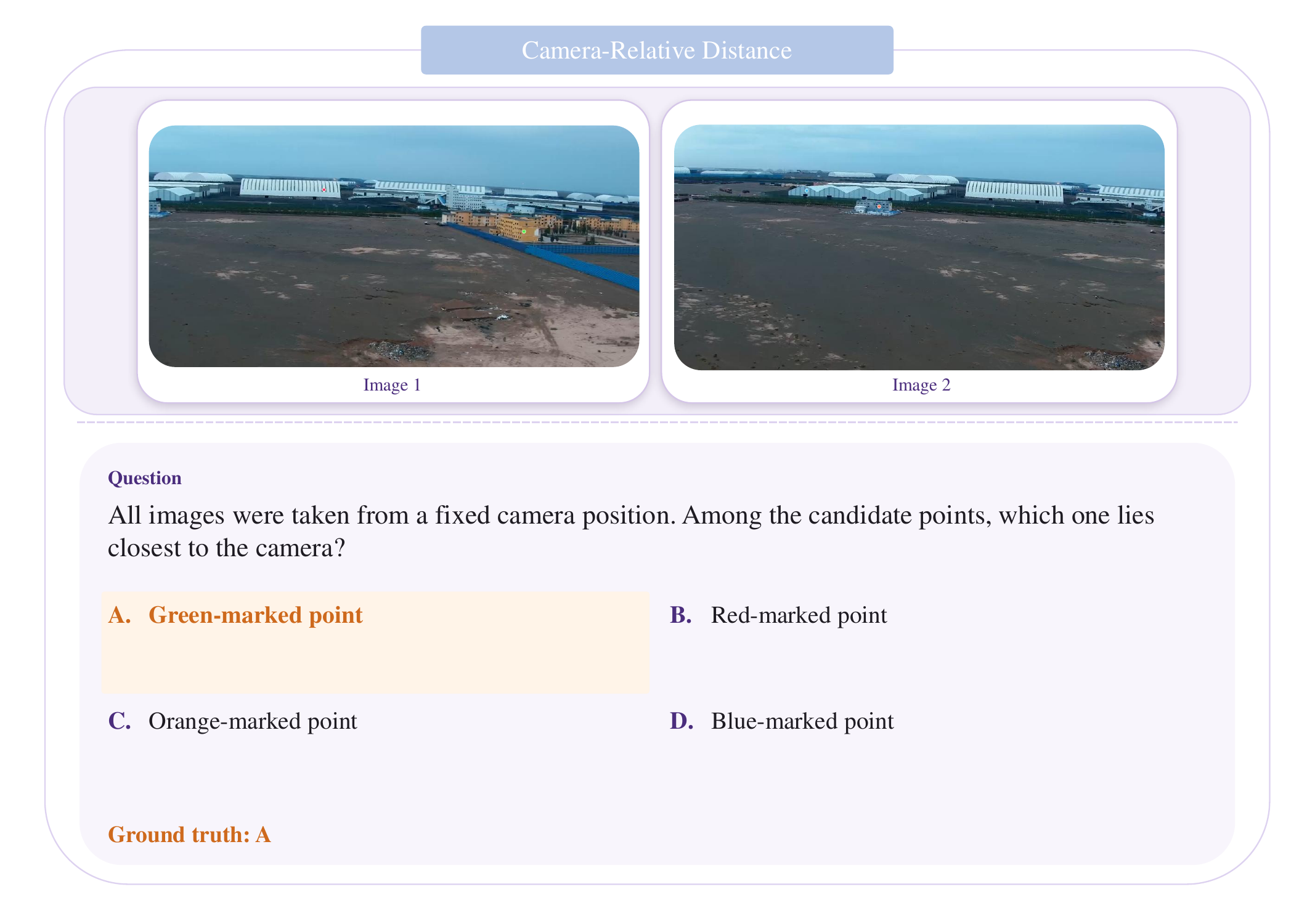}
\caption{\textbf{GC: Camera-relative distance.} Selected example QA 02.}
\label{fig:qa_02}
\end{figure}

\begin{figure}[!htp]\centering
\includegraphics[trim=28bp 24bp 28bp 14bp,clip,height=0.296\textheight]{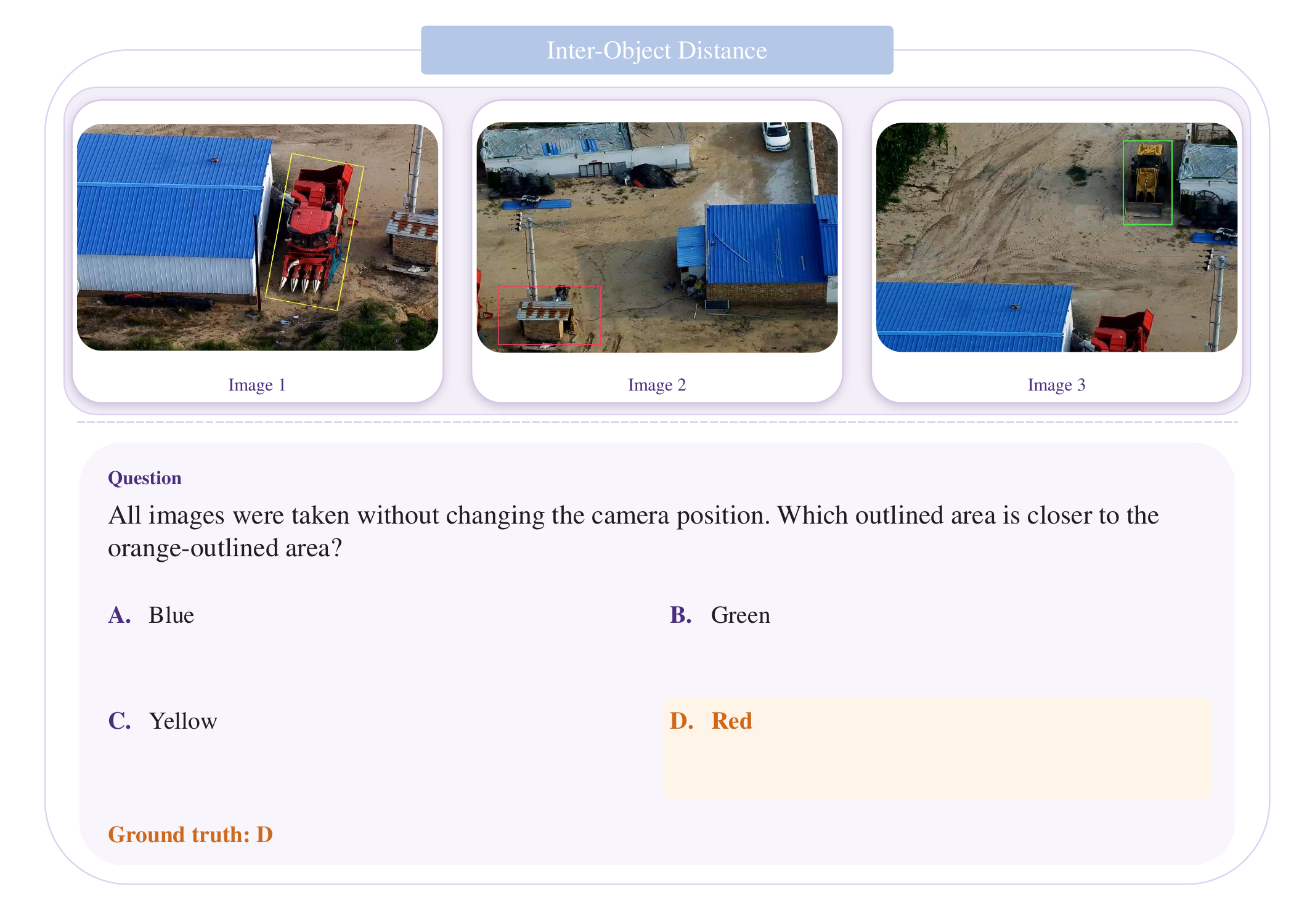}
\caption{\textbf{GC: Inter-object distance.} Selected example QA 03.}
\label{fig:qa_03}
\end{figure}

\begin{figure}[!htp]\centering
\includegraphics[trim=28bp 24bp 28bp 14bp,clip,height=0.296\textheight]{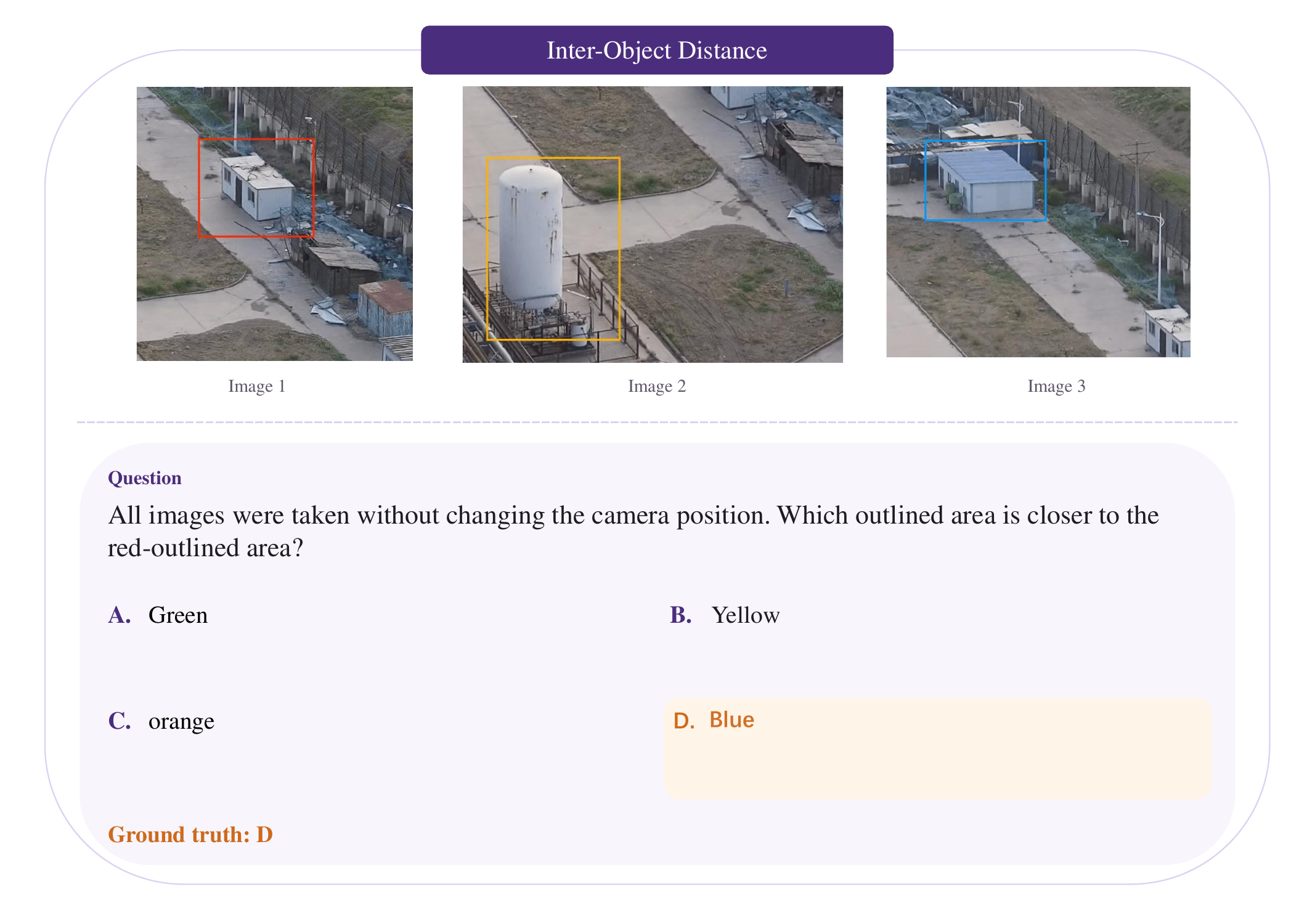}
\caption{\textbf{GC: Inter-object distance.} Selected example QA 04.}
\label{fig:qa_04}
\end{figure}

\begin{figure}[!htp]\centering
\includegraphics[trim=28bp 24bp 28bp 14bp,clip,height=0.296\textheight]{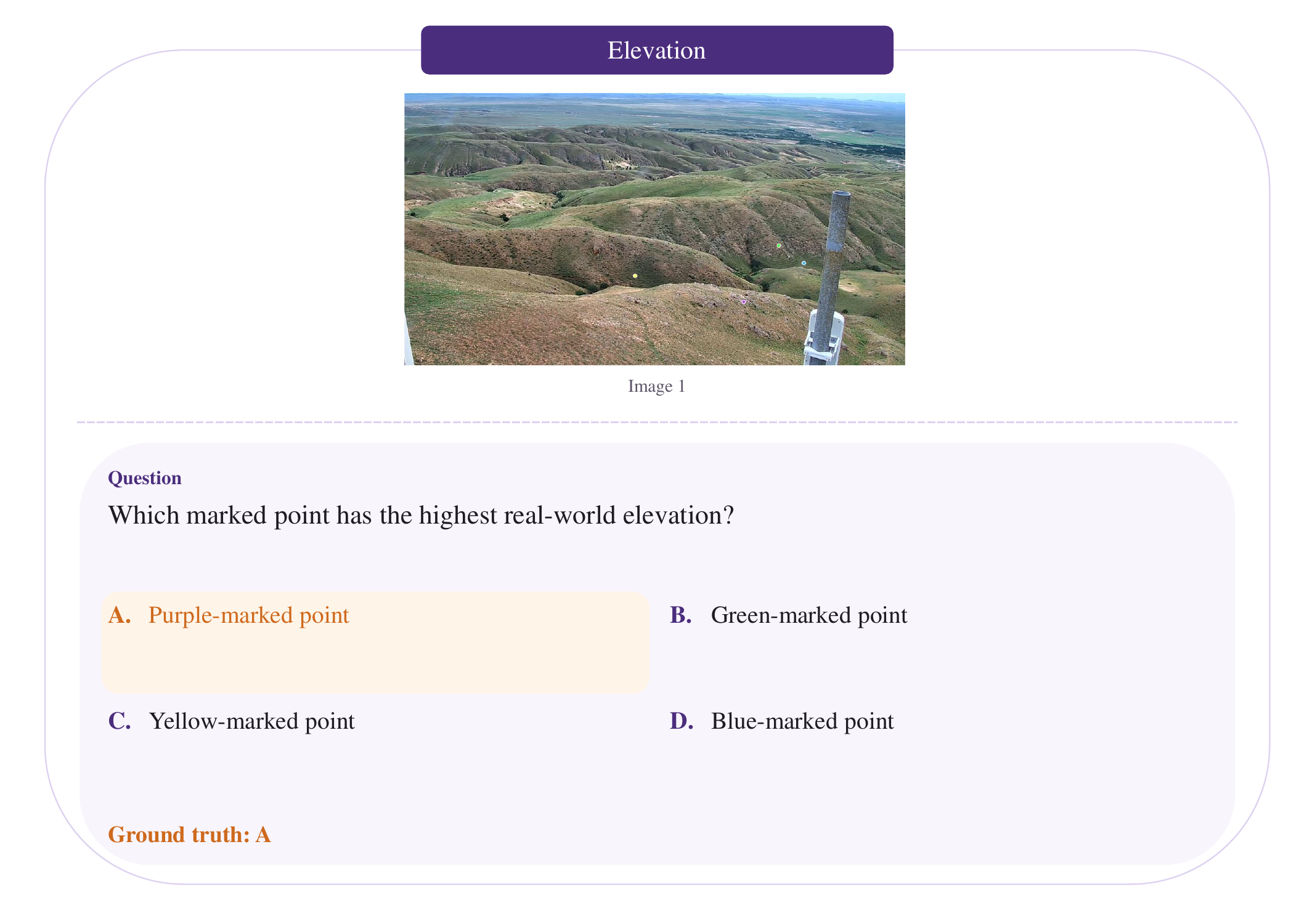}
\caption{\textbf{GC: Physical elevation.} Selected example QA 05.}
\label{fig:qa_05}
\end{figure}

\begin{figure}[!htp]\centering
\includegraphics[trim=28bp 24bp 28bp 14bp,clip,height=0.296\textheight]{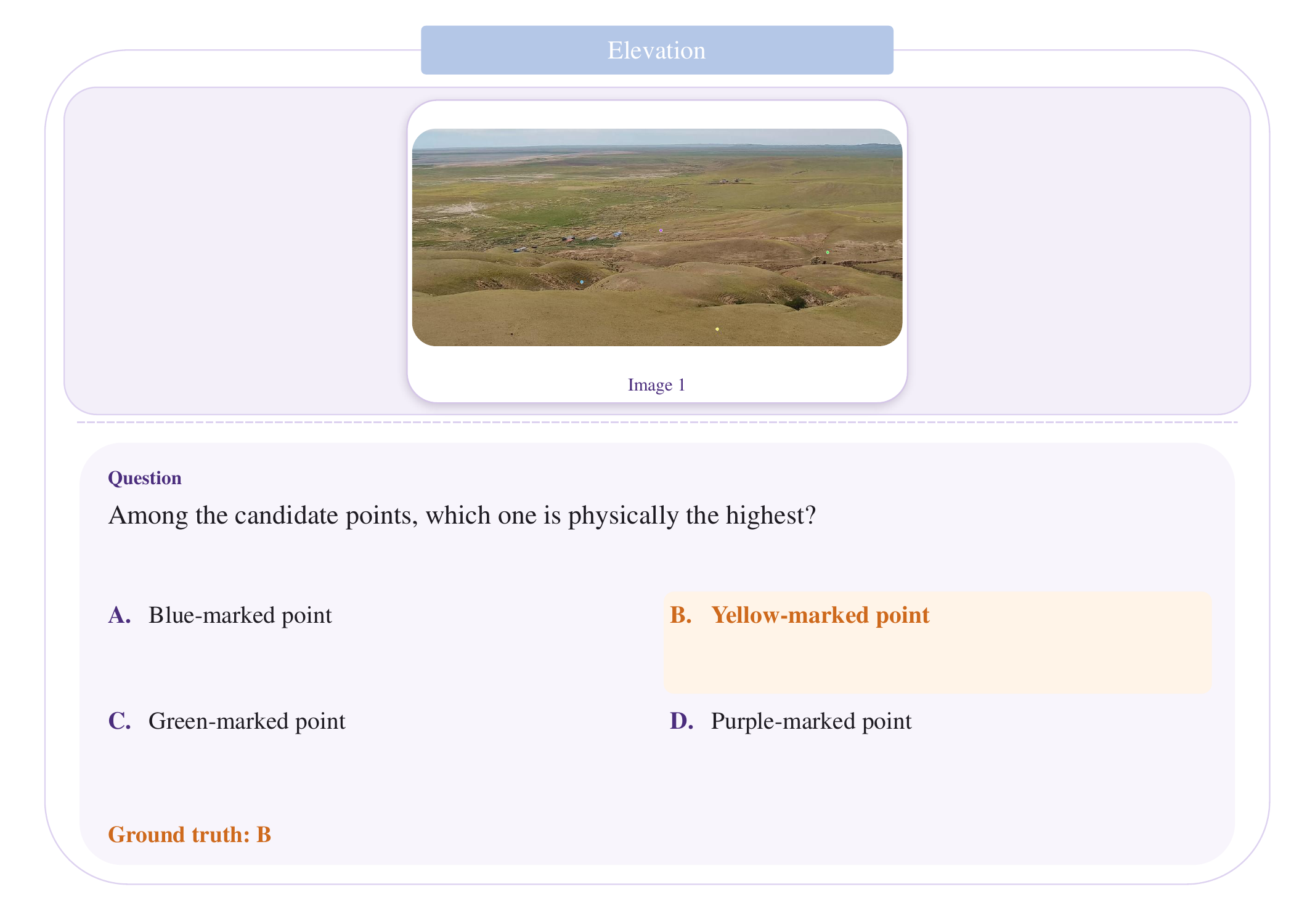}
\caption{\textbf{GC: Physical elevation.} Selected example QA 06.}
\label{fig:qa_06}
\end{figure}

\begin{figure}[!htp]\centering
\includegraphics[trim=28bp 24bp 28bp 14bp,clip,height=0.296\textheight]{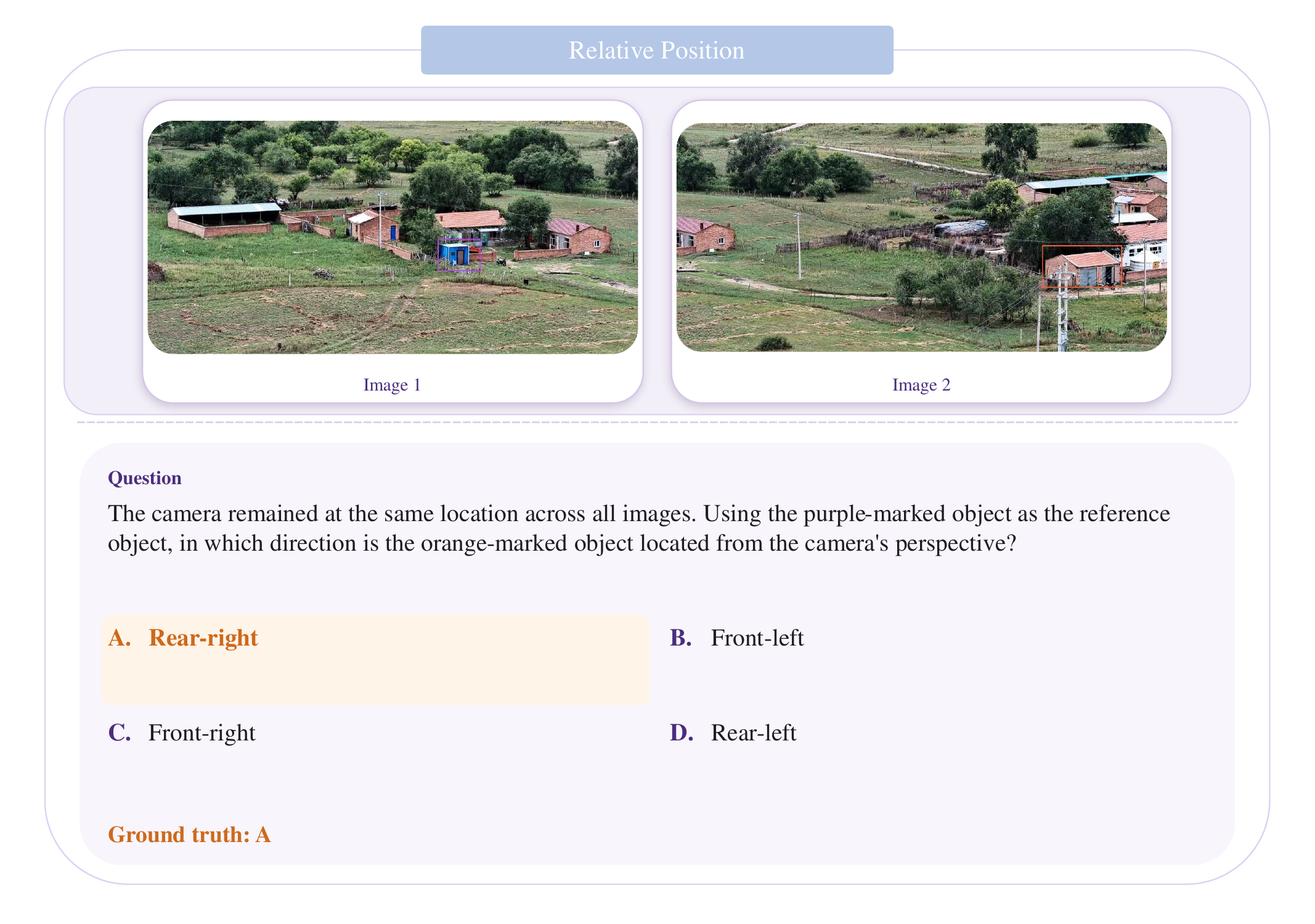}
\caption{\textbf{SC: Relative position.} Selected example QA 07.}
\label{fig:qa_07}
\end{figure}

\begin{figure}[!htp]\centering
\includegraphics[trim=28bp 24bp 28bp 14bp,clip,height=0.296\textheight]{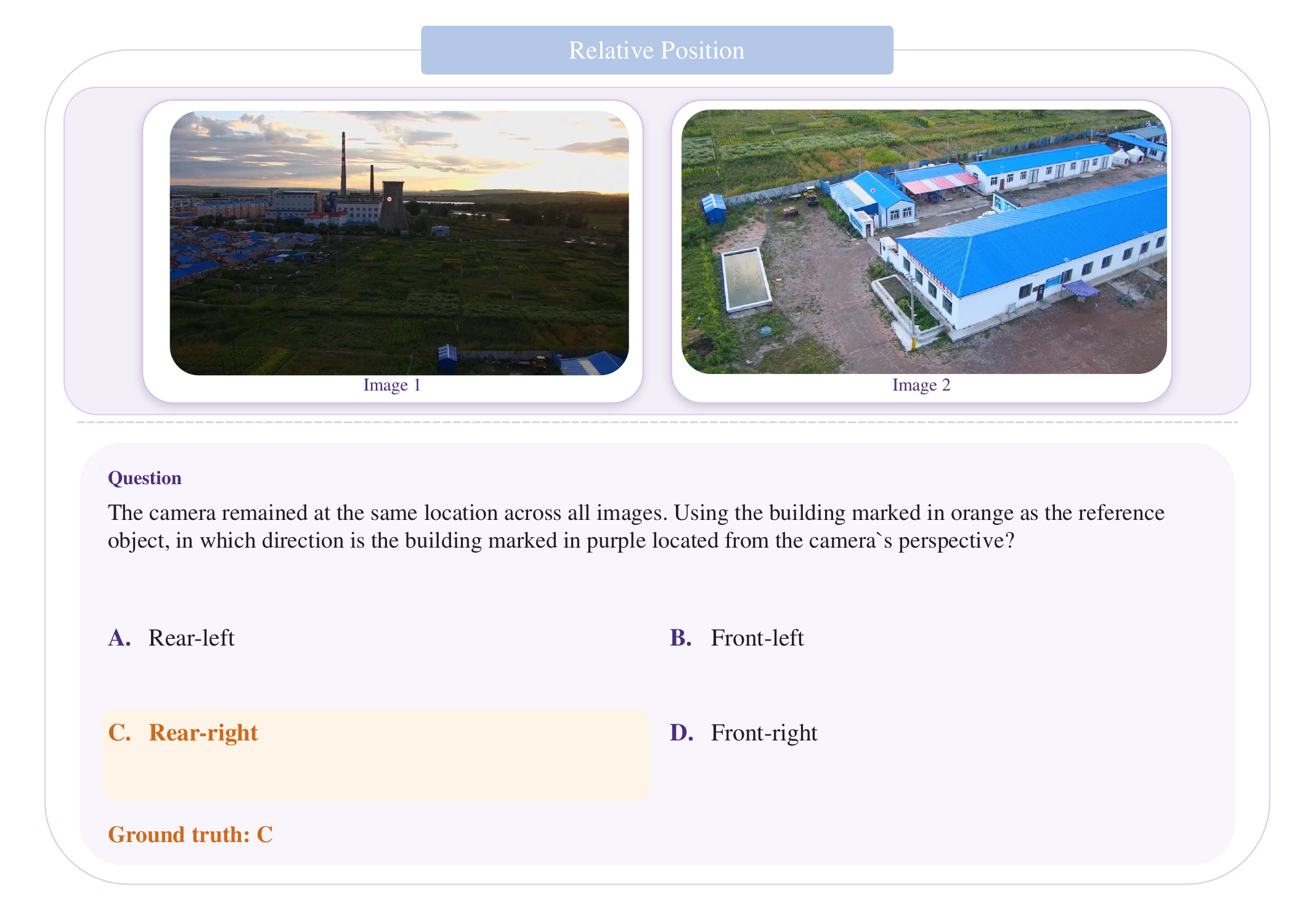}
\caption{\textbf{SC: Relative position.} Selected example QA 08.}
\label{fig:qa_08}
\end{figure}

\begin{figure}[!htp]\centering
\includegraphics[trim=28bp 24bp 28bp 14bp,clip,height=0.296\textheight]{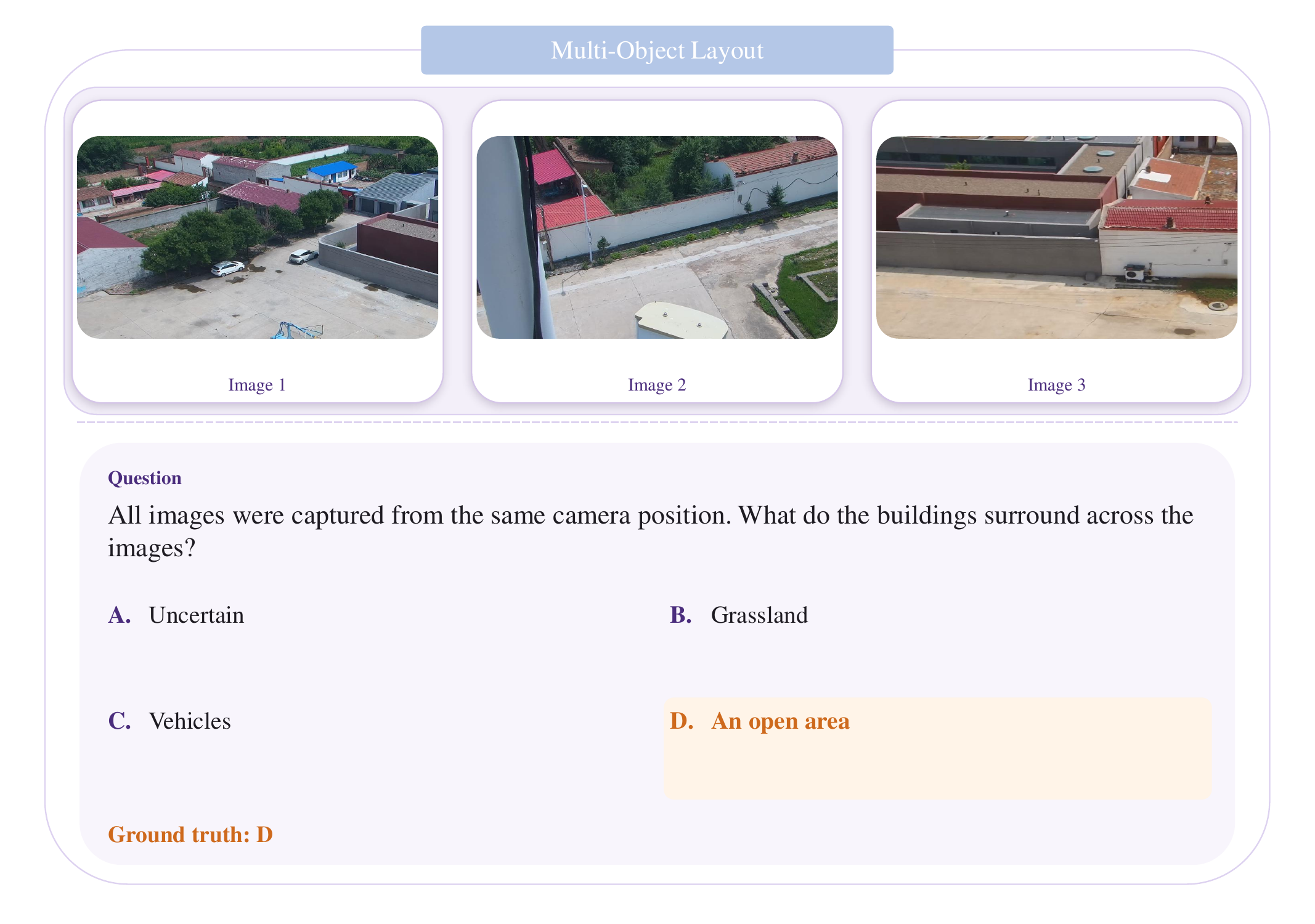}
\caption{\textbf{SC: Multi-object layout.} Selected example QA 09.}
\label{fig:qa_09}
\end{figure}

\begin{figure}[!htp]\centering
\includegraphics[trim=28bp 24bp 28bp 14bp,clip,height=0.296\textheight]{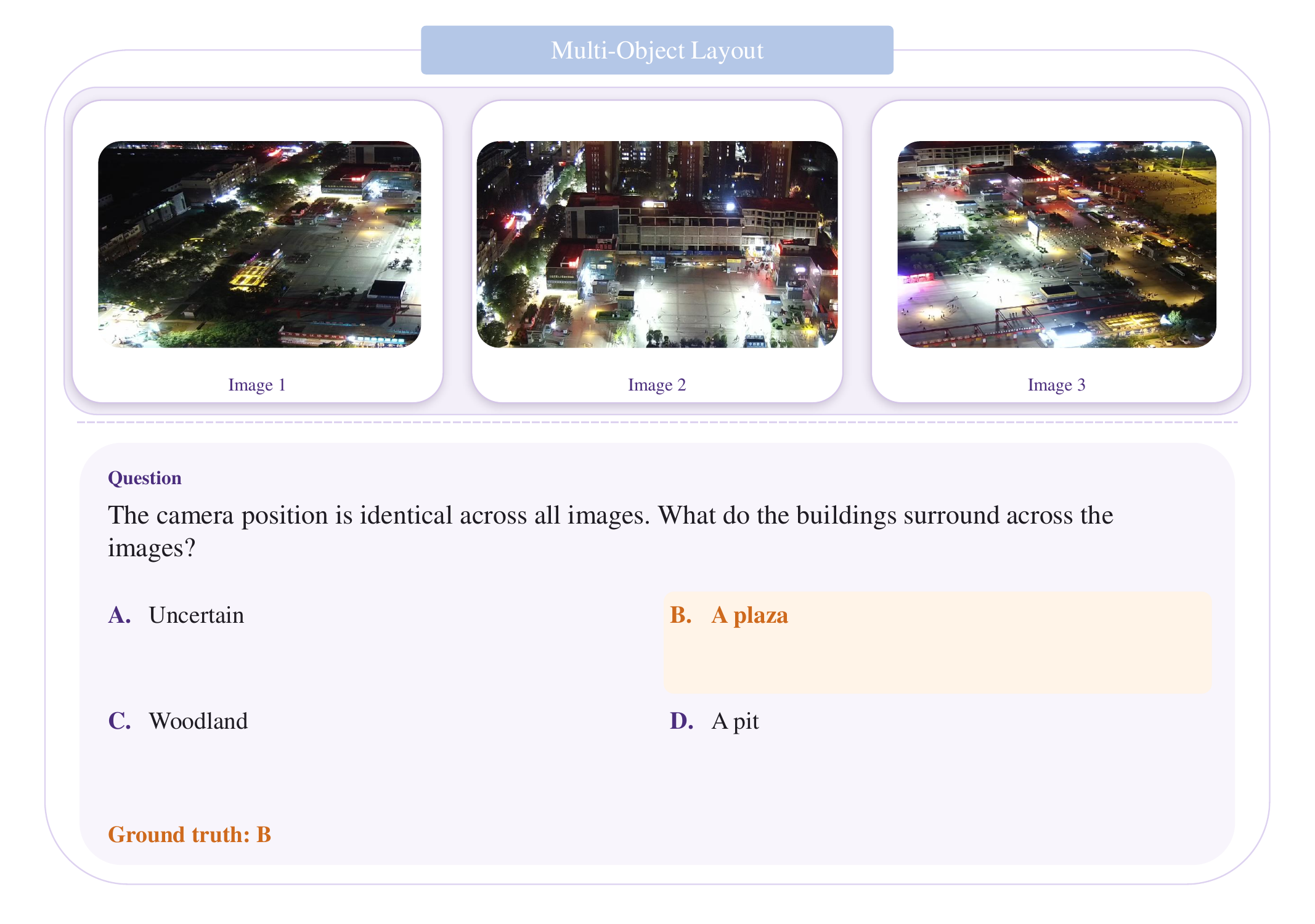}
\caption{\textbf{SC: Multi-object layout.} Selected example QA 10.}
\label{fig:qa_10}
\end{figure}

\begin{figure}[!htp]\centering
\includegraphics[trim=28bp 24bp 28bp 14bp,clip,height=0.296\textheight]{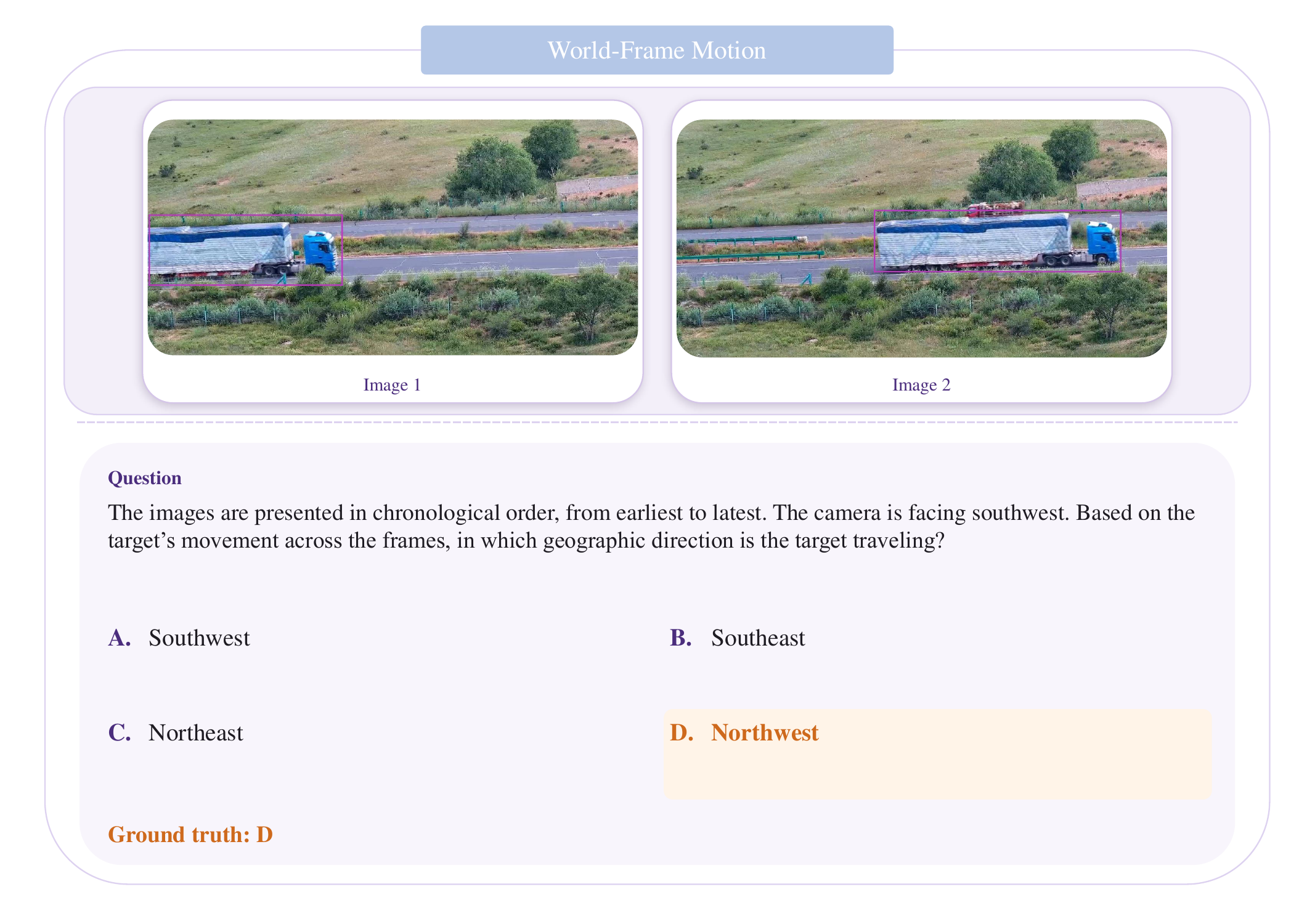}
\caption{\textbf{WF: World-frame motion.} Selected example QA 11.}
\label{fig:qa_11}
\end{figure}

\begin{figure}[!htp]\centering
\includegraphics[trim=28bp 24bp 28bp 14bp,clip,height=0.296\textheight]{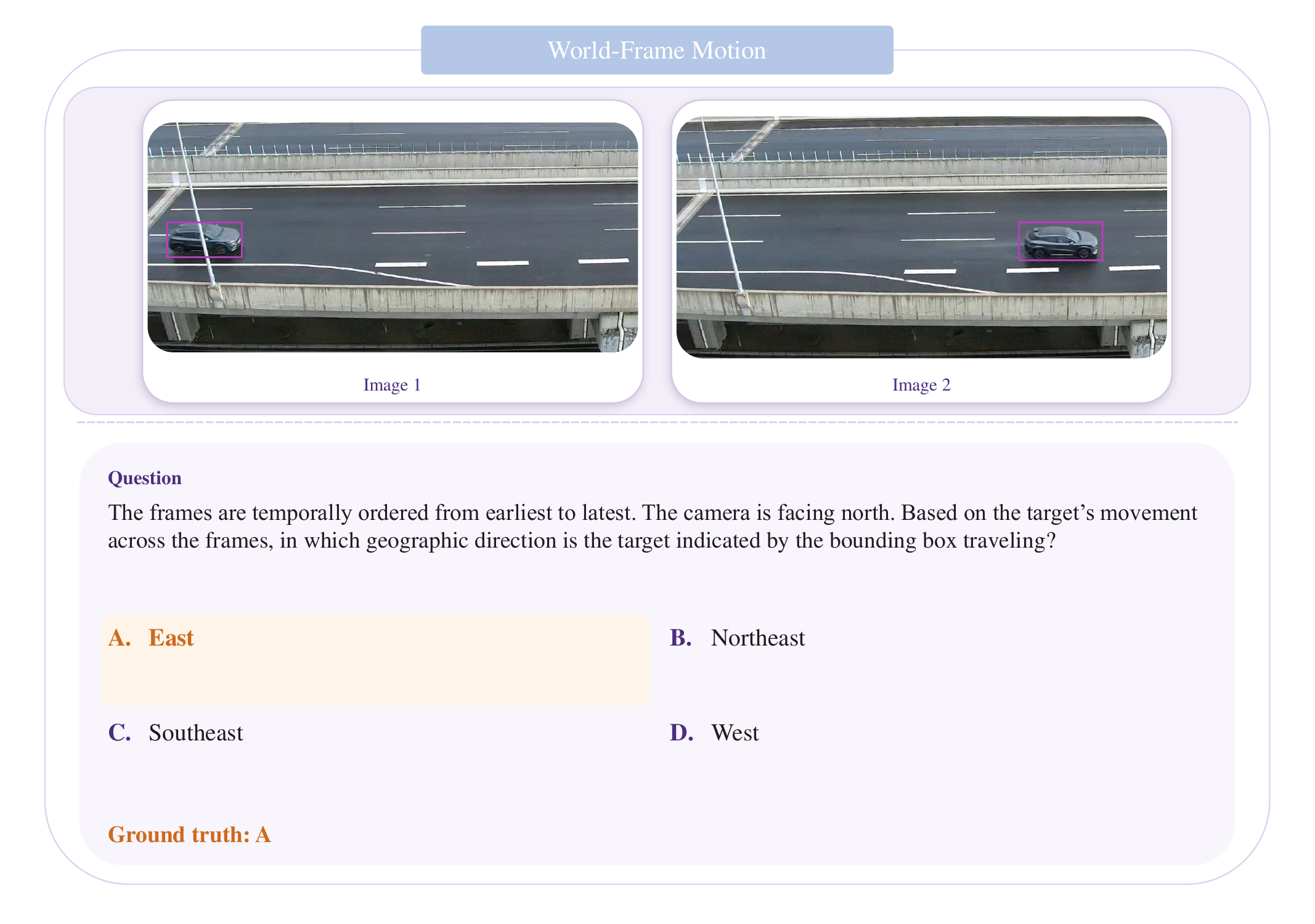}
\caption{\textbf{WF: World-frame motion.} Selected example QA 12.}
\label{fig:qa_12}
\end{figure}

\begin{figure}[!htp]\centering
\includegraphics[trim=28bp 24bp 28bp 14bp,clip,height=0.296\textheight]{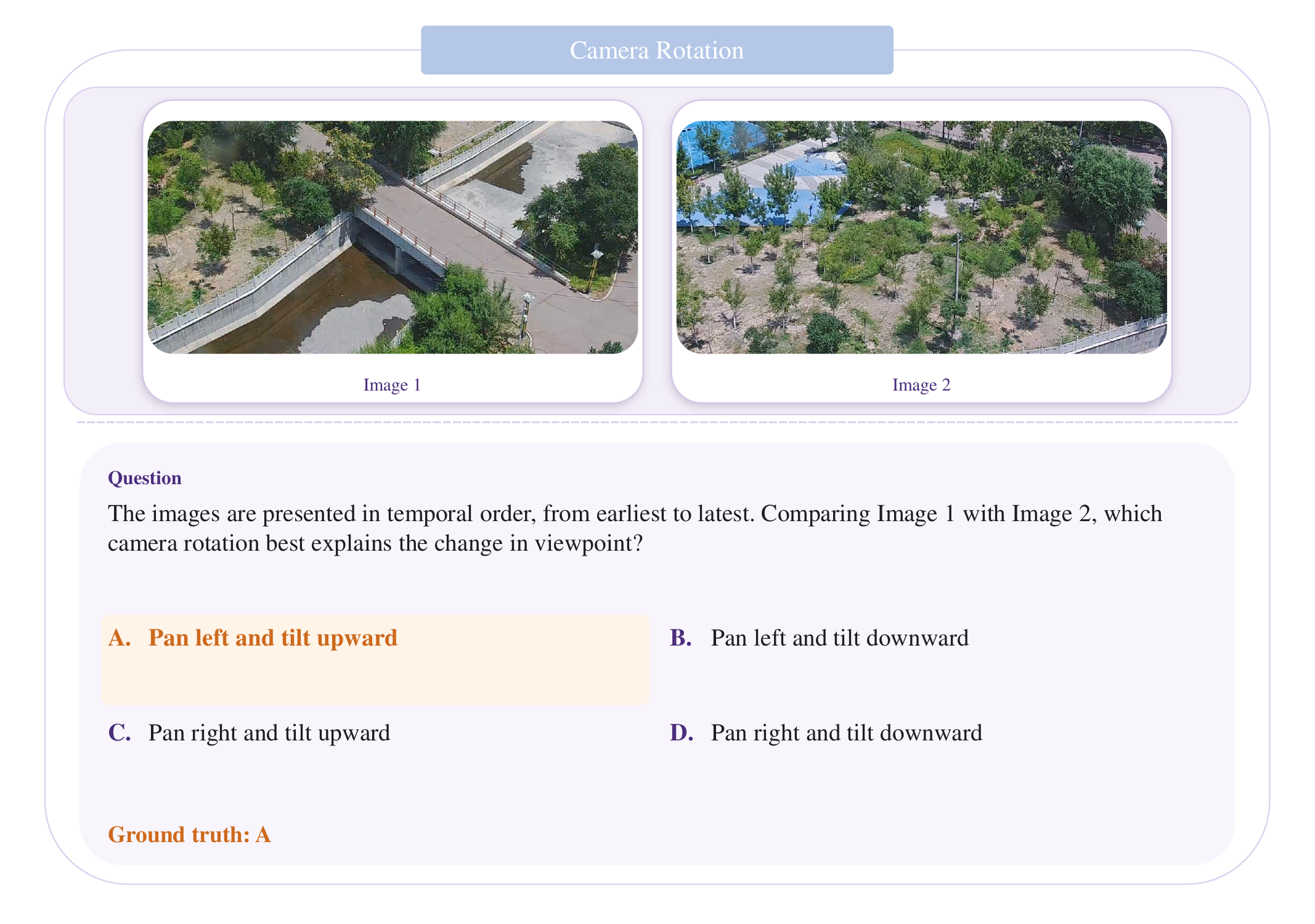}
\caption{\textbf{VA: Camera rotation.} Selected example QA 13.}
\label{fig:qa_13}
\end{figure}

\begin{figure}[!htp]\centering
\includegraphics[trim=28bp 24bp 28bp 14bp,clip,height=0.296\textheight]{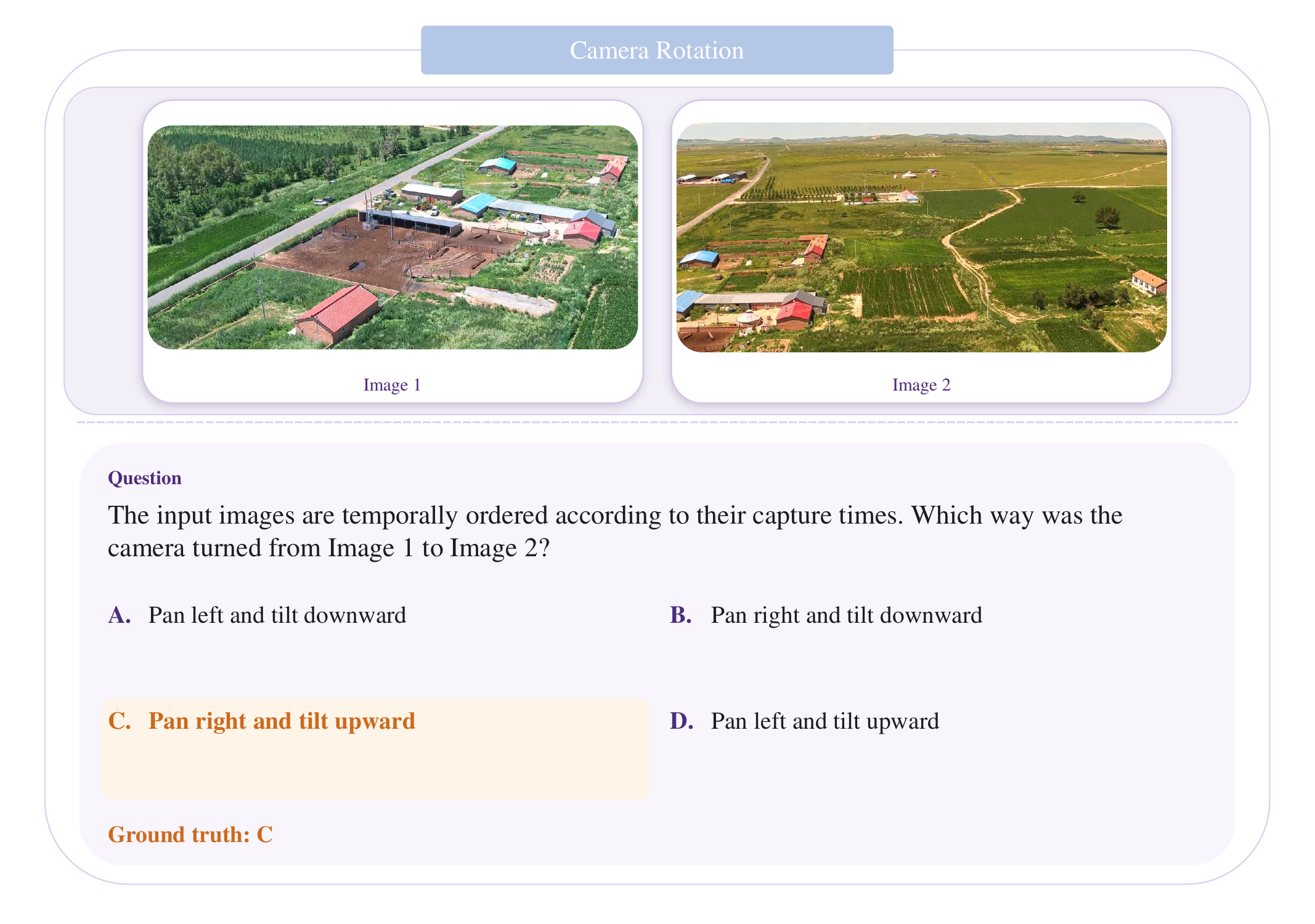}
\caption{\textbf{VA: Camera rotation.} Selected example QA 14.}
\label{fig:qa_14}
\end{figure}

\begin{figure}[!htp]\centering
\includegraphics[trim=28bp 24bp 28bp 14bp,clip,height=0.296\textheight]{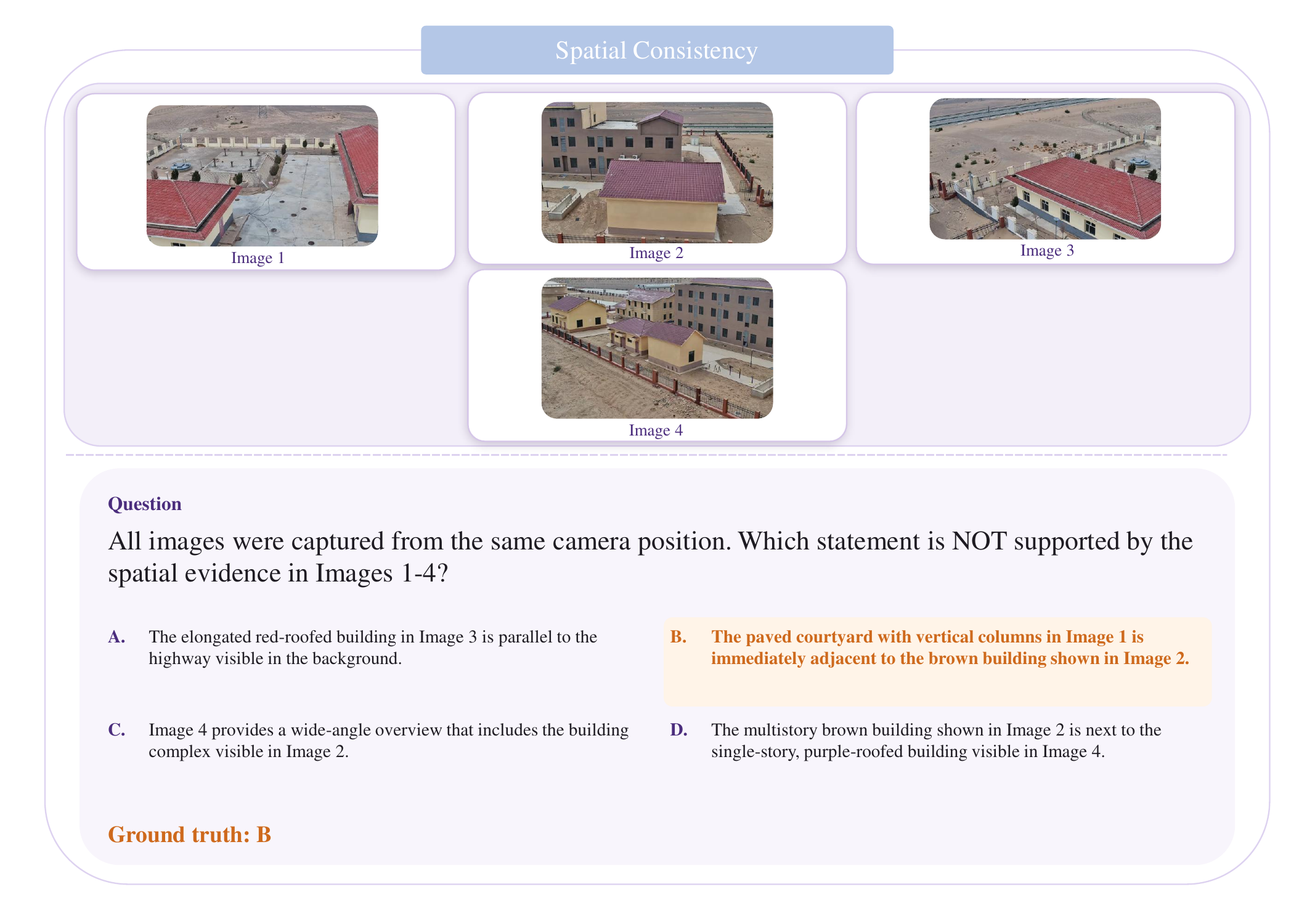}
\caption{\textbf{TN: Spatial consistency.} Selected example QA 15.}
\label{fig:qa_15}
\end{figure}

\begin{figure}[!htp]\centering
\includegraphics[trim=28bp 24bp 28bp 14bp,clip,height=0.296\textheight]{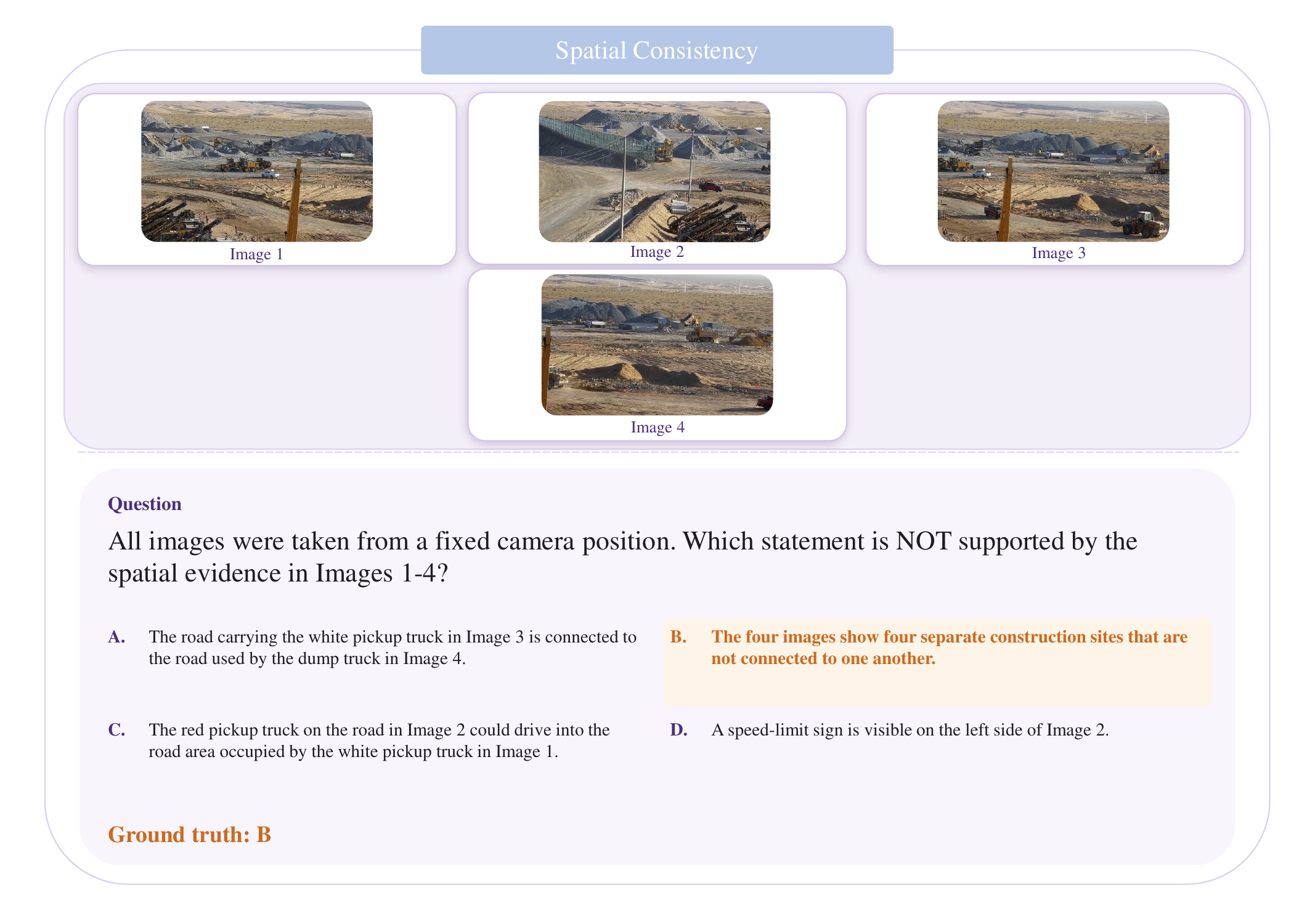}
\caption{\textbf{TN: Spatial consistency.} Selected example QA 16.}
\label{fig:qa_16}
\end{figure}

\begin{figure}[!htp]\centering
\includegraphics[trim=28bp 24bp 28bp 14bp,clip,height=0.296\textheight]{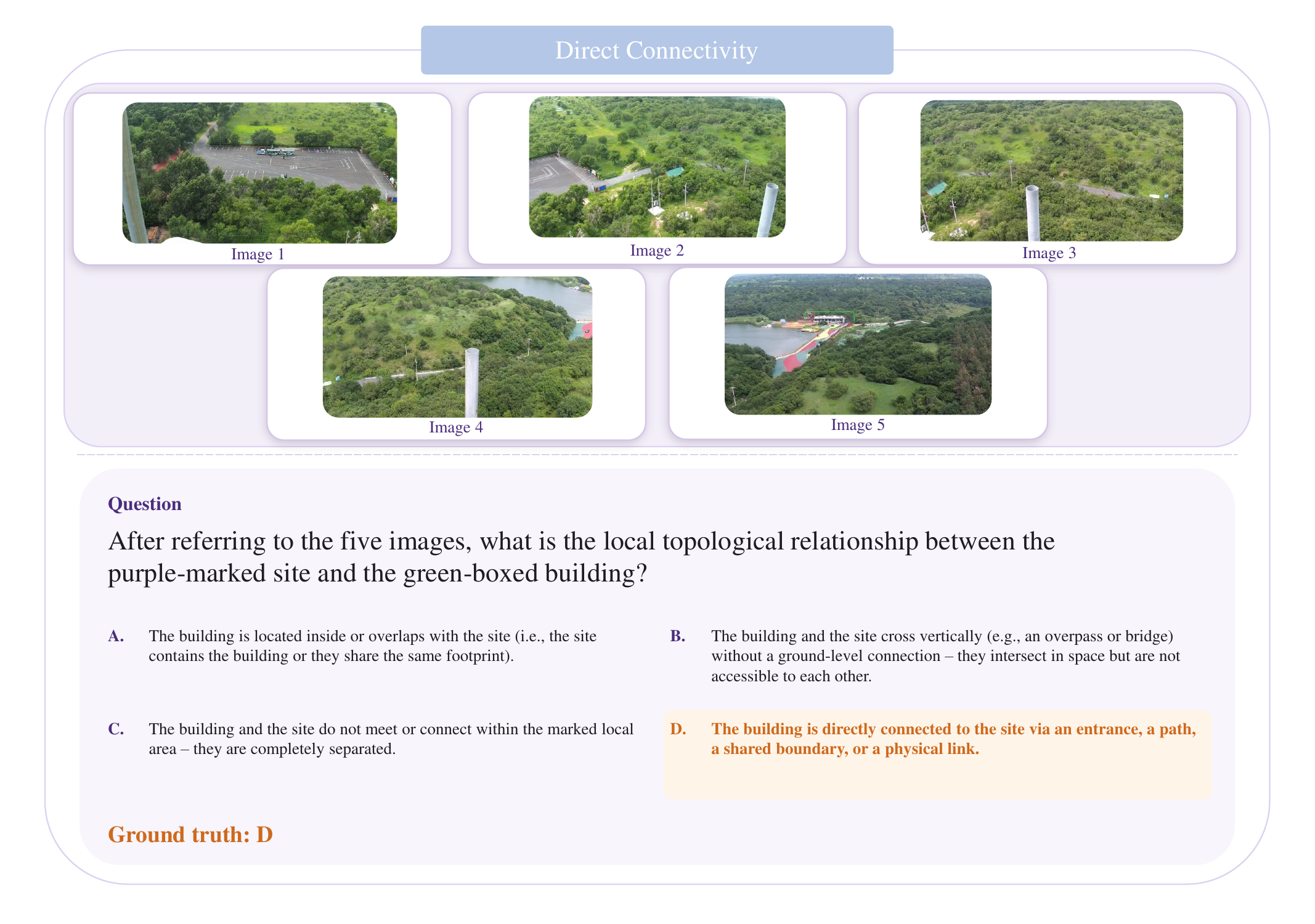}
\caption{\textbf{TN: Direct connectivity.} Selected example QA 17.}
\label{fig:qa_17}
\end{figure}

\begin{figure}[!htp]\centering
\includegraphics[trim=28bp 24bp 28bp 14bp,clip,height=0.296\textheight]{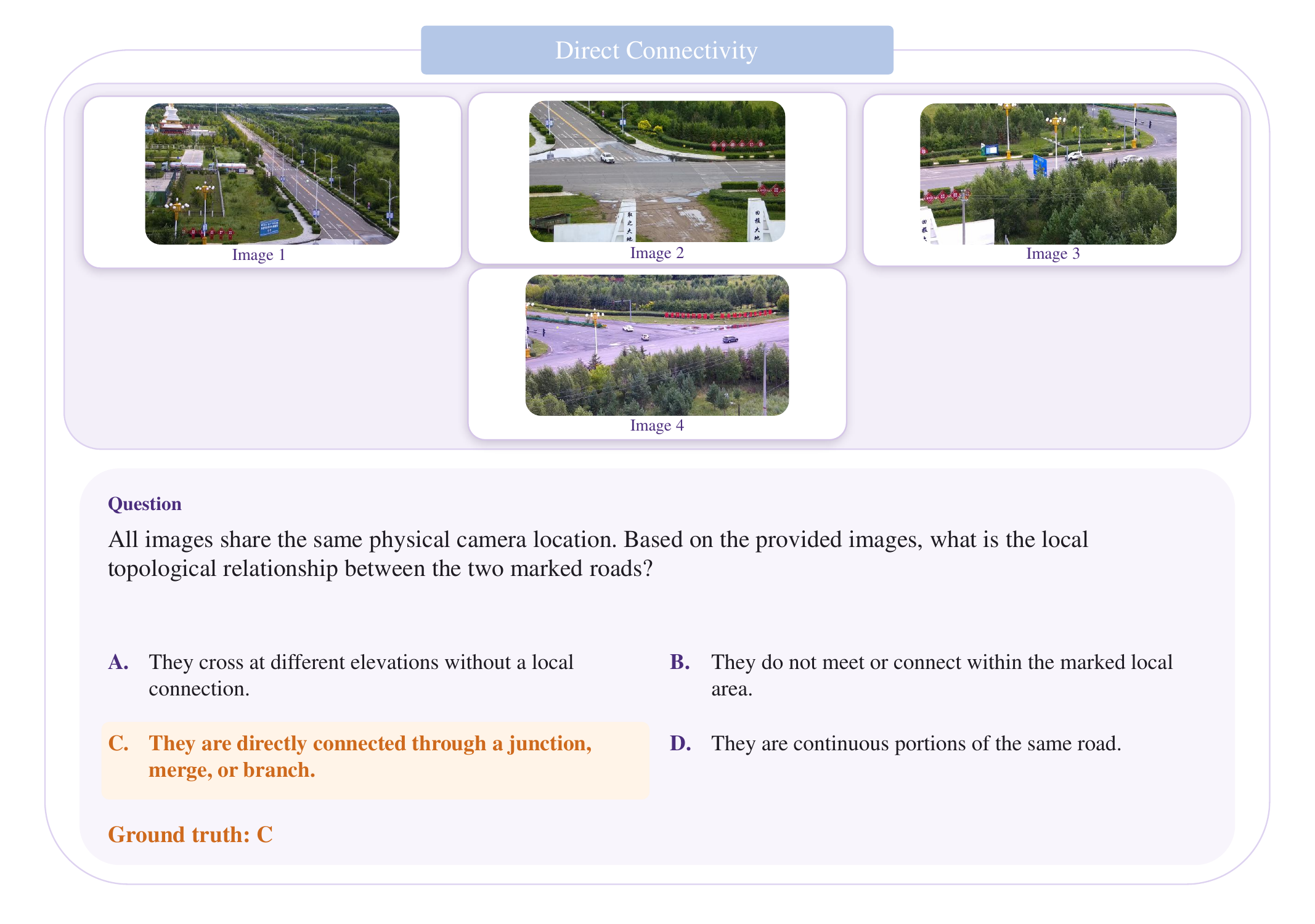}
\caption{\textbf{TN: Direct connectivity.} Selected example QA 18.}
\label{fig:qa_18}
\end{figure}

\begin{figure}[!htp]\centering
\includegraphics[trim=28bp 24bp 28bp 14bp,clip,height=0.296\textheight]{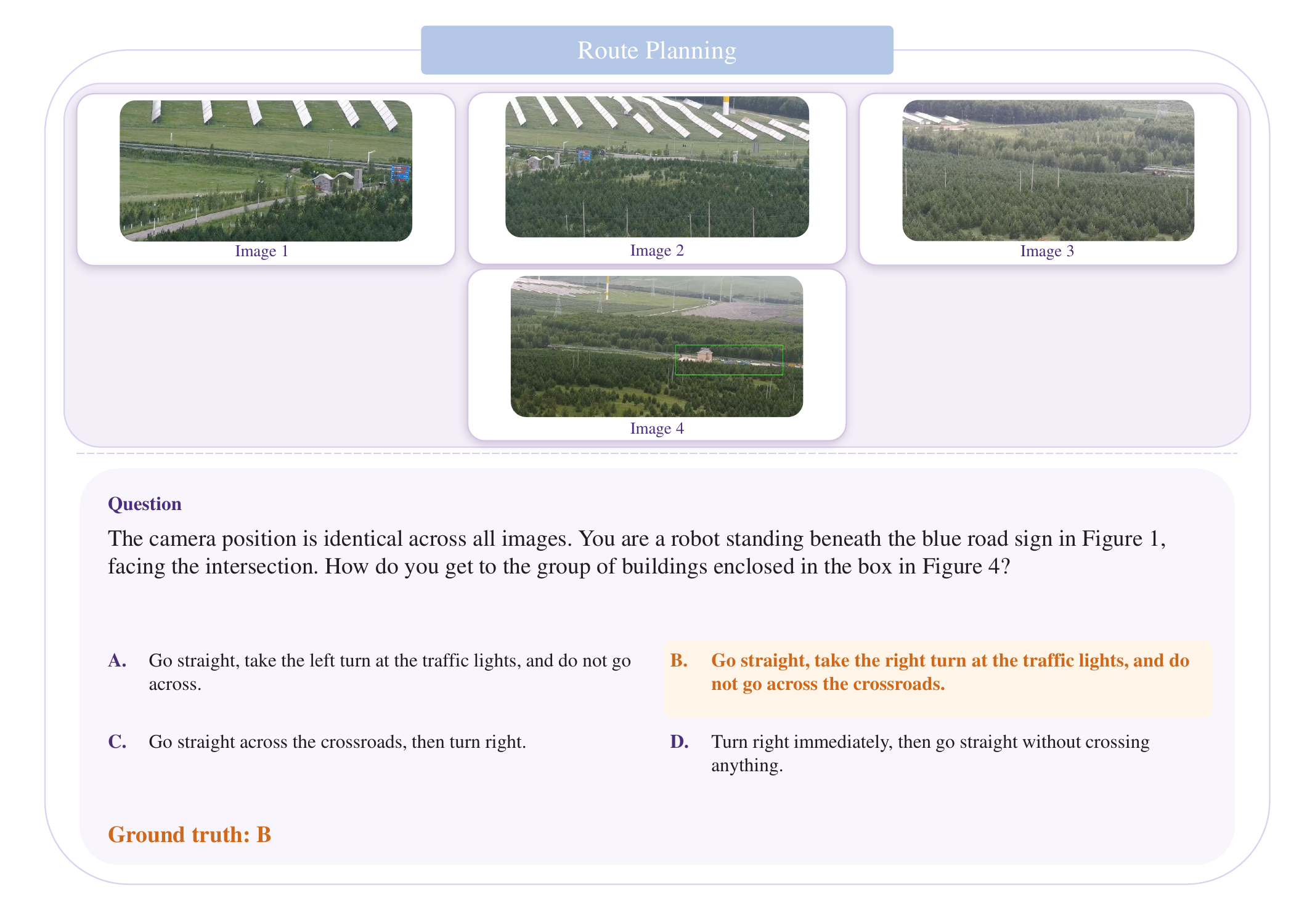}
\caption{\textbf{TN: Route planning.} Selected example QA 19.}
\label{fig:qa_19}
\end{figure}

\begin{figure}[!htp]\centering
\includegraphics[trim=28bp 24bp 28bp 14bp,clip,height=0.296\textheight]{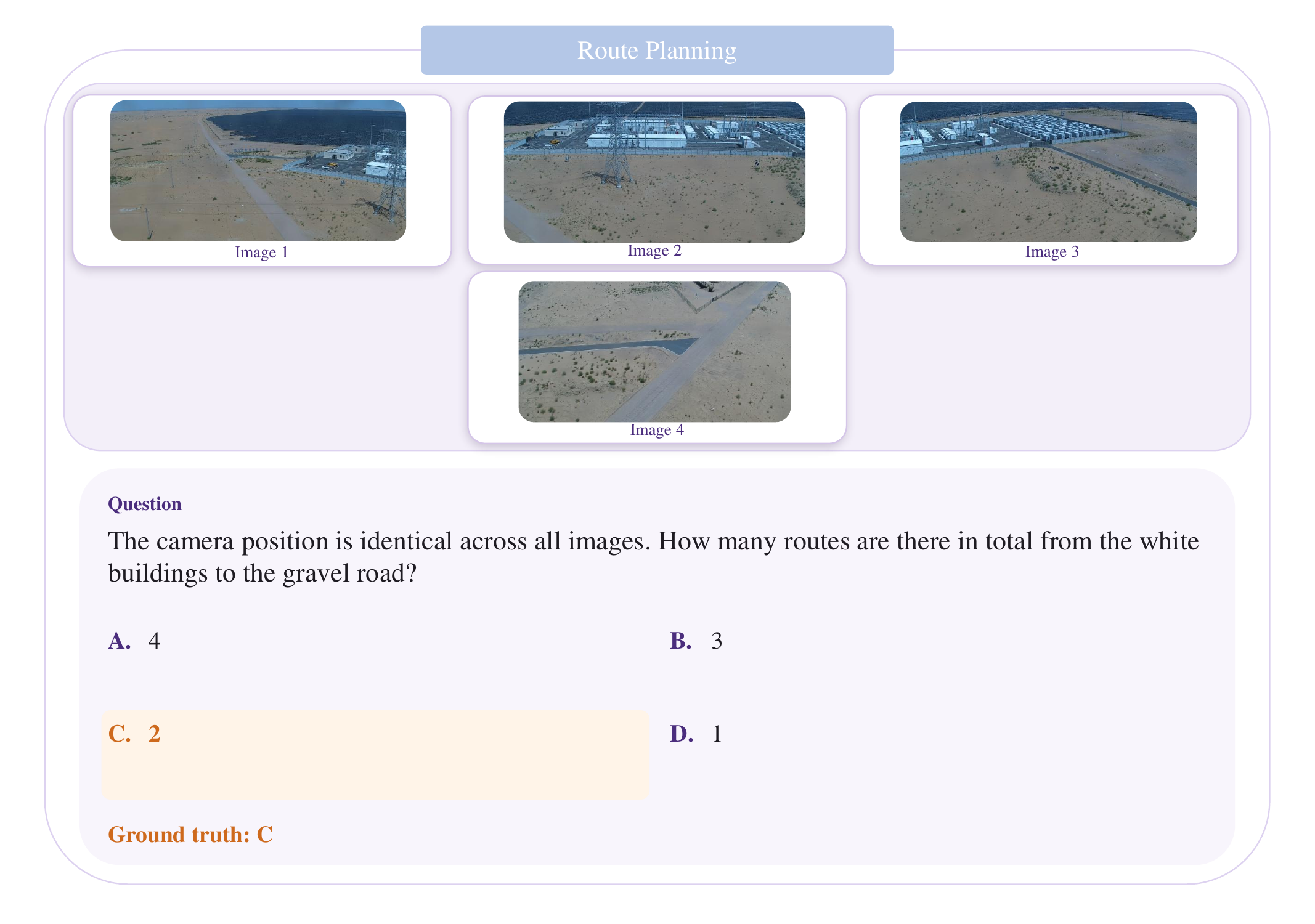}
\caption{\textbf{TN: Route planning.} Selected example QA 20.}
\label{fig:qa_20}
\end{figure}

\begin{figure}[!htp]\centering
\includegraphics[trim=28bp 24bp 28bp 14bp,clip,height=0.296\textheight]{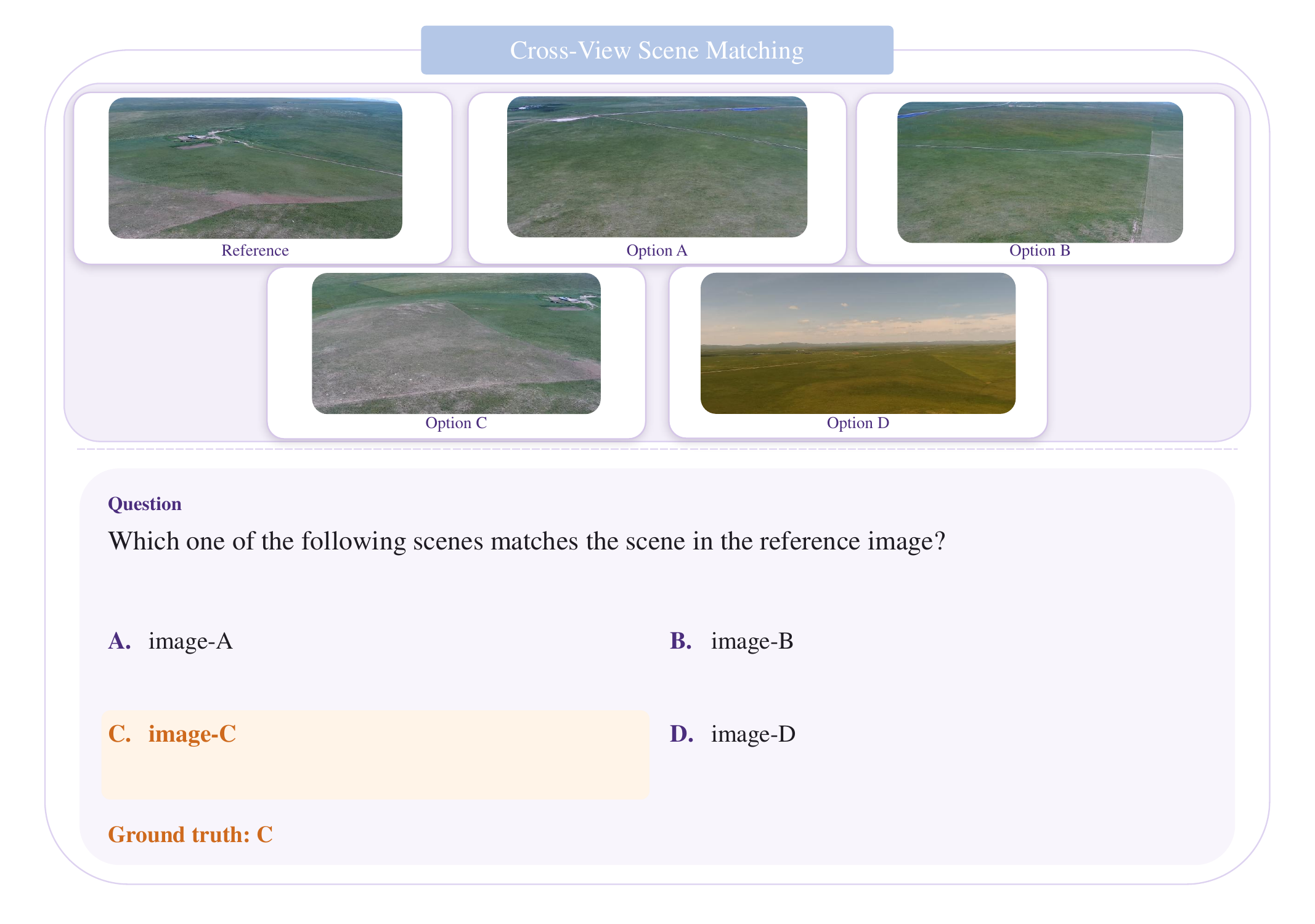}
\caption{\textbf{VA: Cross-view scene matching.} Selected example QA 21.}
\label{fig:qa_21}
\end{figure}

\begin{figure}[!htp]\centering
\includegraphics[trim=28bp 24bp 28bp 14bp,clip,height=0.296\textheight]{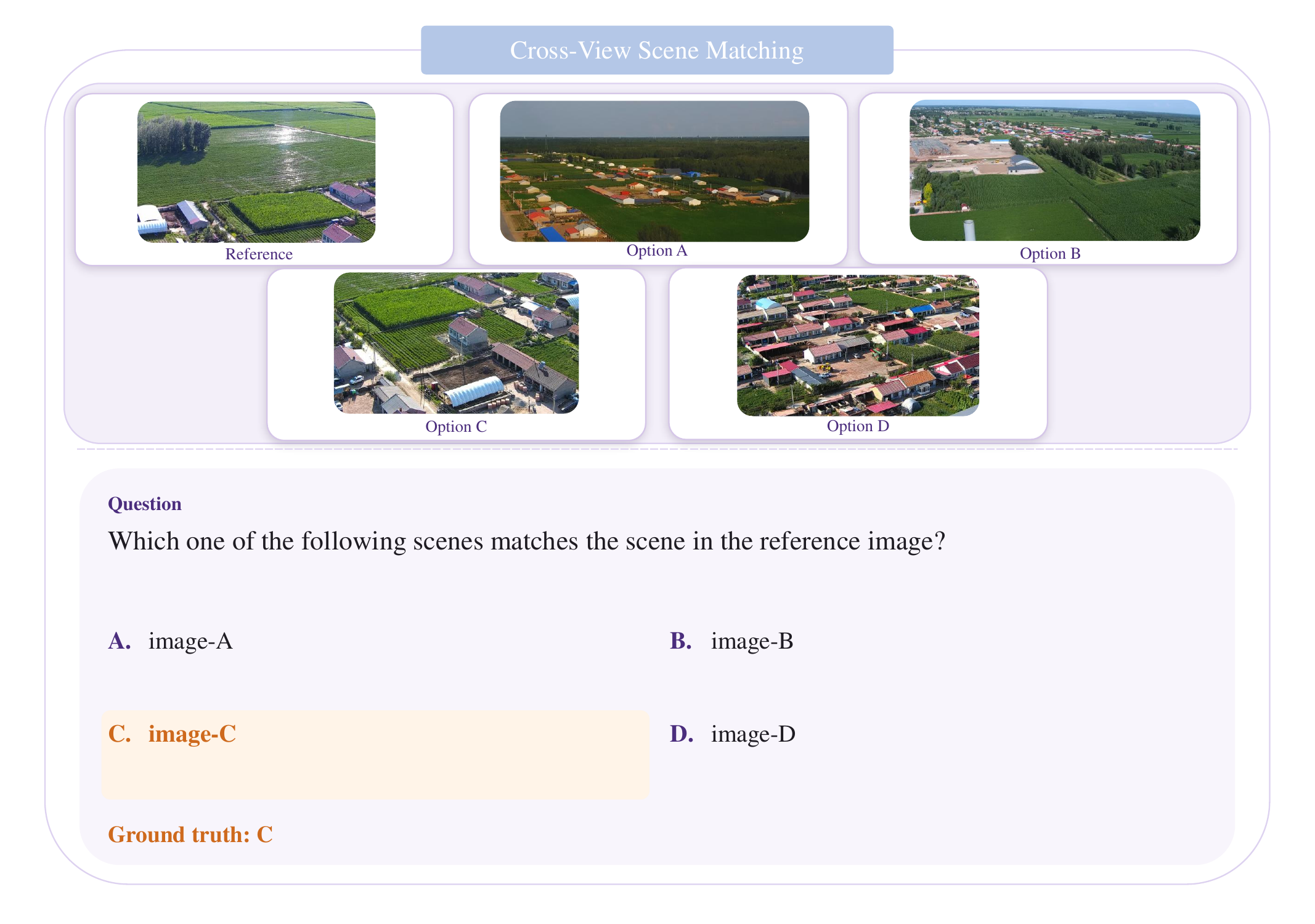}
\caption{\textbf{VA: Cross-view scene matching.} Selected example QA 22.}
\label{fig:qa_22}
\end{figure}

\begin{figure}[!htp]\centering
\includegraphics[trim=28bp 24bp 28bp 14bp,clip,width=\linewidth,height=0.296\textheight,keepaspectratio]{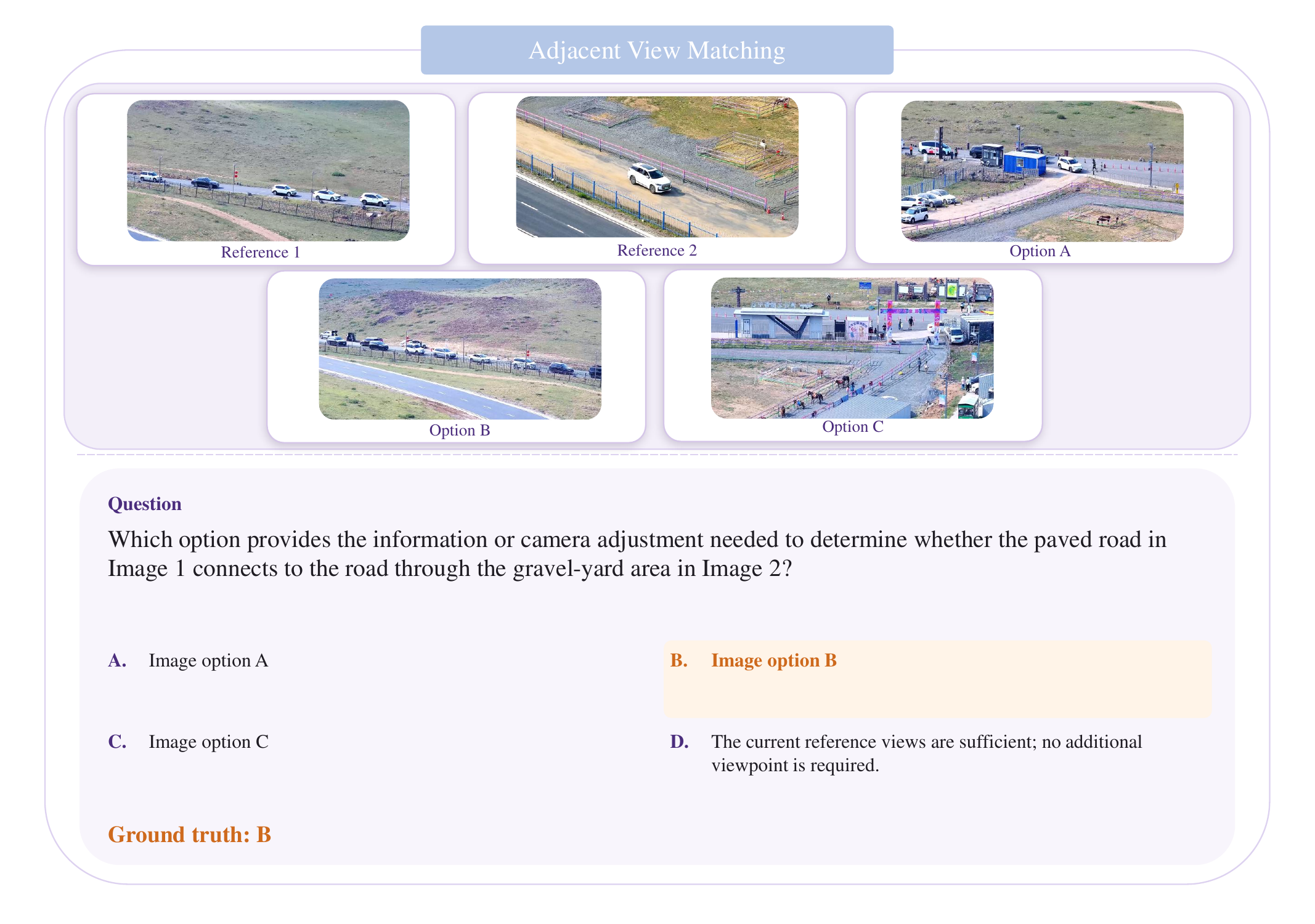}
\caption{\textbf{TN: View selection.} Selected example QA 23.}
\label{fig:qa_23}
\end{figure}

\begin{figure}[!htp]\centering
\includegraphics[trim=28bp 24bp 28bp 14bp,clip,width=\linewidth,height=0.296\textheight,keepaspectratio]{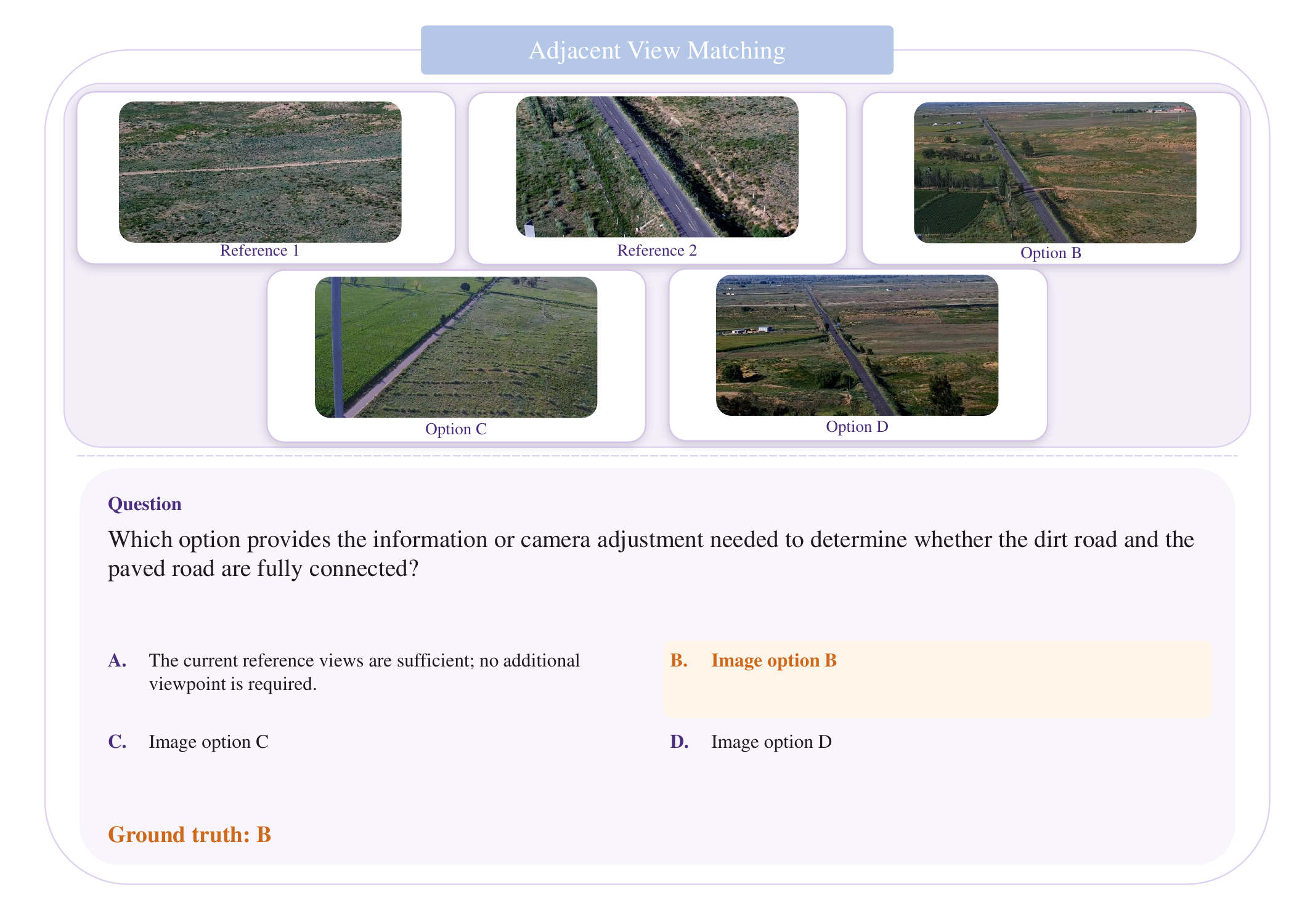}
\caption{\textbf{TN: View selection.} Selected example QA 24.}
\label{fig:qa_24}
\end{figure}

\endgroup

\end{document}